\documentclass{sharpa}
\usepackage{amsmath}
\usepackage{enumerate}
\usepackage{algorithm}
\usepackage{algpseudocode}
\usepackage{amsfonts}
\usepackage{amsthm}
\usepackage{newtxtt}
\usepackage{diagbox}
\usepackage{colortbl}
\usepackage{amssymb}
\usepackage{xspace}
\usepackage{wrapfig}
\usepackage{adjustbox}
\usepackage{tabularx}
\usepackage{booktabs}
\usepackage{mathtools}
\usepackage{tikz}
\usepackage{enumitem}
\usepackage{silence}
\usepackage{dsfont}
\usepackage[table]{xcolor}
\usepackage[dvipsnames]{xcolor}
\usepackage{multirow}
\usepackage{makecell}
\usepackage{xfakebold}
\usepackage{natbib}
\usepackage{siunitx}
\usepackage{cleveref}
\newcommand{\platformnote}[1]{\footnote{\url{#1}}}
\usepackage{amsmath,amsfonts,bm}

\def\eqref#1{equation~\ref{#1}}

\def\1{\bm{1}}

\DeclareMathAlphabet{\mathsfit}{\encodingdefault}{\sfdefault}{m}{sl}
\SetMathAlphabet{\mathsfit}{bold}{\encodingdefault}{\sfdefault}{bx}{n}

\newcommand{\softmax}{\mathrm{softmax}}

\usepackage{parskip}

\usepackage{natbib}
\usepackage{amsfonts,bm}

\usepackage{amsmath, amssymb,mathrsfs, amsthm, mathtools}
\usepackage{xspace}
\usepackage{enumitem}
\usepackage{lipsum}
\usepackage{xpatch}
\usepackage{mathtools}
\usepackage{dsfont}
\usepackage{pgf,tikz}
\usetikzlibrary{positioning,matrix,patterns}
\usepackage{caption}
\usepackage{graphicx}
\usepackage{makecell}
\usepackage{multirow}
\usepackage[mathscr]{euscript}
\definecolor{hanblue}{rgb}{0.27, 0.42, 0.81}
\definecolor{deepred}{HTML}{900C3F}
\definecolor{deepgreen}{HTML}{2F6960}
\hypersetup{
    colorlinks=true,
    linkcolor=hanblue,
    urlcolor=hanblue,
    citecolor=hanblue,
    anchorcolor=hanblue}

\newtheoremstyle{sansserif}{3pt}{3pt}{\normalfont}{}{\sffamily\bfseries}{.}{ }{}

\theoremstyle{sansserif}

\theoremstyle{definition}

\theoremstyle{sansserif}

\theoremstyle{remark}

\DeclarePairedDelimiter\abs{\lvert}{\rvert}%
\DeclarePairedDelimiter\norm{\lVert}{\rVert}%

\makeatletter
\let\oldabs\abs
\def\abs{\@ifstar{\oldabs}{\oldabs*}}
\let\oldnorm\norm
\def\norm{\@ifstar{\oldnorm}{\oldnorm*}}
\makeatother

\definecolor{textgray}{HTML}{6E6E73}
\usetikzlibrary{positioning, calc}
\usetikzlibrary{decorations.pathmorphing}

\makeatletter
\patchcmd{\wrong@fontshape}{\@gobbletwo}{}{}{}
\makeatother
\numberwithin{equation}{section}
\titleclass{\subsubsubsection}{straight}[\subsubsection]
\newcounter{subsubsubsection}[subsubsection]
\renewcommand{\thesubsubsubsection}{
    \thesubsubsection.\arabic{subsubsubsection}}

\titleformat{\subsubsubsection}
    {\normalfont\normalsize\sffamily\bfseries\color{accentcolor}}
    {\thesubsubsubsection}{1em}{}

\titlespacing*{\subsubsubsection}{0pt}{2ex}{0.8ex}

\makeatletter
\def\toclevel@subsubsubsection{4}
\newcommand*\l@subsubsubsection{\@dottedtocline{4}{7em}{4.5em}}
\makeatother

\makeatletter
\AtBeginDocument{
  \urlstyle{sf}
  
}
\makeatother

\floatstyle{plain}
\newfloat{algorithmgroup}{tbp}{loag}
\floatname{algorithmgroup}{Algorithm Group}

\renewcommand{\eqref}[1]{\textup{(\ref{#1})}}

\definecolor{light}{RGB}{125, 125, 125}
\crefname{tcb@cnt@pbox}{code}{code}
\Crefname{tcb@cnt@pbox}{Code}{Code}
\crefname{assumption}{assumption}{assumption}
\Crefname{assumption}{Assumption}{Assumptions}

\newtcolorbox[auto counter]{pbox}[2][]{
  colback=white,
  title=Code~\thetcbcounter: #2,
  #1,fonttitle=\sffamily,
  fontupper=\sffamily,
  arc=2pt,
  colframe=bgcolor,
  coltitle=fgcolor,
  colbacktitle=bgcolor,
  toptitle=0.25cm,
  bottomtitle=0.125cm
}

\makeatletter
\newcommand\applefootnote[1]{%
  \begingroup
  \renewcommand\thefootnote{}%
  \renewcommand\@makefntext[1]{\noindent##1}%
  \footnote{#1}%
  \addtocounter{footnote}{-1}%
  \endgroup
}
\makeatother

\definecolor{cverbbg}{gray}{0.90}

\title{DexWLA: Scaling Embodied Foundation Models for \\Agentic Dexterous Manipulation}

\author{Sharpa Robotics \& SJTU}

\abstract{
Agentic robotics extends the capabilities of vision-language models (VLMs) from the digital realm to the physical world.
However, directly relying on VLMs for physical execution often incurs substantial computational overhead and leads to open-loop control.
These issues are particularly pronounced in dexterous manipulation, where smooth and stable execution requires rapid responses to sensory feedback.
In this paper, we advocate for a two-level architecture for {agentic dexterous manipulation}, with a general-purpose VLM for semantic reasoning and an embodied foundation model for reactive physical control, and we instantiate the latter as a Dexterous World-Language-Action (\textbf{DexWLA}) model. %
We design {DexWLA} around three core capabilities: (i) \emph{multi-granularity instruction following}, where we enrich the training data with various linguistic and visual prompts to encourage faithful instruction following,
(ii) \emph{heterogeneous data integration}, where we enable DexWLA to learn at scale from diverse data sources, such as egocentric videos and teleoperated tactile recordings,
and (iii) \emph{omni-world modeling}, where we leverage privileged information about physical world dynamics across modalities to improve training efficiency.
We further develop an agentic harness to connect DexWLA with the VLM through multimodal prompts and a critic, for real-time human–robot interaction and closed-loop recovery.
As we scale egocentric video pre-training to \textbf{32k hours}, DexWLA exhibits a more favorable scaling law on dexterous hand tasks than on parallel-jaw gripper tasks, with success rates improving \textbf{2.4\(\times\)} as large under matched downstream supervision.
In simulation, DexWLA achieves state-of-the-art results on %
MoMaInf Kitchen10 with the 22-DoF Sharpa W01 hand, %
as well as Bench2Dex, DexJoCo, and RoboCasa-GR1, which involve diverse hand morphologies.
In the real-world evaluation with the Sharpa North platform, DexWLA conducts inference at \textbf{25\,Hz} while achieving \textbf{65\%} zero-shot success rate on a diverse set of 10 tasks and outperforming the strongest baselines by up to \textbf{35\%} on 6 contact-rich tasks after fine-tuning. %
Moreover, our agentic system supports open-ended tabletop interaction, reacting to user interruptions in \textbf{146.6\,ms} on average.
In a puzzle game, when external disturbances leave tiles misaligned, the system recovers and goes on to complete \textbf{92.1\%} of puzzles, whereas a Code as Policy baseline completes only {55.6\%}.

}

\date{
    December 23, 2026 \\[0.5em]
    \small \textbf{Project Page:} \url{https://dexwla.github.io}
}

\renewcommand{\titlelogo}{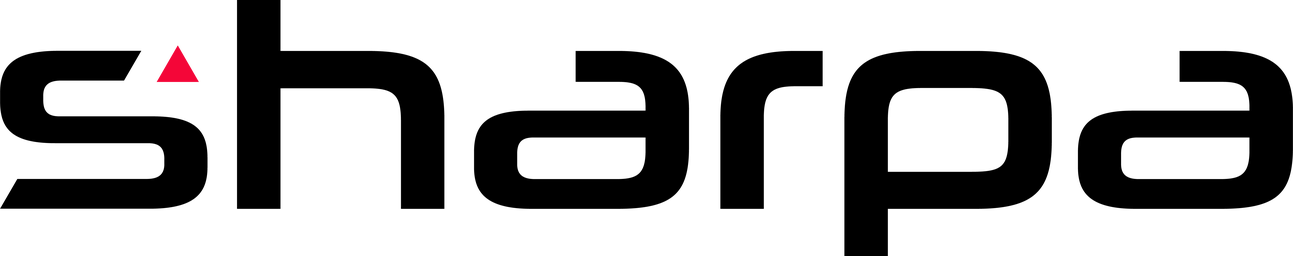}
\renewcommand{\titlelogowidth}{2.8cm}
\renewcommand{\titlelogoraise}{-16.7pt}

\begin{document}

\maketitle

\section{Introduction}
\label{sec:intro}

\begin{figure}[t]
    \centering
    \includegraphics[width=\linewidth]{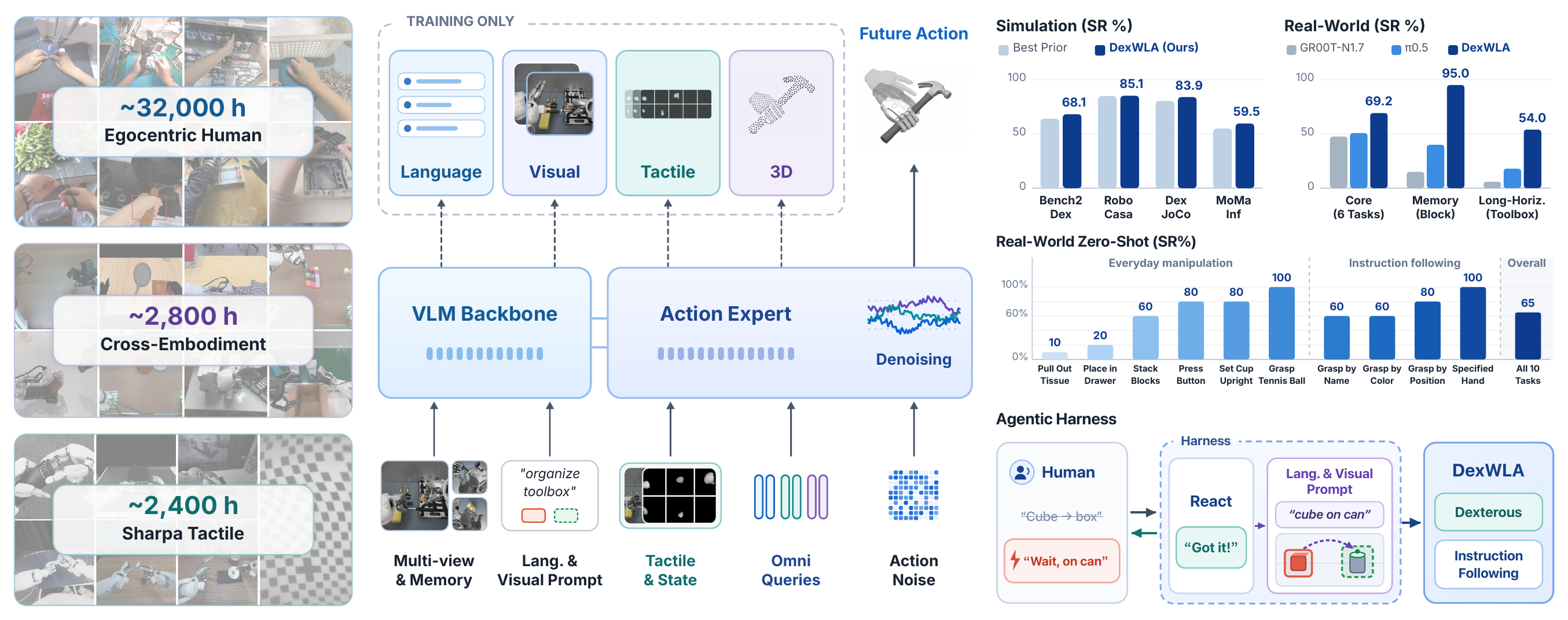}
    \caption{\textbf{Overview of DexWLA.} \textbf{Left:} Training corpus combining egocentric human videos ($\sim$32{,}000\,h), cross-embodiment robot trajectories ($\sim$2{,}800\,h), and Sharpa visuotactile demonstrations ($\sim$2{,}400\,h). \textbf{Center:} DexWLA pairs a VLM backbone with a flow-matching Action Expert trained under omni-world supervision across language, vision, touch, and 3D geometry.
    \textbf{Right:} DexWLA achieves state-of-the-art performance across simulation benchmarks and real-world tasks, exhibits strong real-world zero-shot generalization, and pairs with an agentic harness that supports real-time human interaction by steering DexWLA through language and visual prompts.}
    \label{fig:overview}
\end{figure}
Recent work on agentic robotics has shown that general-purpose vision-language models (VLMs) such as GPT-6 Astra~\citep{openai2026gpt6astra} can directly generate robot motion commands from task instructions and visual observations~\citep[cf.][]{brohan2023rt2,kim2024openvla}.
Recent multimodal agents such as OpenAI Skydive~\citep{openai2026skydive} illustrate how models can interpret spoken requests alongside a live visual stream.
Relying directly on a VLM for physical execution, however, often incurs substantial computational overhead.
When VLM inference cannot keep pace with the required control rate, the robot may execute several actions without incorporating new observations, resulting in open-loop control between updates.

This mismatch in timescales is particularly pronounced in dexterous manipulation, where smooth and stable execution requires rapid adjustments to both hand motion and fingertip forces.
When handing someone a tissue, a robot must respond to \emph{visual feedback}~\citep[cf.][]{lu2026h3dp}
to adjust its reach as the recipient's hand moves.
Even when the object remains stationary, its contact dynamics can change.
For example, as a cup fills with water, the robot must respond to \emph{tactile feedback} to increase grip force and prevent slipping~\citep{mao2024multimodal}.
In both cases, the underlying physical conditions evolve continuously, even when the high-level semantic goal remains unchanged.

We therefore advocate a \textbf{two-level architecture for agentic dexterous manipulation}~\citep[cf.][]{liang2024skilldiffuser}.
A general-purpose VLM handles \emph{semantic reasoning} by interpreting the user's goal in the context of the scene and decomposing it into subtasks~\citep{ahn2022saycan,shi2025hirobot}.
It also maintains a long-term memory of past interactions and uses feedback to correct errors at the subtask level~\citep{huang2022innermonologue,liu2023reflect}.
An embodied foundation model provides \emph{reactive physical control} by translating each subtask into coordinated arm and finger motions.
This separation lets the robot adjust its movements in response to sensory feedback without waiting for a new VLM decision at every control step.

Realizing this agentic paradigm requires an embodied foundation model with three core capabilities.
\begin{itemize}
    \item \textbf{Multi-granularity instruction following.}
    To serve as a reliable executor for an agentic planner, the policy must faithfully follow linguistic and visual prompts at multiple levels of granularity.
    An agentic planner can use language to specify what the robot should do, from coarse subtasks to atomic hand motions, and visual prompts such as bounding boxes or spatial markers to indicate the intended target~\citep{nasiriany2024pivot,liu2024moka,yang2026hivla}.
    Such multimodal controllability supports agentic orchestration by enabling skill reuse, target disambiguation in clutter, and closed-loop recovery without task-specific retraining.

    \item \textbf{Heterogeneous data integration.}
    To generalize across complex multi-fingered tasks, an embodied foundation model must learn at scale from heterogeneous data sources to internalize rich dexterous manipulation priors~\citep[cf.][]{yang2026ultradexgrasp}.
    Egocentric human videos provide a scalable source of these priors by capturing a broad repertoire of grasp configurations and coordinated hand motions~\citep{kareer2025egomimic,hoque2026egodex}.
    On the other hand, %
    teleoperated tactile recordings can ground dexterous manipulation priors in fine-grained contact dynamics, force regulation, and local spatial alignment, complementing vision in contact-rich manipulation~\citep{lin2025visuotactile,tian2026vitas}. %

    \item \textbf{Omni-world modeling.}
    Purely reactive observation-to-action cloning can struggle with severe multi-finger self-occlusion, contact transitions, and long-horizon state changes.
    When fingers occlude the contact points, a stable grasp and the onset of slip can look nearly identical even as tactile signals change~\citep{dong2019slip}.
    A dexterous policy must therefore anticipate how physical interactions unfold across modalities and timescales, from local changes in fingertip contact to the resulting motion of objects in the scene.
\end{itemize}

Motivated by these requirements, we introduce Dexterous World-Language-Action (\textbf{DexWLA}), an embodied foundation model for reactive physical control (Figure~\ref{fig:overview}).
Building on the World-Language-Action (WLA) model~\citep{yang2026worldlanguageaction}, our language-centered architecture uses a \texttt{Qwen3-VL-4B} backbone~\citep{bai2025qwen3vl} to interpret linguistic and visual prompts and, through joint attention, condition a flow-matching Action Expert~\citep{lipman2023flow}.
DexWLA's hierarchical data pyramid combines egocentric human corpora, cross-embodiment demonstrations, and Sharpa W01 visuotactile teleoperation, scheduled progressively from human videos toward robot control during pre-training.
The annotation pipeline adds language instructions ranging from coarse subtasks to atomic hand motions, along with extensive visual prompts that identify targets.
We expand this supervision with action-consistent augmentations, including spatial mirroring, time reversal, and background editing with MiniMax-H3~\citep{minimax2026h3}.
For the model architecture, to learn how physical interactions evolve, DexWLA deploys omni-world modeling with privileged supervision in language, vision, touch, and 3D spatial dynamics.

We develop an {agentic harness} to support real-time human-robot interaction and closed-loop recovery by connecting DexWLA to the general-purpose VLM through multimodal prompts and a critic.
The harness selects and sequences skills based on user instructions, the current scene, and execution feedback.
Through a shared inference-time interface, the harness orchestrates hierarchical subtasks and steers DexWLA via linguistic and visual prompts.
The critic checks the observed outcome against each subtask's completion criteria~\citep[cf.][]{liu2026primo}.
If a subtask remains incomplete, the harness revises the prompts based on the critic's feedback, and DexWLA retries from the current state without weight updates.

Across simulation benchmarks, physical hardware, and agentic deployments, we report four key findings.
\begin{itemize}
    \item \textbf{Consistent scaling laws and superior egocentric-to-dexterous transfer.}
    Scaling DexWLA's pre-training to \textbf{32k hours} of egocentric human video reveals consistent scaling laws for both validation loss and downstream fine-tuning performance.
    At matched levels of downstream supervision, the performance gain from egocentric pre-training is \textbf{2.4$\times$} as large for multi-fingered dexterous hands as for parallel-jaw grippers.
    One possible explanation is that egocentric human videos capture patterns of multi-finger coordination and stabilizing contacts that dexterous hands can reproduce more closely than parallel-jaw grippers.

    \item \textbf{State-of-the-art cross-embodiment benchmark performance.}
    With the 22-DoF Sharpa W01 hand, DexWLA achieves a mean success rate of \textbf{59.5\%} across 10 tasks in the MoMaInf~\citep{momainf2026} simulation suite.
    Across diverse hand morphologies, DexWLA achieves state-of-the-art results on Bench2Dex~\citep{yang2026bench2dex}, DexJoCo~\citep{wang2026dexjoco}, and RoboCasa-GR1~\citep{nasiriany2024robocasa,bjorck2025grootn1}.

    \item \textbf{Strong zero-shot and fine-tuning performance in the real world.}
    On the physical {22-DoF Sharpa W01}, DexWLA achieves a zero-shot success rate of \textbf{65\%} across {10} diverse real-world tasks while running inference at \textbf{25\,Hz}.
    After fine-tuning, DexWLA surpasses the strongest generalist vision-language-action (VLA) baselines, including GR00T~\citep{nvidia2026grootn17} and $\pi$-series policies~\citep{black2025pi0,pi2025pi05}, by up to \textbf{35\%} on contact-rich tasks.

    \item \textbf{Real-time interactive agentic dexterous manipulation.}
    Our agentic system supports open-ended tabletop interaction and reacts to user interruptions in \textbf{146.6\,ms} on average.
    When a recipient's hand suddenly reverses, Agentic DexWLA begins correcting within about a second, whereas pipelines that place a frontier model in the control loop take over ten seconds.
    In a puzzle game with displaced tiles, it solves \textbf{92.1\%} of trials, versus {55.6\%} for a Code as Policy baseline~\citep{liang2023codeaspolicies}.
\end{itemize}

\section{Data}

\subsection{Data Sources}
\label{sec:sharpa-data}

\begin{figure}[t]
\centering
\includegraphics[width=\linewidth]{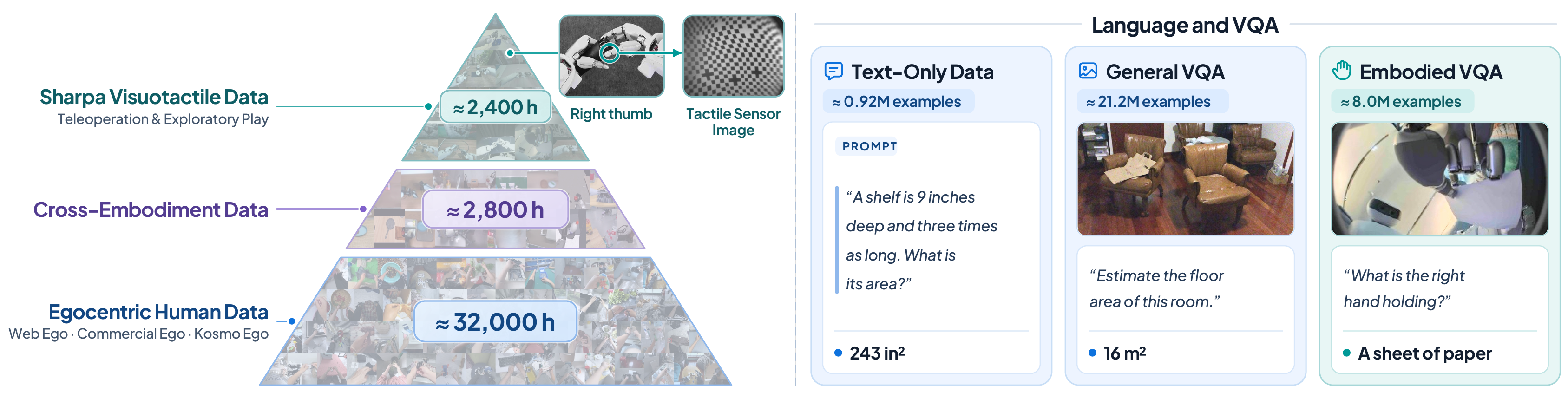}
\caption{
\textbf{DexWLA training data.}
The manipulation pyramid (left) combines egocentric human data (${\sim}32{,}000$\,h), cross-embodiment robot trajectories (${\sim}2{,}800$\,h), and Sharpa visuotactile demonstrations (${\sim}2{,}400$\,h) with fingertip tactile sensing.
The language and VQA panel (right) adds over 30M text-only, general VQA, and embodied VQA examples to retain broad vision-language knowledge and ground fine-grained hand--object interactions.
}
\label{fig:sharpa-pyramid}
\end{figure}

Scaling foundation models for dexterous manipulation requires scene and task diversity that robot data collection alone cannot provide.
We therefore organize DexWLA's manipulation data into a three-tier pyramid combining egocentric human videos, cross-embodiment robot trajectories, and visuotactile demonstrations collected with bimanual Sharpa W01 hands (Figure~\ref{fig:sharpa-pyramid}, left).
While robot trajectories record accurate motor commands and contact signals, they often span only a limited set of workspaces and tasks; in contrast, egocentric human videos capture multi-finger coordination across a much wider range of everyday settings and activities~\citep{grauman2022ego4d}.

\begin{figure}[!htb]
\centering
\includegraphics[width=\linewidth]{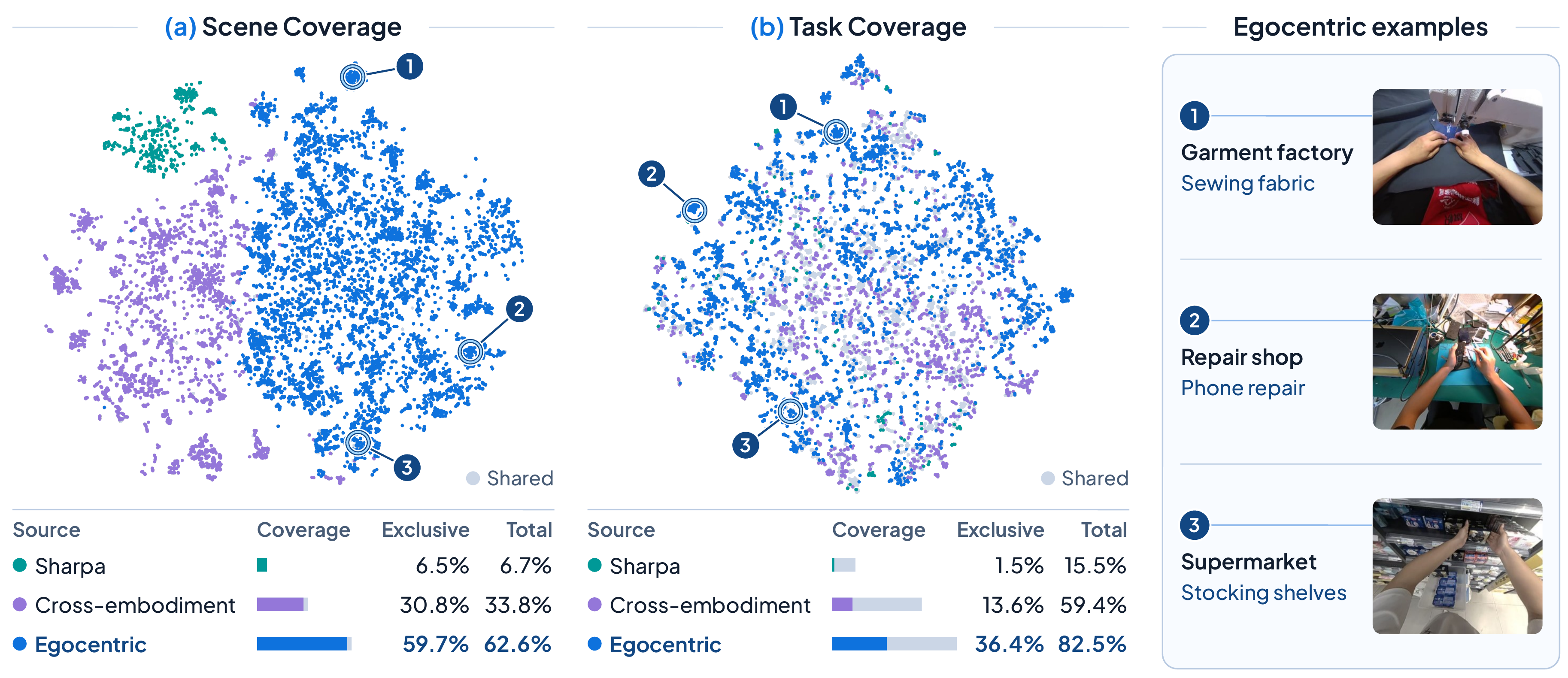}
\caption{
\textbf{Egocentric human data expand scene and task coverage beyond robot datasets.}
Points show t-SNE projections of cluster centers from (a)~DINOv2 scene features and (b)~BGE task embeddings.
Colored points and bar segments mark clusters exclusive to one source, while light gray indicates those shared by two or more sources.
Circled numbers (1--3) locate the three egocentric examples (right) in both plots.
}
\label{fig:sharpa-coverage}
\end{figure}

To quantify this coverage gap (Figure~\ref{fig:sharpa-coverage}), we pool episodes across all three manipulation sources.
Each scene is represented by averaging DINOv2~\citep{oquab2024dinov2} features over frames sampled every 5\,s, and each task by the BGE~\citep{xiao2024cpack} embedding of its instruction when available.
We cluster the two modalities separately using PCA followed by hierarchical spherical $k$-means~\citep{dhillon2001concept}, and define a source's coverage as the fraction of non-empty clusters it occupies.
Coverage grows substantially across the three sources, rising from 6.7\% of scene clusters and 15.5\% of task clusters for Sharpa, to 33.8\% and 59.4\% for cross-embodiment trajectories, and to 62.6\% and 82.5\% for egocentric videos.
In particular, 59.7\% of scene clusters and 36.4\% of task clusters appear exclusively in egocentric data and are absent from both robot sources.
To prevent dense clusters from dominating sampling during training, we introduce a diversity score that upweights underrepresented scenes and tasks within each source (Section~\ref{sec:pretraining-data}).

\noindent\textbf{Egocentric human data.}
We collect approximately 32,000 hours of egocentric videos from three sources: Commercial Ego, Web Ego, and Kosmo Ego. Kosmo Ego is recorded using Hesai Kosmo Glass, a head-mounted device equipped with stereo RGB cameras and an onboard LiDAR sensor for synchronized RGB and metric depth capture.
Together, these videos span real-world tasks and environments difficult to replicate in the lab, such as sewing fabric in garment factories, repairing phones in repair shops, and stocking shelves in supermarkets (Figure~\ref{fig:sharpa-coverage}, examples~1--3).
To obtain action labels from these videos, we use existing 3D hand annotations where available and reconstruct metric 3D hand motion otherwise. We then retarget the resulting hand motion to Sharpa W01 joint configurations for action supervision.

\noindent\textbf{Cross-embodiment robot demonstrations.}
To expand robot task coverage and support cross-embodiment transfer~\citep{oxe2024openx,doshi2025crossformer,beingbeyond2026beingh05}, we include approximately 2,800 hours of real-world and simulated trajectories from single-arm and bimanual robots equipped with grippers or dexterous hands.
We map these heterogeneous trajectories into a unified action space with embodiment-specific masks, supervising 6-DoF wrist motion and available end-effector actions during pre-training.

\noindent\textbf{Sharpa visuotactile demonstrations.}
The top of the pyramid comprises approximately 2,400 hours of teleoperation and exploratory play, collected on our bimanual platform using 22-DoF Sharpa W01 hands with fingertip tactile sensors.
Each episode records synchronized multi-view RGB images, arm and wrist states, 22 joint angles per hand, and fingertip tactile images that capture local contact deformation.
During pre-training, these trajectories supervise full wrist and finger-joint motion; during mid-training, they enable tactile-conditioned action generation and future contact prediction.

\noindent\textbf{Language and multimodal VQA.}
Beyond the manipulation pyramid, we also co-train DexWLA on text and visual question answering (VQA) data during pre-training (Figure~\ref{fig:sharpa-pyramid}, right).
Training a vision-language backbone solely on manipulation trajectories can degrade its language understanding and general knowledge of objects and spatial relations, whereas generic web VQA rarely captures fine-grained hand--object interactions.
We therefore combine 0.92M text-only and 21.2M general VQA examples from the web with 8.0M embodied VQA (EVQA) pairs derived from our Commercial Ego and Sharpa teleoperation data.
For instance, in the Sharpa example of Figure~\ref{fig:sharpa-pyramid} (bottom right), a wrist-camera frame is paired with the question \emph{``What is the right hand holding?''} and the answer \emph{``A sheet of paper.''}

\subsection{Data Processing}
\label{sec:data-pipeline}
\begin{figure}[!htb]
\centering
\includegraphics[width=\linewidth]{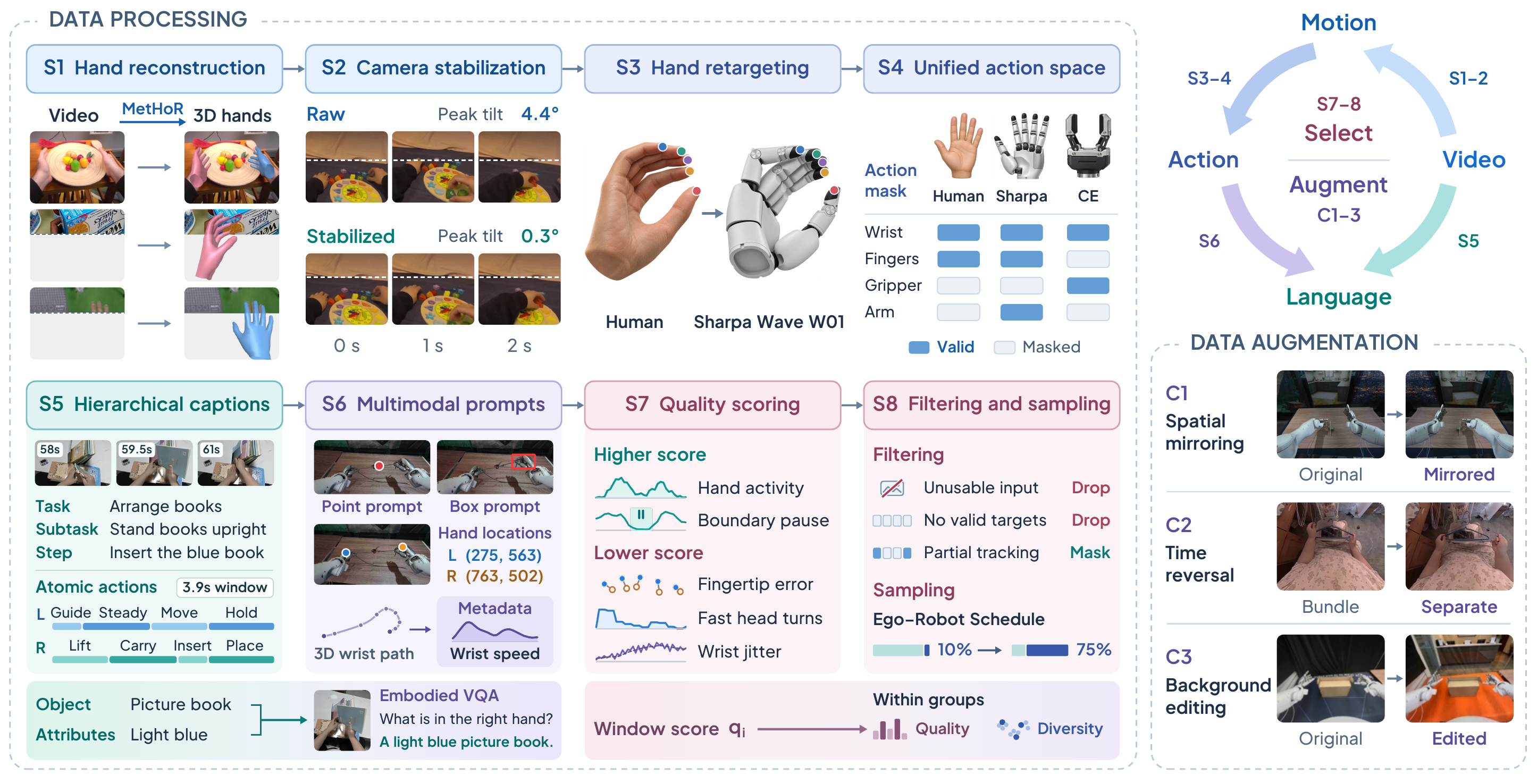}
\caption{
\textbf{Data processing and action-consistent augmentation.}
After 3D hand reconstruction, camera stabilization, and retargeting, we encode human and robot actions in a unified space with embodiment-specific masks (S1--S4).
We pair multimodal prompts derived from hierarchical captions with wrist speed metadata computed from 3D trajectories (S5--S6).
We score egocentric windows (S7), discard unusable windows, and mask invalid targets when tracking is incomplete (S8).
Window quality and episode diversity guide sampling within groups. Across groups, the Ego--Robot Schedule raises the share of robot windows from 10\% to 75\% during pre-training.
We apply spatial mirroring, selective time reversal, and multi-view background editing (C1--C3).
}
\label{fig:data-processing}
\end{figure}

To train DexWLA jointly on human videos and heterogeneous robot datasets, we build a unified processing pipeline that converts raw recordings into aligned action and multimodal supervision (Figure~\ref{fig:data-processing}).

\noindent\textbf{Hand motion reconstruction.}
Deriving action labels from human videos requires recovering 3D hand and camera trajectories at metric scale~\citep{wang2026arthoi}. For Commercial Ego, we use native camera poses and hand trajectories when available. For Web Ego, where hands frequently extend beyond image boundaries or temporarily disappear from view, we employ our hand motion reconstruction framework, MetHoR~\citep{wang2026methor}. MetHoR reconstructs 3D hand geometry from partial observations and recovers missing motion using temporal context, providing DexWLA with accurate action labels.

\noindent\textbf{Camera stabilization.}
Head motion induces camera shake in egocentric human videos, whereas robot viewpoints are typically static or much steadier.
To bridge this gap, we first select clips with significant background motion (estimated after masking out the hands and forearms).
We then reproject each selected clip onto a virtual camera at the same optical center---smoothing camera orientation, penalizing crops that exclude either hand, and applying a modest zoom to keep rotations within the available field of view---while rotating the 3D hand trajectories accordingly.

\noindent\textbf{Human hand retargeting.}
We retarget human hand motion to the joint configurations of the Sharpa W01 hand to enable human-to-robot skill transfer~\citep[cf.][]{qin2023anyteleop,wang2024dexcap,wang2026ego2robot}.
Because human and robotic hands differ in link proportions and joint axes, directly copying joint angles can displace fingertips from contacted objects~\citep{handa2020dexpilot,qin2022dexmv}.
We instead align the Sharpa palm with the reconstructed human palm and optimize the joint angles so that its five fingertips match the human fingertip positions.
We initialize each frame's joint angles from the previous frame to maintain temporal continuity; whenever the residual fingertip error remains large, we re-solve from a flexed seed posture and retain the solution with lower error.

\noindent\textbf{Unified action space.}
We unify heterogeneous actions across both representation and temporal scale, applying embodiment-specific action masks across wrist, finger, gripper, and arm dimensions (Figure~\ref{fig:data-processing}, S4); each anchor observation defines a 64-step future action chunk~\citep[cf.][]{zhao2023act} at 60\,Hz.
We encode wrist translation and rotation relative to the wrist pose at the anchor observation~\citep[cf.][]{chi2024umi}, expressed in the anchor head-camera frame (or in the robot base frame when camera extrinsics are unavailable).
For each dexterous hand, we predict changes in 22 joint angles and five 3D fingertip positions relative to the current state, alongside arm joint targets on Sharpa.
For gripper-equipped robots, we normalize each gripper position to an absolute value in $[0, 1]$ ($0$: open, $1$: closed), masking the absent arm for single-arm embodiments.
To align temporal dynamics across embodiments, we slow down rapid human trajectories by $2\times$ or $4\times$ depending on their speed, resampling continuous actions via cubic interpolation and selecting the nearest recorded video frames along the rescaled timeline.

\begin{figure}[t]
\centering
\includegraphics[width=\linewidth]{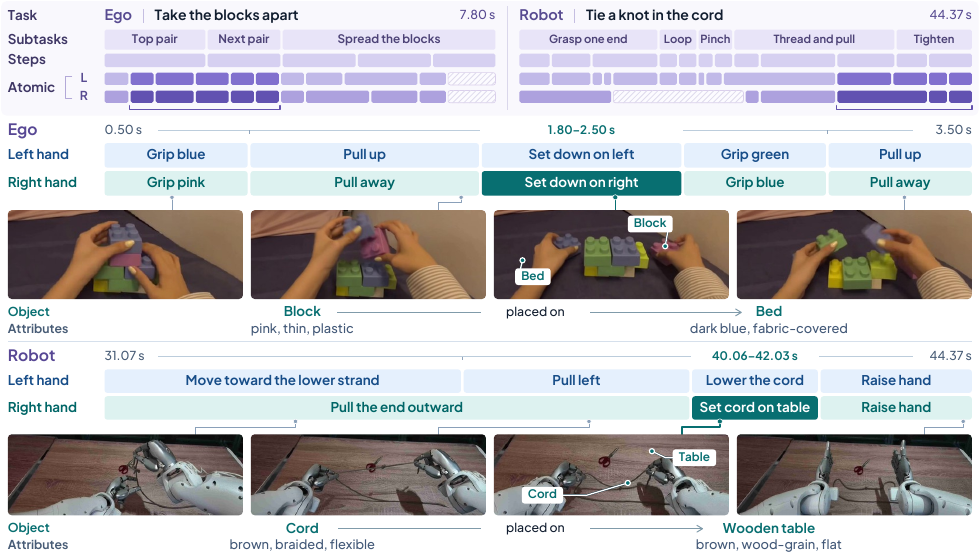}
\caption{
\textbf{Hierarchical action captioning.}
For both egocentric human videos and robot demonstrations, we divide each task into coarse subtasks and fine-grained steps, and annotate atomic actions independently for each hand within each step.
The expanded timelines illustrate how left- and right-hand actions overlap asynchronously without sharing identical start or end times.
These captions supervise next-action prediction for each hand, while annotated object attributes support embodied VQA.
}
\label{fig:hierarchical-action-captioning}
\end{figure}

\noindent\textbf{Hierarchical action captioning.}
To provide multi-granularity semantic supervision, we annotate each episode with a four-level hierarchy of action captions (Figure~\ref{fig:hierarchical-action-captioning}).
Specifically, we uniformly sample video frames and prompt Seed-2.1-Lite~\citep{volcengine2026seed21} to decompose each episode into an overall task, coarse subtasks, fine-grained steps, and independent per-hand atomic actions.
We then enforce strict temporal nesting across these levels so that every finer-grained segment lies within the time span of its parent.

\noindent\textbf{Multimodal prompts and metadata.}
To enable DexWLA to follow both natural-language instructions and spatial visual cues from a high-level planner, we convert the hierarchical captions and 3D kinematics into structured multimodal prompts paired with motion metadata.
Specifically, we compute execution velocity directly from state and action trajectories during training and supply it as auxiliary velocity metadata alongside the prompt, conditioning the policy on motion speed across heterogeneous demonstrations.
Conditioned on a coarser instruction, DexWLA predicts the next subtask or each hand's upcoming atomic actions; for fine-grained motion description, we derive text targets from continuous action trajectories---expressing wrist translations in millimeters, rotations in degrees, pauses by duration, and finger opening/closing or thumb adduction/abduction for dexterous hands.
To ground language in 2D image coordinates~\citep[cf.][]{yuan2025robopoint}, we further construct EVQA and bidirectional visual prompting tasks (e.g., 2D point and box prompts), supervising all responses autoregressively in token space.

\noindent\textbf{Quality scoring.}
Because egocentric recordings vary in tracking reliability and motion informativeness, we assign each valid egocentric window $i$ a window score
$q_i = \max(q_{\min},\; s_{\mathrm{act}}\,s_{\mathrm{ret}}\,s_{\mathrm{cam}}\,s_{\mathrm{jit}}\,b_{\mathrm{pause}})$.
Since the fingers can close around an object while the wrist remains nearly stationary, we score hand activity $s_{\mathrm{act}} \in (0, 1]$ using both wrist and finger joint speeds.
The penalty factors $s_{\mathrm{ret}}$, $s_{\mathrm{cam}}$, and $s_{\mathrm{jit}}$ downweight fingertip retargeting error, fast head turns, and excessive wrist jitter at a given wrist speed, respectively.
We set thresholds for each metric from empirical percentiles cross-checked against tracking diagnostics: each penalty factor equals $1$ below its lower threshold, decreases linearly between the two thresholds, and clamps to a positive floor above the upper threshold.
Finally, $b_{\mathrm{pause}}$ assigns extra weight to boundary pauses between atomic actions, while the lower bound $q_{\min} > 0$ retains noisy yet usable windows in the sampling pool.

\noindent\textbf{Filtering and sampling.}
We screen recordings for frozen frames, exposure failures, synchronization errors, and implausible hand motion (Figure~\ref{fig:data-filtering-flow}), excluding candidate window starts with unusable observations or no valid action targets.
Within each retained window, we mask invalid targets independently across hands, action components, and time steps, preserving supervision even under partial tracking when one hand briefly drops out.
Within each group, quality scores prioritize windows with reliable hand motion, whereas episode-level diversity scores favor underrepresented scenes and tasks; across groups, our \emph{Ego--Robot Schedule} progressively shifts the training mixture from egocentric human videos toward robot demonstrations (Section~\ref{sec:pretraining-data}).

\subsection{Data Augmentation}
\begin{figure}[t]
\centering
\includegraphics[width=\linewidth]{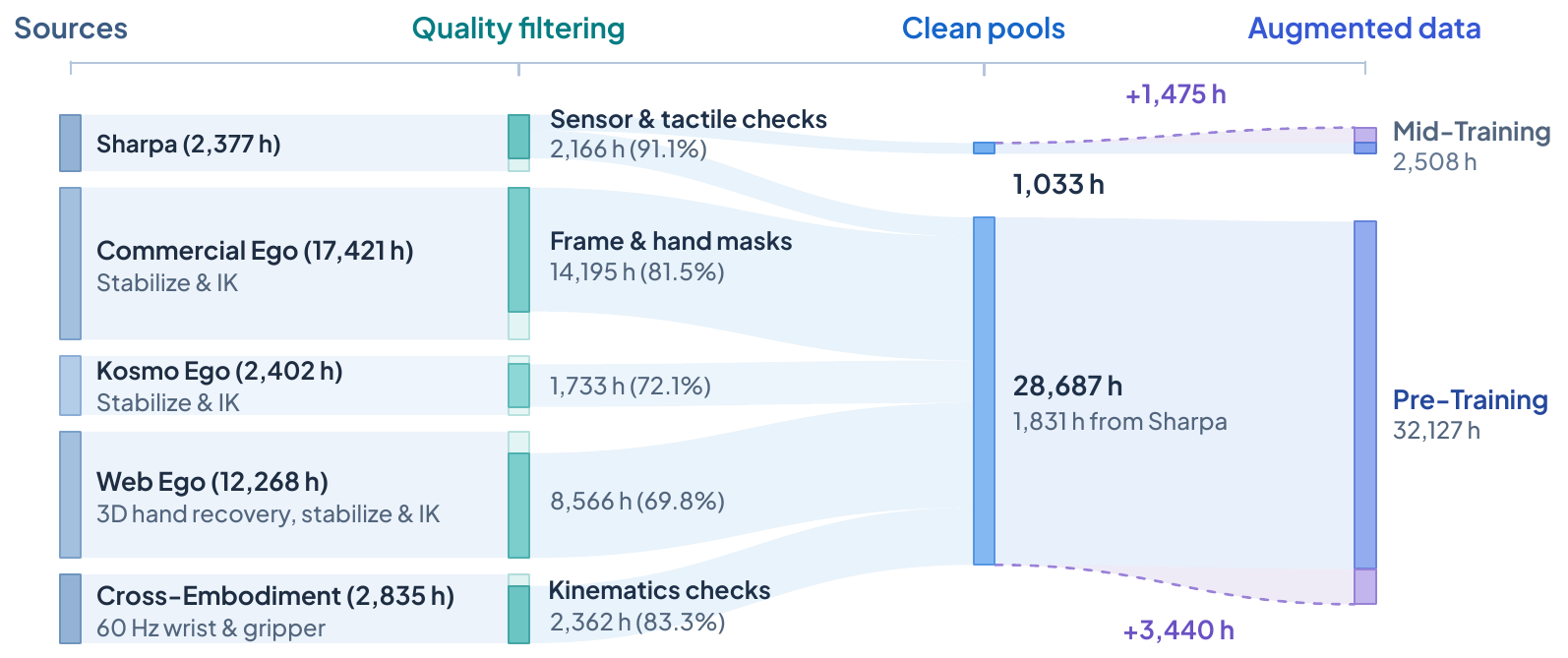}
\caption{
\textbf{Data filtering and augmentation by training stage.}
We apply source-specific quality filtering and allocate the resulting clean pools to pre-training and mid-training.
Percentages indicate the fraction of raw recorded hours retained from each source, while purple bands denote the additional hours contributed by action-consistent augmentation.
}
\label{fig:data-filtering-flow}
\end{figure}

To broaden visual and behavioral diversity~\citep[cf.][]{liang2023adaptdiffuser} while preserving action--observation consistency, we apply three action-consistent augmentations (Figure~\ref{fig:data-processing}, C1--C3).
Figure~\ref{fig:data-filtering-flow} summarizes the resulting filtering retention rates and augmented volumes across both pre-training and mid-training pools.

\noindent\textbf{Spatial mirroring.}
To mitigate handedness bias in real-world demonstrations and balance left- and right-hand skill coverage, we horizontally flip the head-camera view, swap and horizontally flip the wrist views when present, and swap hand labels, validity masks, and per-hand atomic actions accordingly.
We recompute actions from the mirrored 3D trajectories for human videos and mirror the joint trajectories for Sharpa demonstrations, while excluding robot tasks whose physical mechanics depend on handedness.

\noindent\textbf{Time reversal.}
To synthesize inverse actions (e.g., removing an inserted peg), we select consecutive, complete steps from human videos in which both hands carry continuous atomic action labels indicating reversible actions or explicit inactivity, while leaving a temporal margin around annotation gaps and invalid frames.
As hand motion alone can appear reversible during physically irreversible events (e.g., holding a cup under running water), we additionally screen step captions to filter out irreversible processes.
For each selected clip, we reverse video frames and 3D hand poses together, recompute future actions, regenerate hierarchical captions from the reversed video, and constrain each sampled training window to remain within the clip.

\noindent\textbf{Background editing.}
Because robot teleoperation data are typically collected in limited laboratory scenes, we apply generative background editing to diversify visual context~\citep[cf.][]{chen2023genaug}.
For Sharpa teleoperation recordings, we tile the synchronized head and wrist views into a composite video and edit the surroundings in temporal segments with MiniMax-H3 to ensure cross-view consistency.
We then untile the edited frames to replace the original views at their corresponding timestamps while retaining all recorded states, commands, masks, and tactile signals.
During training, each window is constrained to lie within a single edited segment.

\section{Model}
\subsection{Overall Architecture}

\begin{figure}[t]
    \centering
    \includegraphics[width=\linewidth]{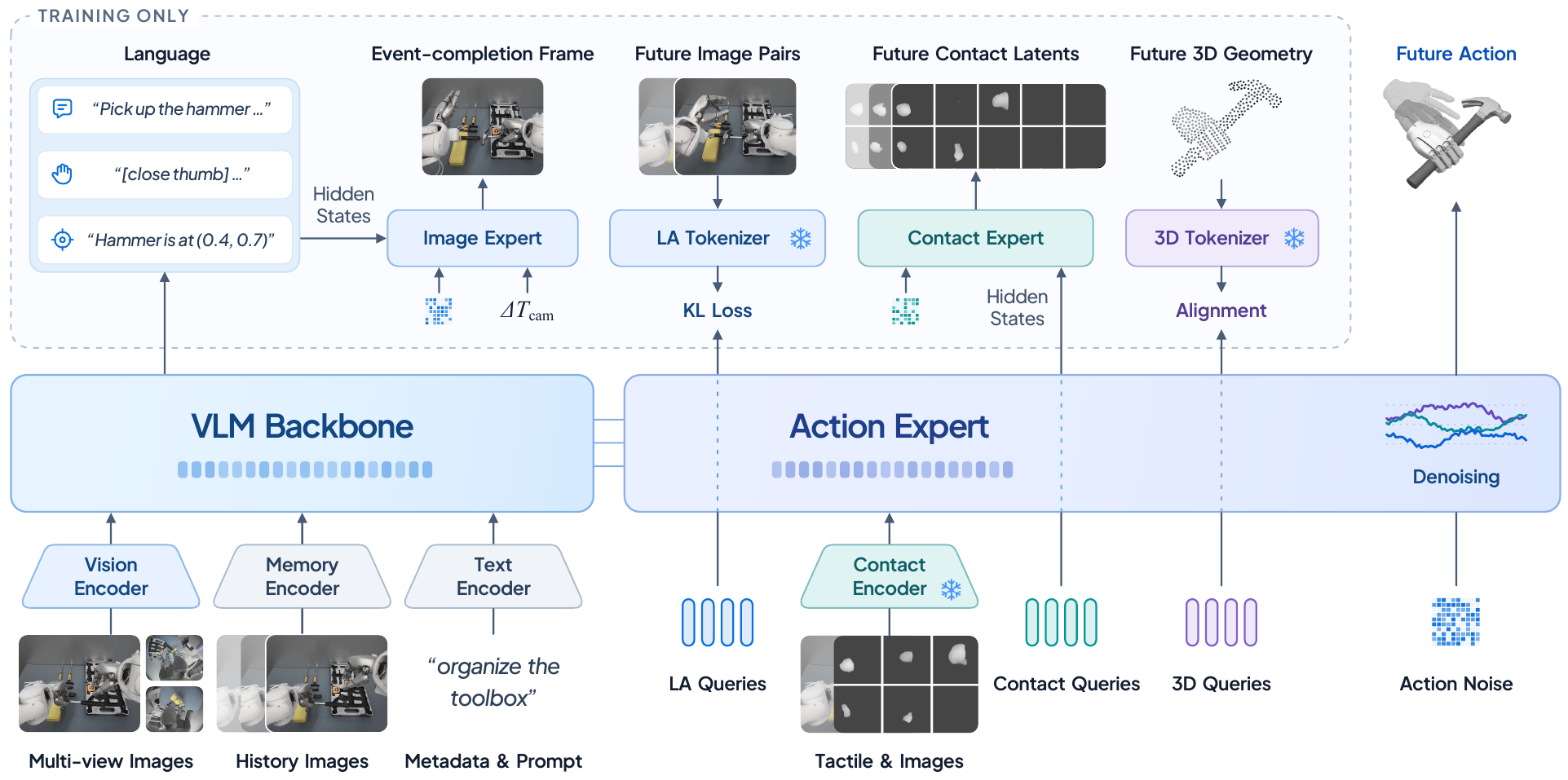}
    \caption{
    \textbf{Overview of the DexWLA model architecture.}
DexWLA couples a VLM backbone and a flow-matching Action Expert via layer-wise joint attention.
The backbone encodes multi-view images, visual memory, velocity metadata, and prompts, while the Action Expert takes encoded contact features together with learnable latent-action (LA), contact, and 3D queries.
During training, auxiliary branches (dashed box) provide coarse-to-fine world-modeling supervision over language, future images, latent actions, future contact dynamics, and 3D geometry.
These branches are discarded at deployment, leaving the policy to predict only future actions.
    }
    \label{fig:midtrain_arch}
\end{figure}

Dexterous manipulation demands fine-grained control under complex contact
and occlusion, requiring robots to ground high-level instructions in
physical interactions and anticipate their outcomes~\citep{liang2025dexhanddiff}. To this end, DexWLA
integrates omni-world modeling and continuous action generation into a
unified policy (Figure~\ref{fig:midtrain_arch}). A shared autoregressive VLM
backbone encodes multi-view images, visual memory, velocity metadata, and
linguistic or visual prompts, with language unifying manipulation experience across modalities
and embodiments. A flow-matching Action Expert is coupled to the backbone
via layer-wise joint attention: it takes proprioceptive state and encoded
contact features together with learnable latent-action, contact, and 3D
queries, and denoises an action chunk~\citep[cf.][]{liang2026discretediffusionvla}. The auxiliary branches in the dashed
box provide coarse-to-fine world-modeling supervision over language, future
images, latent actions, future contact dynamics, and 3D geometry. They exist
only during training and are discarded at deployment, leaving the policy to
predict only future actions (Appendix~\ref{app:policy_design}).

Pre-training (Section~\ref{sec:pretraining}) combines data scheduling and
sampling with language-based and visual world prediction on egocentric human
videos and robot demonstrations.
Mid-training (Section~\ref{sec:midtraining}) adds tactile and 3D world
prediction, visual-prompt training, and a streaming memory encoder on
Sharpa North.

\subsection{Pre-Training}
\label{sec:pretraining}

\noindent\textbf{Overview.}
We pre-train DexWLA to learn generalizable manipulation priors across tasks and embodiments.
Through hierarchical scheduling and sampling, training progressively shifts from egocentric human videos toward robot demonstrations, combining broad coverage of human manipulation with direct supervision from robot actions.
Alongside continuous action generation, we jointly optimize two complementary world prediction objectives.
\emph{Language-based world prediction} enables DexWLA to reason about task progress, decompose instructions, and describe upcoming hand motions.
\emph{Visual world prediction} grounds these linguistic predictions in their corresponding visual outcomes while capturing fine-grained motion through latent actions aligned across embodiments~\citep[cf.][]{ye2025lapa,bu2025univla}.

\noindent\textbf{Pre-training Data.}
Pre-training uses 28,687 hours of filtered manipulation data (Figure~\ref{fig:data-filtering-flow}), comprising 24,494 hours of egocentric human videos, 2,362 hours of cross-embodiment robot trajectories, and 1,831 hours of Sharpa W01 demonstrations.
Each trajectory pairs visual observations and hierarchical captions with 6-DoF wrist motion and gripper or dexterous-hand targets in our unified action space.
Spatial mirroring, time reversal, and background editing add 3,440 hours, bringing the manipulation total to 32,127 hours.
We also co-train on 30.1M language and multimodal VQA examples, consisting of 0.92M text-only, 21.2M general VQA, and 8.0M embodied VQA samples.

\subsubsection{Data Scheduling and Sampling}
\label{sec:pretraining-data}
Alongside language and VQA co-training, we sample manipulation action windows hierarchically at two levels: across groups, the Ego--Robot Schedule governs group-level sampling proportions, while within groups, window-level quality scores and episode-level diversity scores weight individual windows (Figure~\ref{fig:data-processing}, S8).
This decoupling allows us to control the training mixture independently of the hours available in each source's pool (Figure~\ref{fig:data-filtering-flow}).

\noindent\textbf{Ego--Robot Schedule.}
To combine the broad coverage of human videos with direct control supervision from robot trajectories, we dynamically adjust group-level sampling proportions throughout pre-training.
For each robot group $g$, its sampling share follows a power-law curve over normalized training progress $\tau \in [0, 1]$:
\[
    s_g(\tau) = s_{g,0} + (s_{g,1} - s_{g,0})\,\tau^{k_g}, \qquad k_g > 1,
\]
where $s_{g,0}$ and $s_{g,1}$ denote the initial and final sampling shares of group $g$, and the remaining budget is allocated across egocentric groups.
Because $k_g > 1$, the robot share rises gradually at first and accelerates steeply toward completion, raising total robot demonstrations from 10\% of sampled action windows initially to 75\% by the end of pre-training.
Starting with an ego-dominant mixture enables DexWLA to learn generalizable, coarse-grained manipulation priors and task knowledge across diverse everyday settings, while shifting smoothly to a robot-dominant mixture later refines fine-grained control without sacrificing early generalization.

\noindent\textbf{Quality Sampling.}
Within each group, the scheduled share is distributed across candidate action windows that pass quality filtering.
Because tracking reliability and motion informativeness vary substantially even within a single egocentric recording, we weight each valid window $i$ by its quality score $q_i$ (Figure~\ref{fig:data-processing}, S7) rather than sampling uniformly.
This weighting prioritizes informative finger--object interactions even when wrist motion is minimal, as well as boundary pauses between atomic actions, while downweighting segments degraded by fast head turns, excessive wrist jitter, or large fingertip retargeting errors.
Clamping scores at a positive floor $q_{\min} > 0$ retains noisy yet usable windows in the sampling pool instead of discarding them outright.
Consequently, training concentrates updates on clean hand supervision while preserving broad visual coverage.

\noindent\textbf{Diversity Sampling.}
Even after quality filtering, high-quality demonstrations often concentrate on repeated tasks and workspaces, allowing dense clusters to dominate training.
To counter this imbalance, we compute an episode-level diversity score over the DINOv2 scene clusters and BGE task clusters (Figure~\ref{fig:sharpa-coverage}).
Specifically, we estimate each cluster's frequency under uniform window sampling and assign higher scores to episodes whose upweighting moves both distributions closer to a balanced mix.
Within each group, we upweight windows from higher-scoring episodes and gradually anneal this preference as expected draws per window grow, preventing rare episodes from being oversampled.
Renormalizing weights within each group broadens effective scene and task coverage while strictly preserving the Ego--Robot Schedule.

\subsubsection{Language-Based World Prediction}

During pre-training, language specifies goals at multiple levels of granularity and supervises policy learning~\citep[cf.][]{belkhale2024rth}. We train the backbone on three complementary tasks via autoregressive next-token prediction.

\noindent\textbf{Hierarchical Subtask Prediction.}
Given a fixed instruction, such as placing the cup in the box, a robot must infer from the current scene whether to grasp, move, or release the cup.
Our annotations span four levels, from the overall task instruction through coarse- and fine-grained subtasks to hand-specific atomic subtasks.
We sample from all six coarse-to-fine pairings, training DexWLA to predict finer-grained subtasks from coarser instructions and current observations.
Each intermediate subtask can thus serve as both a prediction target and an instruction for further decomposition.
This supervision helps DexWLA infer task progress and plan subsequent actions across multiple levels of abstraction.

\noindent\textbf{Motion Description Prediction.}
To bridge task semantics and continuous control, we train DexWLA to predict structured descriptions of each hand's upcoming movements.
We automatically derive these descriptions from continuous action trajectories using a rule-based procedure.
We divide each wrist trajectory into up to three segments based on direction changes and pauses, describing translation, rotation, and duration.
For dexterous hands, we further describe individual finger opening and closing, as well as thumb adduction and abduction.
These movements are temporally aligned with the corresponding wrist segments, grounding linguistic instructions in coordinated, embodiment-specific motions.

\noindent\textbf{Scene Understanding and Embodied Reasoning.}
We include general visual question answering (VQA) to preserve the backbone's knowledge of object properties, functions, and spatial relationships. Embodied VQA (EVQA) focuses on spatial and temporal reasoning about hand–object interactions, bimanual coordination, and task progress.

\subsubsection{Visual World Prediction}

In dexterous manipulation, physical dynamics unfold across multiple temporal scales that a single prediction horizon may not adequately capture.
DexWLA therefore combines \emph{event-level image prediction}, which models scene transitions conditioned on subtask or motion descriptions, with \emph{local latent action prediction}, which captures fine-grained motion between consecutive frames.

\noindent\textbf{Event-level Image Prediction.}
We adapt the diffusion transformer (DiT)~\citep{peebles2023dit} from Ovis-U1~\citep{wang2025ovisu1} as an auxiliary Image Expert to predict future observations~\citep[cf.][]{yang2025resim,yang2026rise}.
For each subtask or motion segment described by the VLM, the expert predicts the final head-camera frame from the initial frame, aligning the prediction horizon with the duration of the event.
As shown in Figure~\ref{fig:midtrain_arch}, we train the Image Expert using rectified flow~\citep{liu2023rectifiedflow}, conditioned on the VLM hidden states corresponding to the predicted response and the relative camera pose $\Delta T_{\mathrm{cam}}$.
This objective explicitly grounds language predictions in their corresponding visual outcomes.
At inference, we discard the Image Expert without altering the token layouts of the VLM or Action Expert, preserving real-time efficiency.

\noindent\textbf{Latent Action Prediction.}
To model short-term visual transitions, we adopt the semantically aligned latent action (LA) tokenizer from SALA~\citep{sala}.
We use the semantic similarity between atomic-action captions to align human and robot actions in latent space, as detailed in Appendix~\ref{app:sala}.
Once trained, the tokenizer remains frozen throughout policy training and provides DexWLA with latent-action targets derived from pairs of current and future frames.
As shown in Figure~\ref{fig:midtrain_arch}, we prepend 16 learnable queries to the Action Expert's input sequence to predict these aligned latent actions.
Through layer-wise joint attention, these queries gather visual and language context from the backbone.
During pre-training, an auxiliary head predicts the latent actions from the query states.
The action tokens attend to the same queries during denoising, helping DexWLA transfer manipulation skills from egocentric human videos to robot control.

\subsection{Mid-Training}
\label{sec:midtraining}
\noindent\textbf{Overview.}
DexWLA learns general manipulation priors through large-scale pre-training on egocentric human videos and demonstrations from diverse robot embodiments.
However, fine-grained dexterous manipulation also requires modeling fingertip contact dynamics and 3D hand-object relationships, which are not directly supervised in the pre-training data.
In addition, differences in kinematics and action spaces across embodiments complicate transferring these priors to real-world control~\citep{yuan2026qwenrobotmanip}.
We therefore mid-train DexWLA across a broad set of tasks in Sharpa North's native action space, with tactile and 3D world prediction as auxiliary objectives.
We also incorporate a streaming memory encoder to capture long-term temporal dependencies from historical observations.
By learning reusable dexterous control skills, this stage aims to reduce the number of task-specific demonstrations needed for downstream adaptation.

\noindent\textbf{Mid-training Data.}
Mid-training uses approximately 1,033 hours of Sharpa North teleoperation data containing synchronized multi-view images, tactile signals from all ten fingertips, proprioceptive states, and robot commands.
Spatial mirroring and H3 background augmentation add 1,475 hours, bringing the mid-training total to 2,508 hours (approximately 271 million training frames at 30\,Hz).

\noindent\textbf{Visual Prompting.}
During mid-training, we further equip DexWLA with visual prompting
capabilities to support downstream guidance and recovery
(Section~\ref{sec:dexwla_recovery}).
Specifically, we incorporate approximately 1000 hours of
visually prompted training samples.
We use Seed-2.1-Pro~\citep{volcengine2026seed21} to annotate target objects and their
destinations with bounding boxes, which we overlay directly on
head-camera images.
These visual prompts are either paired with language instructions or
provided on their own, enabling the policy to follow both multimodal
and purely visual cues.

\subsubsection{Tactile World Prediction}
Motivated by sequential visuotactile representation learning~\citep{xu2026vtmuse} and building upon the multi-task supervision design of WiTac~\citep{witac}, we further incorporate head-camera visual and optical-flow cues to construct a spatially grounded visuotactile \emph{Contact Encoder}.
Operating on short-interval dual-frame observations $(t-\Delta, t)$, it fuses frozen tactile deformation features~\citep[cf.][]{higuera2024sparsh,feng2025anytouch} with multi-view visual and head-camera motion features, and introduces dense head-camera optical-flow supervision alongside anti-collapse variance regularization. Trained on a 900-hour internal visuotactile dataset, the resulting Contact Encoder produces compact, physically grounded dual-frame ten-finger contact tokens $C \in \mathbb{R}^{20 \times 768}$.

During policy mid-training, we integrate contact tokens from the frozen Contact Encoder into the Action Expert and introduce the Contact Expert, a lightweight contact world model that predicts future contact representations. As shown in Figure~\ref{fig:midtrain_arch}, rather than injecting only the extracted current contact tokens into the Action Expert, we additionally introduce a set of learnable contact queries. These queries condition the Contact Expert, which is trained with flow matching, and thereby learn to encode future contact evolution. Together, the current contact tokens and the contact queries provide the action tokens with both instantaneous and predictive tactile cues, leveraging perceived and anticipated contact dynamics to refine dexterous trajectory generation. Notably, the Contact Expert serves purely as a training-only supervision branch and can be discarded at deployment without modifying the policy architecture.

\subsubsection{3D World Prediction}
Following DexForesight~\citep{dexforesight}, we transfer implicit spatial foresight from a pretrained spatial world model to DexWLA through latent query alignment.
The spatial world model learns to anticipate both articulated hand motion and changes in the surrounding scene under demonstrated actions. Specifically, a set of action-conditioned World Queries drives two complementary predictions over multiple time horizons.
\emph{3D Hand Flow} predicts the per-point displacements of surface anchors fixed to individual hand links, capturing coordinated finger motion with kinematic supervision that remains available even under occlusion.
\emph{Visual Dynamics} predicts temporal residuals of frozen DINOv3~\citep{simeoni2025dinov3} features, emphasizing semantic and spatial changes in the scene over low-level appearance variations.

As illustrated in Figure~\ref{fig:midtrain_arch}, during mid-training, we employ the frozen spatial world model as a \emph{3D Tokenizer} to supervise learnable \emph{3D Queries} within the Action Expert.
These queries aggregate observational context from the VLM backbone through layer-wise joint attention and are projected into the latent space of the 3D Tokenizer.
We apply an \emph{Alignment Loss} to match both individual query embeddings and their pairwise similarity matrices with those of the action-conditioned World Queries.
Jointly optimized with the action objective, the 3D Queries directly condition action denoising, enabling implicit spatial foresight without running the 3D Tokenizer at inference.

\subsubsection{Streaming Memory Encoder}
Visually similar observations may require different actions depending on prior interactions~\citep{lei2026vpwem,memttt}.
To resolve such ambiguities, we equip DexWLA with a Streaming Memory Encoder (SME) that captures temporal context from past head-camera frames.
Inspired by MEM~\citep{torne2026mem}, we augment an independent copy of the pre-trained visual backbone with \emph{Causal Temporal Attention} to model scene dynamics across frames.
A set of learnable \emph{Memory Queries} progressively aggregates historical features through cross-attention at multiple layers, yielding a fixed number of memory tokens.
During streaming inference, the SME retrieves cached historical features and encodes the current frame in a single forward pass per action chunk, appending the new keys and values to the KV cache for subsequent chunks.
The resulting memory tokens are jointly encoded with the current multi-view observations and task instruction by the VLM backbone to condition action prediction.
Further architectural details are provided in Appendix~\ref{app:model_details}.

\section{Agentic DexWLA}
\label{sec:agentic_dexwla}

\begin{figure}[t]
    \centering
    \includegraphics[width=\linewidth]{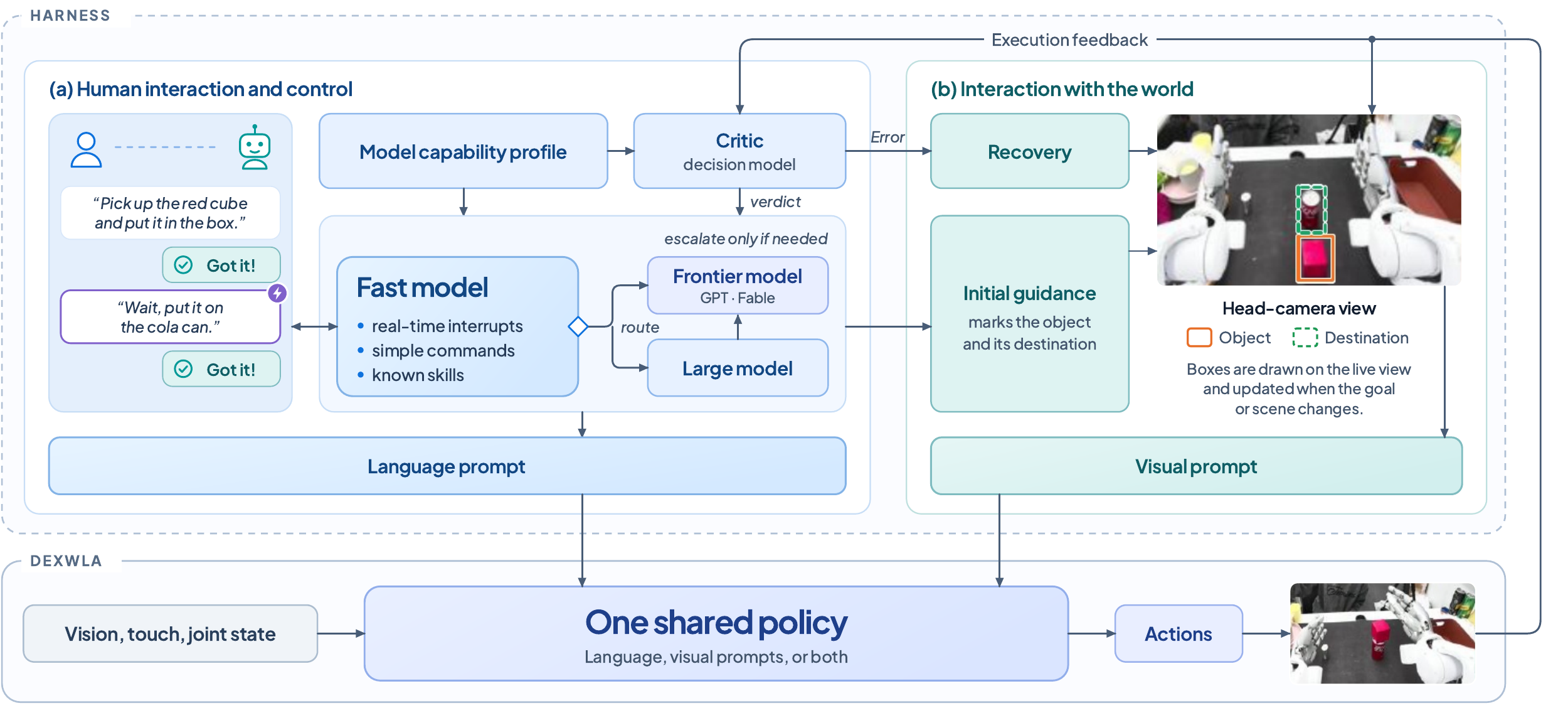}
    \caption{\textbf{Agentic DexWLA.}
    (a) The harness supports real-time, interruptible interaction. A fast model
    handles requests itself and reacts immediately, routing complex intents
    to a large model as needed; either can consult a frontier model for further
    understanding and planning.
    A model capability profile informs instruction selection and critic
    assessment. (b) Visual prompts mark the object (solid orange) and
    destination (dashed green) for initial guidance and critic-triggered recovery.
    Language, visual prompts, or both guide one shared DexWLA policy,
    which generates actions from vision, touch, and joint state.
    Execution feedback returns to the harness to inform subsequent
    decisions and prompt updates.}
    \label{fig:agentic_dexwla}
\end{figure}

This section elaborates on our agentic harness, which connects VLMs to DexWLA through
language and visual prompts.
The overview is in Figure~\ref{fig:agentic_dexwla}.
Section~\ref{sec:dexwla_harness} introduces the harness, emphasizing
interruptible interaction and adaptive model routing.
Section~\ref{sec:dexwla_recovery} builds on DexWLA's visual-prompt
training to explain guidance from the first attempt through recovery.

\subsection{Overview of the Harness}
\label{sec:dexwla_harness}

The harness is organized around the ways DexWLA can be instructed and
evaluated (Figure~\ref{fig:agentic_dexwla}). It maintains the current
user goal, selects a model to interpret and refine it, and conveys the
resulting decisions through language and visual prompts. DexWLA supplies
the core motor capability, combining these prompts with sensory feedback
to generate arm and finger actions throughout the task.
For example, when asked to follow a moving hand, DexWLA can reverse
its motion as the palm changes direction without waiting for a new
instruction (Section~\ref{sec:exp-corrective-response}).

\noindent\textbf{Interruptible interaction.}
Users often refine a request or change the goal while a task is underway.
To support this, the harness communicates in full duplex, listening while
the robot acts and speaks, so that acknowledgments, interruptions, and
corrections can happen at any point. It then updates the instruction and any
associated visual markers, so subsequent DexWLA actions follow the revised
intent.
Figure~\ref{fig:agentic_dexwla}(a) illustrates this exchange when the
user redirects the red cube from a box to the top of a cola can.
Section~\ref{sec:exp-voice-latency} measures the time from the end of a
spoken utterance to the harness's decision.

\noindent\textbf{Adaptive model routing.}
This interaction calls for different balances of reasoning capability and
response speed. A brief correction needs a timely interpretation, whereas
an unfamiliar request may require more extensive reasoning about the scene
and the next subtask. The harness therefore routes requests according to
their reasoning demands and the responsiveness needed during execution.
A fast model handles interruptions, simple commands, and familiar skills
itself. To keep the robot responsive to the user, it also decides when
to halt the ongoing action and when to pass a request on. More demanding
decisions go to a large model, and either model can consult a frontier
model when needed.
The selected model expresses its decision through the language and spatial
cues that DexWLA has been trained to follow. All routes guide the same
learned policy, which generates actions from the current sensory state.

\noindent\textbf{Capability-aware feedback.}
To keep these decisions grounded in DexWLA's motor capabilities, the VLMs
and the critic share a \emph{model capability profile} built from
closed-loop simulations across objects and layouts. The profile helps
the VLMs select feasible subgoals and gives the critic observable criteria
for completion. The critic checks execution against the current goal and
returns its verdict to the VLMs. Detected errors also trigger recovery,
linking the assessment to an update of the guidance supplied to DexWLA.
In the puzzle game (Section~\ref{sec:exp-puzzle-game}), this feedback
helps the harness decide when to mark a displaced tile for correction.

\subsection{Visual Prompting for Guidance and Recovery}
\label{sec:dexwla_recovery}

Visual prompting builds on DexWLA's training for multimodal instruction
following. The data pipeline combines hierarchical language supervision
with visual prompting tasks that ground instructions in image coordinates
(Section~\ref{sec:data-pipeline}). The harness supplies object and
destination cues through the visual-prompt interface learned by DexWLA.
DexWLA processes the marked image through
its visual backbone and uses the resulting context to generate actions.

\begin{figure}[t]
    \centering
    \includegraphics[width=0.85\linewidth]{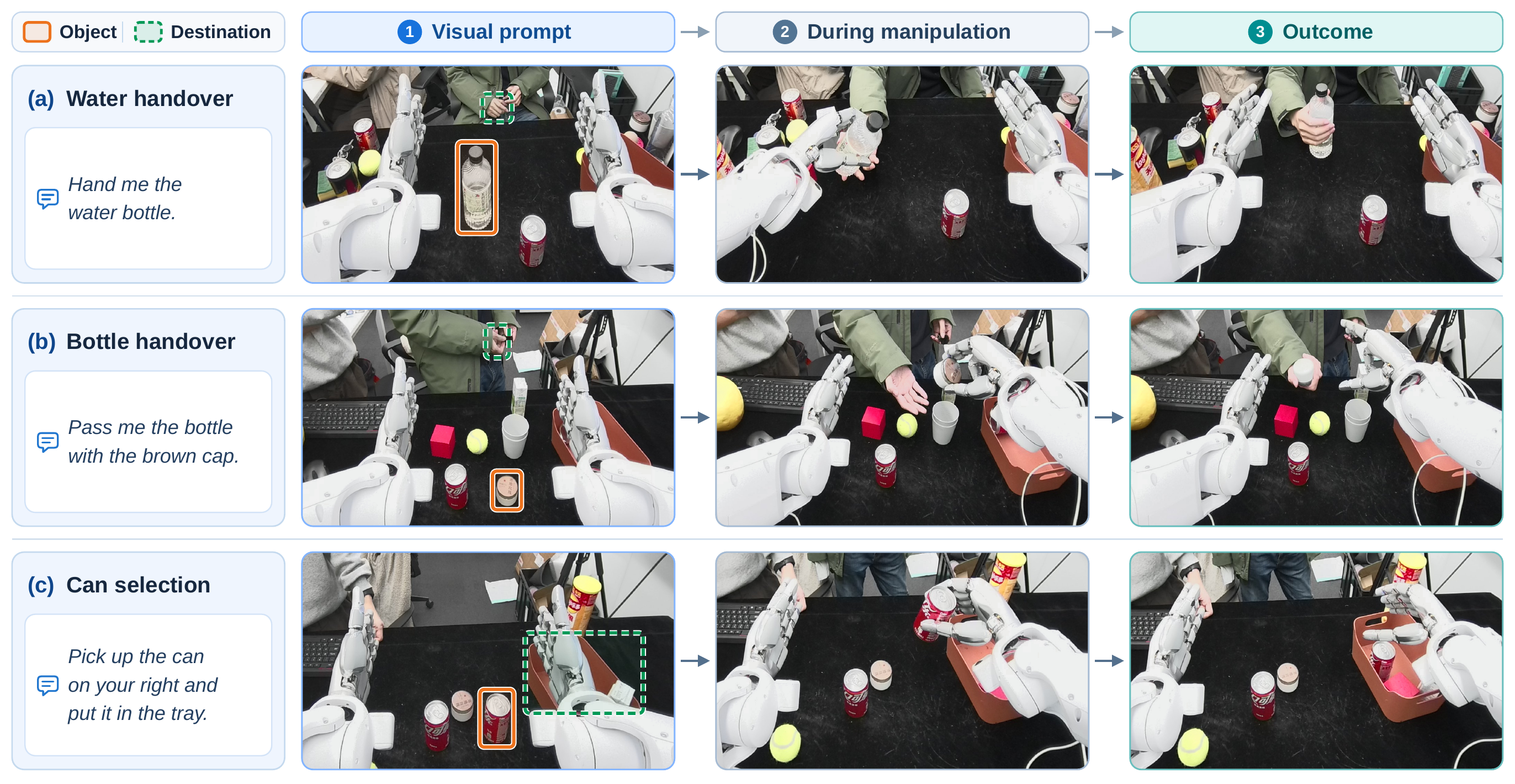}
    \caption{\textbf{Visual prompts across manipulation tasks.}
    Each row shows three frames from the robot's head camera:
    the visual prompt given to the policy, manipulation in progress, and
    the outcome. The robot hands over a water bottle in (a) and a bottle
    with a brown cap in (b). In (c), it places the can on its right in
    the tray, leaving the other can on the table. Solid orange and dashed
    green boxes mark the object and destination, respectively.}
    \label{fig:dexwla_visual_prompts}
\end{figure}

\noindent\textbf{Initial guidance.}
The harness can provide a visual prompt from the first attempt, on its
own or together with language. Spatial marks specify the object and
destination directly, while language can supply the desired action and
placement relation. In Figure~\ref{fig:dexwla_visual_prompts}(a,b),
the destination marker identifies the recipient's hand in both handovers,
while the object marker specifies which bottle to pass. In (c), the
object marker grounds the phrase ``on your right'' in the robot's view,
distinguishing the requested can from the one beside it.

\noindent\textbf{Critic-guided recovery.}
When the critic detects that execution has deviated from the requested
outcome, its verdict guides the next update to the language prompt, the
visual prompt, or both. The harness locates
the relevant object and destination in a fresh view, preserving the
task goal while adapting the guidance to their current positions.
DexWLA then generates the next attempt from the updated observation and
prompt, using the same learned policy with its weights fixed. The critic
checks the new outcome to determine whether the task can proceed.
Changes in user intent use the same prompt-update mechanism, with the
newly requested goal replacing the previous one.
A displaced puzzle tile can likewise require a new visual prompt even
though the final goal is unchanged. The harness can mark the original
cell to undo the displacement or the intended destination to finish
the slide (Figure~\ref{fig:puzzle-game-correction}).

\FloatBarrier

\section{Experiment}
\label{sec:exp}
We evaluate DexWLA from large-scale data learning to agentic
dexterous manipulation. Our experiments are designed to address
the following four research questions.

\begin{enumerate}[label=\textbf{Q\arabic*.},leftmargin=*,nosep]
    \item How does scaling egocentric human video during pre-training
    and post-training affect downstream performance and generalization?
    \item How well does DexWLA generalize across diverse robotic
    embodiments and hand morphologies in simulation?
    \item Can DexWLA reliably perform real-world dexterous tasks
    requiring precise contact, tactile feedback, memory, and
    long-horizon execution?
    \item How effectively do the harness and DexWLA work together when
    user intent or the physical scene changes during a task?
\end{enumerate}
To answer these questions, we progressively evaluate DexWLA from large-scale pre-training to real-world deployment and agentic execution. We begin with the training setup (\textbf{Section~\ref{sec:exp-training-setup}}) and pre-training scaling laws (\textbf{Section~\ref{sec:exp-pretraining-scaling}}), followed by cross-embodiment evaluations in simulation (\textbf{Section~\ref{sec:exp-simulation}}). We then investigate real-world dexterous manipulation, zero-shot generalization, tactile exploration, and post-training data scaling (\textbf{Section~\ref{sec:exp-real-world}}). Finally, we evaluate how Agentic DexWLA interprets spoken requests, adjusts ongoing movements, and completes tasks under disturbances (\textbf{Section~\ref{sec:exp-agentic}}).

\subsection{Training Setup}
\label{sec:exp-training-setup}
DexWLA is trained in two stages, pre-training and multi-modal mid-training, each for one full epoch with \texttt{bfloat16} mixed precision and \texttt{torch.compile}. Additional implementation details, training throughput,
and inference latency measurements are provided in
Appendix~\ref{apd:infra}.
During pre-training, we pack heterogeneous egocentric human, robot, VQA, and text samples into fixed $24{,}576$-token contexts ($99.6\%$ token utilization) with zero-drop overflow buffering, document-isolated FlexAttention~\citep{flexattention} masks, per-sample M-RoPE resets, and bucket-padded vision batches.
Mid-training instead uses fixed-shape batched training with length-bucketed text padding to accommodate the uniform tactile, visual memory, and 3D world-query streams.
We employ a hybrid optimizer combining Distributed Muon~\citep{muon,liu2025muon} and AdamW~\citep{loshchilov2019adamw}, with a WSD schedule~\citep{hu2024minicpm} incorporating cosine decay and distinct learning rates for the backbone and the Action Expert.
Both stages jointly optimize action flow matching alongside auxiliary world-modeling losses under modality dropout, taking $\sim$4 days of wall-clock time for pre-training and $\sim$1 day for mid-training.

\subsection{Pre-Training Scaling with Egocentric Human Video}
\label{sec:exp-pretraining-scaling}
\begin{figure}[tbp]
    \centering
    \includegraphics[width=0.88\linewidth]{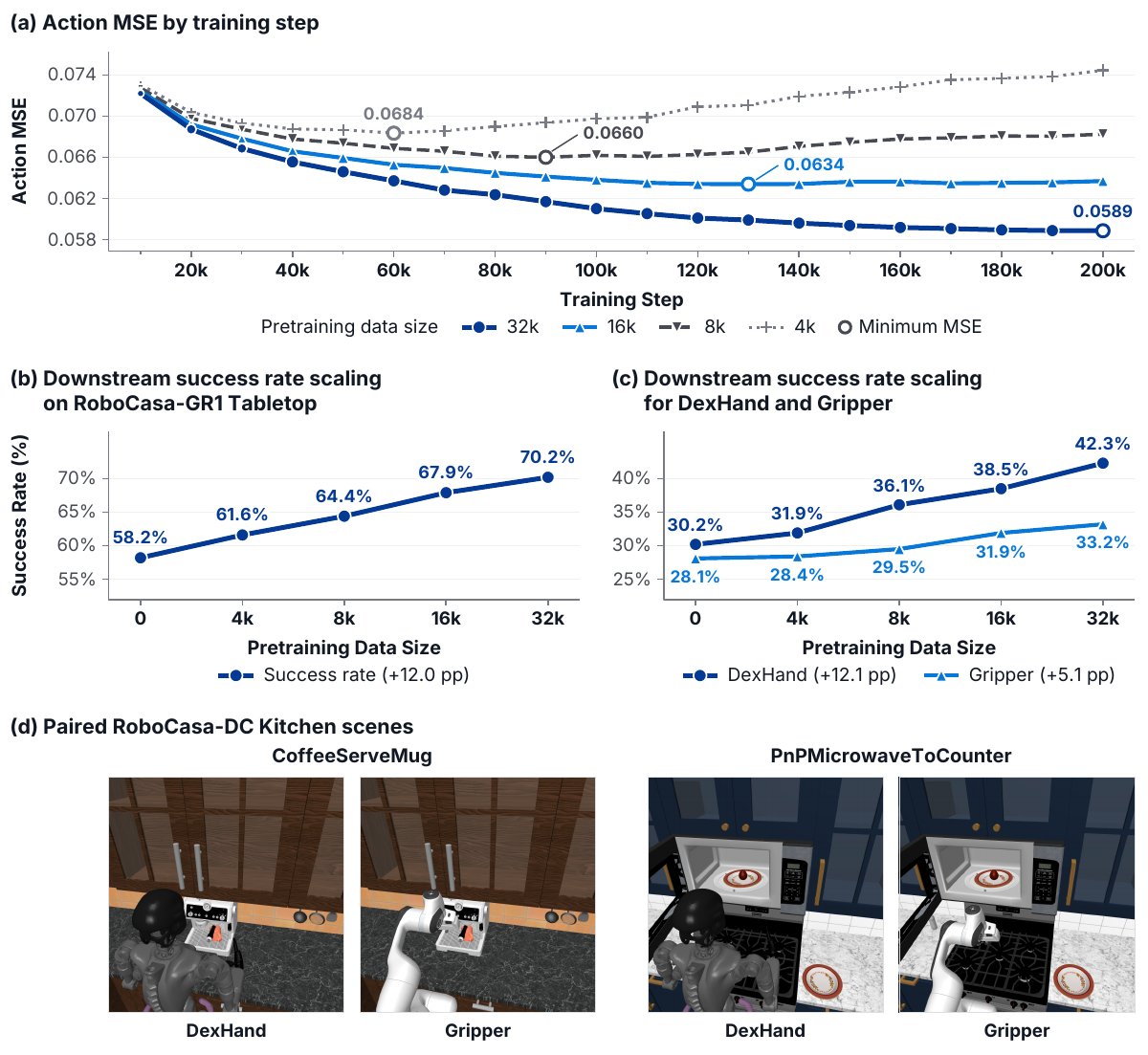}
    \caption{\textbf{Effect of egocentric pre-training data scale on action prediction and downstream manipulation performance.}
All models are pre-trained only on egocentric human videos.
\textbf{(a)} Validation action mean squared error (MSE) over 200k training steps across four data scales (4k, 8k, 16k, and 32k). Open circles indicate the minimum MSE of each curve.
\textbf{(b)} Scaling egocentric pre-training data from 0 to 32k increases the success rate on RoboCasa-GR1 Tabletop from 58.2\% to 70.2\%.
\textbf{(c)} On RoboCasa-DC, the same increase yields success rate gains of 12.1 and 5.1 percentage points for the dexterous hand and the gripper, respectively, highlighting the greater benefit of egocentric pre-training for dexterous hands.
\textbf{(d)} Matched simulation scenes used for the cross-embodiment evaluation in (c), where a dexterous hand and a parallel-jaw gripper perform identical tasks (CoffeeServeMug and PnPMicrowaveToCounter).}
\label{fig:pretraining_scaling}
\end{figure}

To investigate how large-scale egocentric human video pre-training shapes dexterous manipulation policies, we conduct a controlled data-scaling study across $4\text{k}$, $8\text{k}$, $16\text{k}$, and $32\text{k}$ hours of egocentric human demonstrations, alongside a $0$-hour VLM-initialized baseline.
All models share the same architecture and optimization recipe, and are evaluated along three axes: held-out pre-training validation loss, closed-loop downstream fine-tuning performance, and cross-embodiment transfer between dexterous hands and grippers (Figure~\ref{fig:pretraining_scaling}).

\textbf{Validation Loss Scaling and Overfitting Dynamics.}
Figure~\ref{fig:pretraining_scaling}(a) tracks held-out Action MSE over $200\text{k}$ training steps across pre-training data scales.
Scaling the egocentric corpus exhibits two consistent effects: every doubling of data shifts the entire validation curve downward and substantially delays the onset of overfitting.
The $4\text{k}$-hour model overfits after $60\text{k}$ steps ($0.0684$), whereas the $8\text{k}$- and $16\text{k}$-hour models delay optima to $90\text{k}$ ($0.0660$) and $130\text{k}$ steps ($0.0634$).
By contrast, the $32\text{k}$-hour model decreases monotonically to $0.0589$ at $200\text{k}$ steps without saturating or overfitting.

\textbf{Downstream Fine-Tuning Scaling.}
To verify that lower validation error translates into better closed-loop control, we fine-tune each checkpoint on the $24$-task RoboCasa-GR1 Tabletop benchmark.
In Figure~\ref{fig:pretraining_scaling}(b), success rate increases monotonically and roughly log-linearly with pre-training scale, rising from $58.2\%$ ($0$ hours) to $70.2\%$ ($32\text{k}$ hours), a $+12.0\%$ gain over the scratch baseline.
The continued $+2.3\%$ gain from $16\text{k}$ to $32\text{k}$ hours mirrors Figure~\ref{fig:pretraining_scaling}(a), confirming that scaling egocentric data yields sustained closed-loop returns well into the tens-of-thousands-of-hours regime.

\textbf{Cross-Embodiment Transfer: Dexterous Hands vs.\ Grippers.}
We evaluate DexWLA on RoboCasa-DC Kitchen~\citep{son2026seetraceactvisibilityawarelatentplanning}, which pairs $24$ kitchen tasks in identical scenes differing only in robot embodiment (Figure~\ref{fig:pretraining_scaling}(d)), to examine whether the transfer efficiency of egocentric pre-training varies between a dexterous hand and a parallel-jaw gripper.
We fine-tune each checkpoint ($0$ to $32\text{k}$ hours) identically on both embodiments under matched downstream supervision.
In Figure~\ref{fig:pretraining_scaling}(c), both embodiments start from comparable scratch performance but diverge sharply with scale: at $32\text{k}$ hours, the dexterous hand rises monotonically to $42.3\%$ ($+12.1\%$), whereas the gripper reaches $33.2\%$ ($+5.1\%$), yielding a $2.4\times$ larger gain for dexterous hands.
We attribute this gap to morphological alignment: egocentric videos capture multi-finger pre-shaping, coordinated articulation, and multi-point stabilization that dexterous hands can exploit, whereas \(1\)-DoF parallel-jaw grippers discard much of this fine-grained manipulation prior.

\subsection{Simulation Experiments}
\label{sec:exp-simulation}
We evaluate DexWLA on four simulation benchmarks for dexterous manipulation, covering three general-purpose dexterous manipulation benchmarks-\textbf{Bench2Dex}~\citep{yang2026bench2dex} (26 long-horizon bimanual tasks across four generalization dimensions), \textbf{RoboCasa-GR1}~\citep{nasiriany2024robocasa,bjorck2025grootn1} (24 tabletop tasks on the Fourier GR-1 humanoid involving novel object rearrangement and articulated-object interaction), and \textbf{DexJoCo}~\citep{wang2026dexjoco} (11 functionally grounded single-arm and bimanual tasks)-as well as \textbf{MoMaInf Kitchen10}~\citep{momainf2026}, also developed by the Sharpa team and featuring 22-DoF Sharpa W01 hands.
All four benchmarks require fine-tuning on the pretrained DexWLA.

\begin{table}[t]
\centering
\caption{\textbf{Unified simulation benchmark comparison across Bench2Dex (vision-only), RoboCasa-GR1, and DexJoCo.} Each sub-table shows the top-8 entries ordered from highest to lowest by its primary metric (composite Score for the Bench2Dex vision-only leaderboard; overall SR for RoboCasa-GR1 24 tasks and DexJoCo 11 tasks under \texttt{Rand-Obj}). All metrics are rounded to one decimal place.}
\label{tab:sim_benchmarks}

\fontsize{8pt}{9pt}\selectfont
\setlength{\tabcolsep}{2.5pt}
\renewcommand{\arraystretch}{1.12}
\renewcommand{\tabularxcolumn}[1]{m{#1}}
\newcommand{\simPolicy}[3][\linewidth]{%
  #2\par
  {\setlength{\hsize}{#1}\fontsize{8pt}{9.5pt}\selectfont\citep{#3}\par}%
}

\begin{tabularx}{\linewidth}{@{\hspace{\tabcolsep}\extracolsep{\fill}}
  >{\hsize=1.04\hsize\linewidth=\hsize\raggedright\arraybackslash}X c c
  @{\hspace{0.8em}}
  >{\hsize=0.82\hsize\linewidth=\hsize\raggedright\arraybackslash}X c
  @{\hspace{0.8em}}
  >{\hsize=1.14\hsize\linewidth=\hsize\raggedright\arraybackslash}X c}
\toprule
\multicolumn{3}{c}{\textbf{Bench2Dex (Vision-Only)}} &
\multicolumn{2}{c}{\textbf{RoboCasa-GR1}} &
\multicolumn{2}{c}{\textbf{DexJoCo}} \\
\cmidrule(lr){1-3} \cmidrule(lr){4-5} \cmidrule(lr){6-7}
\textbf{Policy} & \textbf{SR (\%)} & \textbf{Score} &
\textbf{Policy} & \textbf{SR (\%)} &
\textbf{Policy} & \textbf{SR (\%)} \\
\midrule
\rowcolor{gray!12}
DexWLA & \textbf{68.1} & \textbf{77.3} &
DexWLA & \textbf{85.1} &
DexWLA & \textbf{83.9} \\

\simPolicy{TouchWAM-vision-only}{zhou2026touchwam} & 63.9 & 74.8 &
\simPolicy{$R^2$-WAM}{liu2026r2wam} & 84.7 &
\simPolicy{TouchWAM-vision-only}{zhou2026touchwam} & 80.4 \\

\simPolicy{DexMan}{shi2026dexman} & 56.4 & 68.7 &
\simPolicy{WorldBridge}{cen2026worldbridge} & 82.8 &
\simPolicy{HWM-0}{wang2026hwm0} & 78.1 \\

\simPolicy{HWM-0}{wang2026hwm0} & 57.4 & 67.2 &
\simPolicy{Phoenix}{zheng2026phoenix} & 82.7 &
\simPolicy{SageVLA-D0-S1}{zhu2026sagevlad0} & 66.2 \\

\simPolicy{WorldScape-Policy-2.5}{su2026worldscape2} & 51.8 & 66.4 &
\simPolicy{CF-WAM}{yuan2026cfwam} & 82.5 &
\simPolicy{ME-Dex-1.0}{zhang2026medex} & 65.3 \\

\simPolicy{GigaWorld-Policy-0.6}{ma2026gigaworld06} & 51.4 & 64.6 &
\simPolicy{VLD-WAM (DiT-L)}{huang2026vldwam} & 82.2 &
\simPolicy{ARPG}{xu2026arpg} & 61.3 \\

\simPolicy{Phoenix-MWA}{zheng2026phoenix} & 45.6 & 59.1 &
\simPolicy{LAWA}{li2026lawa} & 80.8 &
\simPolicy{DexForesight}{dexforesight} & 60.5 \\

\simPolicy{IsoVLA-1}{isotopicai2026isovla1} & 34.4 & 50.7 &
\simPolicy{Nexus-VLA}{guan2026nexusvla} & 80.5 &
DECO.p\par
{\fontsize{8pt}{9.5pt}\selectfont
\resizebox{\linewidth}{!}{\citep{li2026deco,zhang2026medex}}\par} & 57.8 \\
\bottomrule
\end{tabularx}
\end{table}

\subsubsection{Bench2Dex}
\label{sec:exp-bench2dex}
\subparagraph{Protocol.}
Bench2Dex evaluates bimanual dexterous manipulation across 26 multi-stage tasks under four perturbation channels-\texttt{None} (in-distribution), \texttt{Equi.} (equivariant geometric perturbations), \texttt{Inv.} (invariant visual and environmental perturbations), and \texttt{Full} (combined perturbations with unseen initial states)-for 50 episodes per channel. Following the official Bench2Dex evaluation protocol, we evaluate DexWLA using vision-only observations (head and two wrist RGB views, proprioception, and task instruction), with one fixed task-specific checkpoint evaluated identically across all four channels. Performance is measured by four-channel macro-averaged Success Rate (SR), Latched Stage Completion Rate (LSCR), and Efficiency (Eff., ratio of expert steps to successful rollout steps). The official leaderboard score is \mbox{$0.45\,\text{SR} + 0.45\,\text{LSCR} + 10\,\text{Eff.}$}
\subparagraph{Results.}
As shown in Table~\ref{tab:sim_benchmarks} (left), DexWLA achieves \textbf{68.12\%} mean SR (3,542/5,200 stable successes; \texttt{None} 72.54\%, \texttt{Equi.} 62.08\%, \texttt{Inv.} 69.08\%, \texttt{Full} 68.77\%), \textbf{82.80\%} mean LSCR, \textbf{0.943} efficiency, and a composite Score of \textbf{77.34}, ranking \textbf{\#1 among all vision-only policies} on the Bench2Dex leaderboard.
Moreover, DexWLA exhibits strong robustness under domain shifts, with SR dropping by only 3.46\% on \texttt{Inv.} and 3.77\% on \texttt{Full} relative to \texttt{None}.
Notably, on the three tasks using the Sharpa W01 hand, DexWLA leads all ranked leaderboard policies with a mean SR of \textbf{41.50\%} (249/600) despite using vision-only inputs, outperforming the strongest vision-only and visuotactile baselines by \textbf{+13.67\%} and \textbf{+9.67\%}, respectively.

\subsubsection{RoboCasa-GR1}
\label{sec:exp-robocasa-gr1}
\subparagraph{Protocol.}
RoboCasa-GR1 evaluates generalist humanoid manipulation on the Fourier GR-1 embodiment (bimanual arms, waist, and dexterous hands) across 24 tabletop tasks: 18 novel object-rearrangement pick-and-place (\texttt{PnP}) tasks and 6 articulated-object manipulation tasks (cabinets, drawers, and microwaves). We fine-tune a single multi-task DexWLA policy on the official 24-task demonstration suite and evaluate success rates across all 24 tasks (50 episodes per task, 1,200 episodes per evaluation run).
\subparagraph{Results.}
As reported in Table~\ref{tab:sim_benchmarks} (middle), our DexWLA model achieves \textbf{85.08\%} overall success across the 24 RoboCasa-GR1 tabletop tasks, setting a new state of the art. It surpasses Nexus-VLA (\textbf{80.5\%}) by \textbf{+4.58\%}, while also outperforming strong recent world action models including LAWA (\textbf{80.8\%}), VLD-WAM (DiT-L, \textbf{82.2\%}), CF-WAM (\textbf{82.5\%}), Phoenix (\textbf{82.7\%}), WorldBridge (\textbf{82.8\%}), and $R^2$-WAM (\textbf{84.7\%}).

\subsubsection{DexJoCo}
\label{sec:exp-dexjoco}
\subparagraph{Protocol.}
DexJoCo is a MuJoCo-based~\citep{todorov2012mujoco} benchmark comprising 11 functionally grounded dexterous manipulation tasks-6 single-arm tool-use and manipulation tasks and 5 bimanual coordination tasks. We evaluate a multi-task DexWLA policy under the official DexJoCo asynchronous evaluation protocol (\texttt{Rand-Obj} object-placement randomization) across three random seeds, with 50 consecutive episodes per task per seed (150 episodes per task, \textbf{1,650 episodes} in total).
\subparagraph{Results.}
Table~\ref{tab:sim_benchmarks} (right) summarizes our DexJoCo evaluation. Our DexWLA model achieves an overall success rate of \textbf{83.94\%} (1,385 / 1,650), outperforming the strongest prior method TouchWAM-vision-only (80.4\%) by \textbf{+3.54\%}, HWM-0 (78.1\%) by \textbf{+5.84\%}, SageVLA-D0-S1 (66.2\%) by \textbf{+17.74\%}, ME-Dex-1.0 (65.3\%) by \textbf{+18.64\%}, DexForesight (60.5\%) by \textbf{+23.44\%}, and DECO.p (57.8\%) by \textbf{+26.14\%}. Across task groups, DexWLA reaches \textbf{87.89\%} (791 / 900) on single-arm tasks and \textbf{79.20\%} (594 / 750) on bimanual tasks, while tight-tolerance bimanual Assembly (36.0\%) remains the primary bottleneck.
\subsubsection{MoMaInf Kitchen10}
\label{sec:exp-momainf-kitchen10}

\subparagraph{Protocol.}
MoMaInf Kitchen10 evaluates dexterous manipulation on 10 kitchen tasks using a simulated Sharpa D01 robot equipped with two Sharpa W01 hands. The tasks include retrieving a bowl from a cabinet and placing a mug in a refrigerator. Each policy is fine-tuned for 30,000 steps using 300 demonstrations per task. We evaluate one checkpoint per policy across all 10 tasks using the same MoMaInf task specifications. Given a language instruction, proprioceptive state, and RGB images from the head and both wrist cameras, the policy outputs 66-dimensional actions at 60\,Hz. For this evaluation, we use the \texttt{Unseen-1000} split and run 100 closed-loop episodes per task with seeds held out from training. We benchmark DexWLA against 11 competing VLA and world-action baselines: SageVLA-A2~\citep{ma2026sagevlaa2}, OpenWAM~\citep{wang2026openwam}, LingBot-VLA2~\citep{wu2026lingbotvla2}, GR00T~N1.7, $\pi_{0.5}$ delta, X-VLA~\citep{zheng2025xvla}, Xiaomi-R1~\citep{guo2026xiaomir1}, FastWAM~\citep{yuan2026fastwam}, InternW0-Delta~\citep{miao2026internw0delta}, Spirit-1.8~\citep{spiritai2026spirit18}, and Dexmal-DM05~\citep{dexmal2026dm05}. We report the mean success rate across the 10 tasks. Simulation details and rollout keyframes are provided in Appendix~\ref{app:kitchen10_sim}.

\begin{figure}[!htbp]
    \centering
    \includegraphics[width=\linewidth]{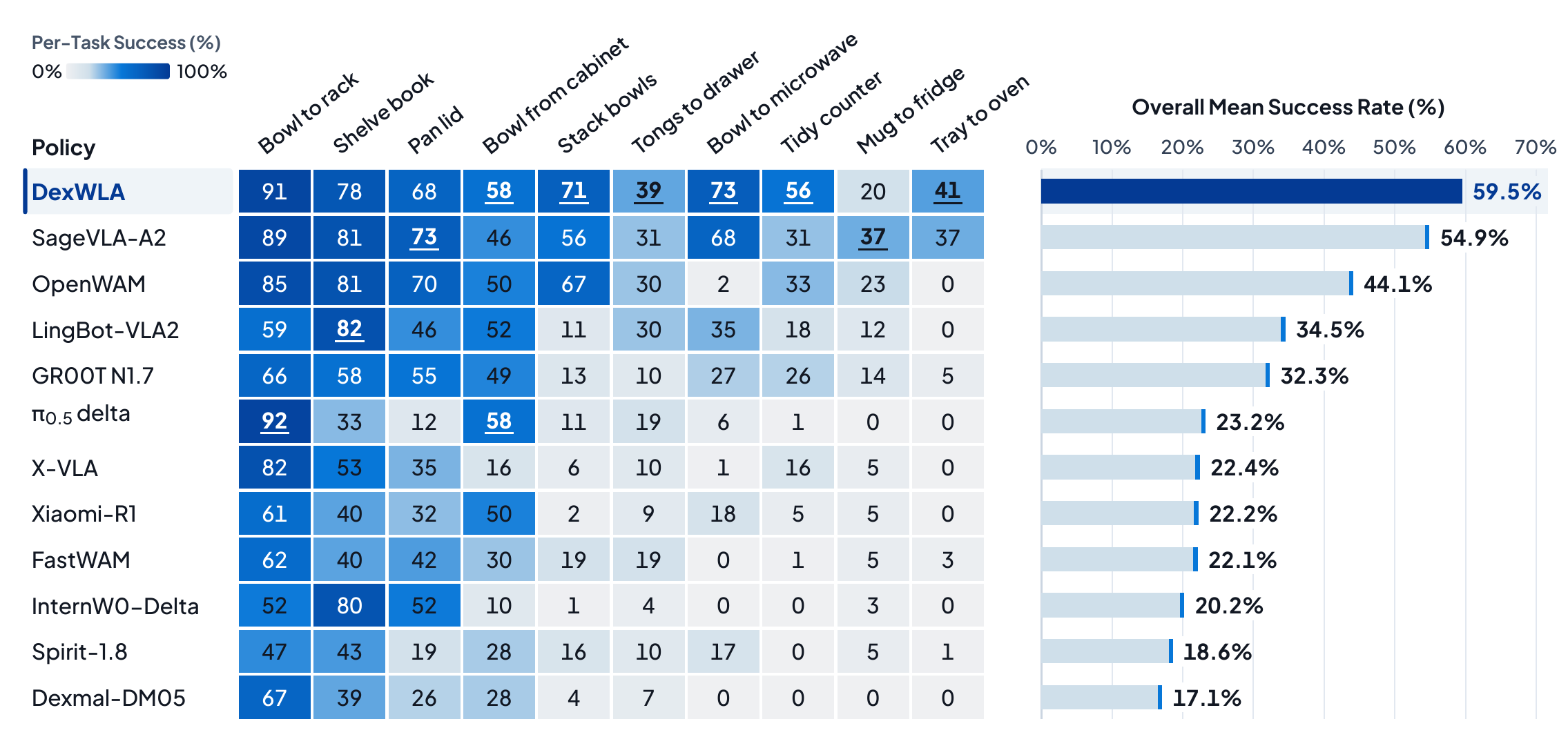}
    \caption{\textbf{Per-task and overall performance on MoMaInf Kitchen10.}
    \textbf{Left:} Per-task success rates (\%) over 100 episodes on the \texttt{Unseen-1000} split, with underlined values indicating the best performance per task; DexWLA achieves the highest or joint-highest success rate on \textbf{6 of 10 tasks}, with a maximum improvement of \textbf{23} percentage points over the strongest competing policy on \emph{Tidy counter}.
    \textbf{Right:} Overall mean success rate across all 10 tasks; DexWLA ranks first among 12 policies at \textbf{59.5\%}, outperforming the strongest baseline, SageVLA-A2~\citep{ma2026sagevlaa2}, by \textbf{4.6} percentage points.}
    \label{fig:kitchen10_overall}
\end{figure}

\subparagraph{Results.}
As shown in Figure~\ref{fig:kitchen10_overall}, DexWLA ranks first among 12 policies on MoMaInf Kitchen10, achieving a mean SR of \textbf{59.5\%} (595/1,000 episodes). It outperforms SageVLA-A2 (54.9\%) and OpenWAM (44.1\%) by \textbf{4.6\%} and \textbf{15.4\%}, respectively. The per-task breakdown in Figure~\ref{fig:kitchen10_overall} (left) shows that DexWLA achieves the best or joint-best performance
on \textbf{6 of 10 tasks}, with the largest gains over the strongest competing policies on \emph{Tidy counter}
(\textbf{+23\%}) and \emph{Tongs to drawer}
(\textbf{+8\%}).

\subsection{Real-World Experiments}
\label{sec:exp-real-world}
\begin{figure}[tbp]
    \centering
    \includegraphics[width=0.95\linewidth]{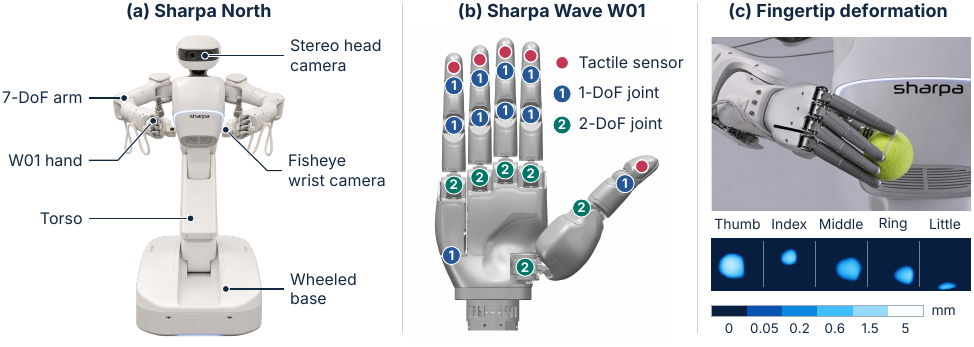}
    \caption{\textbf{Real-world platform and fingertip sensing.}
    (a)~Camera placement on Sharpa North.
    (b)~The W01 hand with active degrees of freedom marked at each joint.
    (c)~External view of a grasp and the corresponding deformation maps for all five fingertips.}
    \label{fig:real-platform}
\end{figure}

\subparagraph{Real-world platform.}
We then evaluate DexWLA on the \textbf{Sharpa North} bimanual dexterous platform. Figure~\ref{fig:real-platform} shows the cameras and tactile sensors on
Sharpa~North\platformnote{https://www.sharpa.com/pages/north}, the wheeled humanoid
we use for real-world evaluation.
Each of its two 7-DoF arms carries a 22-DoF Sharpa~W01\platformnote{https://www.sharpa.com/pages/w01}
hand with an optical tactile sensor in each fingertip.
By default, DexWLA receives three RGB views, one from the left eye of the head-mounted
stereo camera and one from each wrist-mounted fisheye camera.
It combines these views with measured joint angles and tactile feedback
from all ten fingertips.

\subsubsection{Zero-Shot Manipulation}
\label{sec:exp-midtrain-zero-shot}
We evaluate the DexWLA after mid-training on 10 real-world tasks without task-specific fine-tuning.
In addition to everyday manipulation tasks, we test whether DexWLA can grasp with the requested hand and select a target by name, color, or position. Across 100 trials (10 per task), DexWLA achieves a mean success rate of \textbf{65\%} (Table~\ref{tab:zero_shot_real_world}).
The robot completes all 10 grasps with the requested hand.
For target selection, the success rate is 80\% when the instruction specifies the object's position and 60\% for both name and color.
The two most challenging tasks are pulling out a tissue (10\%) and placing an object in a drawer (20\%).
Representative zero-shot rollouts are shown in Figure~\ref{fig:zeroshot-rollouts} of Appendix~\ref{app:zeroshot-rollouts}.

\begin{table}[t]
\centering
\caption{\textbf{Zero-shot real-world performance of DexWLA after mid-training.}
We evaluate the same checkpoint on 10 tasks without task-specific
fine-tuning and report the success rate (SR) over 10 trials per task.}
\label{tab:zero_shot_real_world}
\small
\setlength{\tabcolsep}{5 pt}
\renewcommand{\arraystretch}{1.12}
\begin{tabularx}{\linewidth}{lXcc}
\toprule
\textbf{Task Group} & \textbf{Task} &
\textbf{Successes / Trials} & \textbf{SR (\%)} \\
\midrule
\multirow{6}{*}{General manipulation}
 & Pull out a tissue                             &  1 / 10 &  10 \\
 & Place an object in a drawer                   &  2 / 10 &  20 \\
 & Stack blocks                                  &  6 / 10 &  60 \\
 & Press a button                                &  8 / 10 &  80 \\
 & Set a cup upright                             &  8 / 10 &  80 \\
 & Grasp a tennis ball                           & 10 / 10 & 100 \\
\midrule
\multirow{4}{*}{Instruction following}
 & Grasp with the specified hand (left or right) & 10 / 10 & 100 \\
 & Grasp the object specified by name            &  6 / 10 &  60 \\
 & Grasp the object specified by color           &  6 / 10 &  60 \\
 & Grasp the object specified by position        &  8 / 10 &  80 \\
\midrule
\rowcolor{gray!12}
\multicolumn{2}{l}{\textbf{Overall (10 tasks)}} &
\textbf{65 / 100} & \textbf{65} \\
\bottomrule
\end{tabularx}
\end{table}

\subsubsection{Contact-Rich Manipulation}
We then fine-tune the DexWLA after mid-training on demonstrations from across six contact-rich tasks spanning insertion, articulated manipulation, wiping, and spatial pose generalization.
We benchmark DexWLA %
against four strong external baselines-two generalist vision-language-action policies, {GR00T~N1.7} and {$\pi_{0.5}$}, and two tactile dexterous foundation policies, {FTP-1}~\citep{yuan2026ftp1} and {T-Rex}~\citep{niu2026trex}.

\subparagraph{Protocol.}
The benchmark comprises four tabletop and articulated manipulation
tasks (\textit{Insert Battery}, \textit{Wipe Bowl}, \textit{Close Bottle Cap},
and \textit{Open Cabinet}) and two tight-tolerance connector reinsertion
tasks (\textit{Reinsert USB} and \textit{Reinsert Type-C}).
Across the six tasks, we fine-tune all five policies single-task on a
total of 1,774 teleoperation demonstrations (201-459 episodes per task;
18.6\,h / 2.01M valid 30\,Hz visual-tactile frames paired with 60\,Hz
65-DoF actions, 20.8\,h raw; per-task statistics in
Appendix~\ref{app:fine-manipulation}).
For fair comparison, every policy shares the exact same frozen
per-session 98\%/2\% train/validation split restricted to annotated valid
execution segments and is trained for 30 epochs with a global batch size
of 256.
We evaluate all five policies over 20 trials per task under identical
physical setups and success criteria~\citep[cf.][]{xpolicylab2026}.
To assess spatial generalization, trials are evenly distributed across
four fixed positions and one randomized pose for \textit{Insert Battery}
and \textit{Close Bottle Cap} (four trials each), and three fixed positions
and one randomized pose for \textit{Open Cabinet} (five trials each).
\begin{figure}[tbp]
    \centering
    \includegraphics[width=1\linewidth]{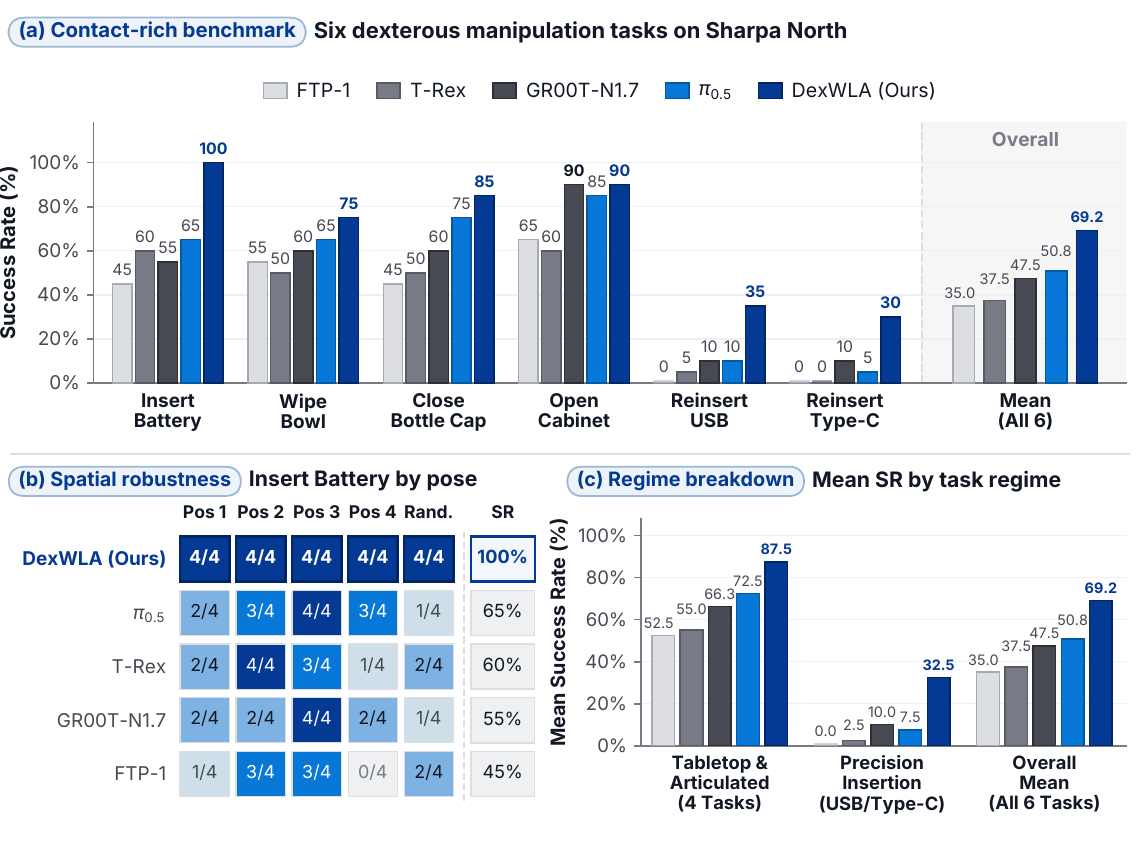}
    \caption{\textbf{Contact-rich real-world dexterous manipulation benchmark on Sharpa North (20 trials per task).}
    (a)~Per-task success rates across six contact-rich tasks together with the overall six-task mean: DexWLA reaches \textbf{69.2\%} mean SR, outperforming $\pi_{0.5}$ by \textbf{+18.4\%}, GR00T~N1.7 by \textbf{+21.7\%}, T-Rex by \textbf{+31.7\%}, and FTP-1 by \textbf{+34.2\%}.
    (b)~Per-pose success counts on {Insert Battery} (4 trials per pose): DexWLA achieves a uniform \textbf{4/4 across all four fixed poses and randomized poses} (100\%), whereas baselines degrade on edge and randomized poses.
    (c)~Mean success rate by manipulation regime: DexWLA leads both tabletop/articulated tasks (\textbf{87.5\%} vs.\ 72.5\% for $\pi_{0.5}$) and tight-tolerance precision insertion (\textbf{32.5\%}, \textbf{3.25$\times$} GR00T~N1.7 and \textbf{4.33$\times$} $\pi_{0.5}$).}
    \label{fig:realworld_core}
\end{figure}

\subparagraph{Results.}
Figure~\ref{fig:realworld_core} summarizes the six-task core real-world evaluation. Representative execution sequences across all six contact-rich
tasks, highlighting bimanual coordination and fine-grained
spatial alignment, are provided in
Appendix~\ref{app:fine-manipulation}. Three main findings emerge:
\begin{itemize}[leftmargin=1.4em, itemsep=2pt, topsep=2pt]
    \item \textbf{Consistent state-of-the-art performance across all six tasks.} DexWLA achieves an overall six-task mean success rate of \textbf{69.17\%} (83 / 120 trials), ranking first or tied for first on every single task and outperforming $\pi_{0.5}$ (50.83\%) by \textbf{+18.4\%}, GR00T~N1.7 (47.50\%) by \textbf{+21.67\%}, T-Rex (37.50\%) by \textbf{+31.67\%}, and FTP-1 (35.00\%) by \textbf{+34.17\%}. Notably, generalist vision-language-action pre-training paired with omni world modeling scales substantially better across diverse real-world tabletop geometries and precision tolerances than dedicated tactile baselines (FTP-1 and T-Rex), which trail by more than 31\%.
    \item \textbf{Uniform spatial robustness on contact-rich tasks.} Across the four tabletop and articulated manipulation tasks (Figure~\ref{fig:realworld_core}c), DexWLA averages \textbf{87.50\%}-surpassing $\pi_{0.5}$ (72.50\%) by \textbf{+15.00\%}, GR00T~N1.7 (66.25\%) by \textbf{+21.25\%}, T-Rex (55.00\%) by \textbf{+32.50\%}, and FTP-1 (52.50\%) by \textbf{+35.00\%}-reaching \textbf{100.0\%} on {Insert Battery}, \textbf{90.0\%} on {Open Cabinet}, \textbf{85.0\%} on {Close Bottle Cap}, and \textbf{75.0\%} on {Wipe Bowl}. On {Insert Battery} (Figure~\ref{fig:realworld_core}b), DexWLA solves \textbf{4/4 trials across every fixed position as well as randomized poses} (20 / 20), whereas $\pi_{0.5}$ and GR00T~N1.7 drop to 1/4 on randomized poses, T-Rex drops to 1/4 on Position~4 and 2/4 on randomized poses, and FTP-1 drops to 0/4 on Position~4.
    \item \textbf{Substantial gains on tight-tolerance precision insertion.} The relative advantage of DexWLA widens sharpest on millimeter-scale connector mating ({Reinsert USB} and {Reinsert Type-C}, Figure~\ref{fig:realworld_core}c), where baseline policies struggle to exceed 10.0\% (FTP-1 0.0\%, T-Rex 2.5\%, $\pi_{0.5}$ 7.5\%, GR00T~N1.7 10.0\%). In contrast, DexWLA achieves \textbf{35.0\%} on {Reinsert USB} and \textbf{30.0\%} on {Reinsert Type-C} (\textbf{32.50\%} regime mean-\textbf{3.25$\times$} GR00T~N1.7 and \textbf{4.33$\times$} $\pi_{0.5}$), demonstrating the value of visuotactile contact modeling and implicit 3D spatial foresight for fine contact-rich alignment.
\end{itemize}

\subsubsection{Long-Horizon and Memory-Conditioned Manipulation}
\label{sec:exp-real-longhorizon}

\subparagraph{Protocol.}
We keep the protocol aligned with the evaluation on the contact-rich benchmark. %
The two tasks are specifically:
\begin{itemize}[leftmargin=1.4em, itemsep=2pt, topsep=2pt]
    \item \textbf{Block Rearrangement (Memory-Conditioned).} A 20-trial memory-dependent manipulation task evenly split across two visually aliased initial configurations (\texttt{Pos 1} and \texttt{Pos 2}, 10 trials each), where the policy must recall earlier state history to determine the correct target rearrangement. All policies are fine-tuned on 210 demonstrations (1.6\,h / 169k valid 30\, Hz frames; 26.8\,s mean valid duration per episode).
    \item \textbf{Toolbox Packing (Long-Horizon).} A 10-episode sequential packing task in which the robot must pick, transfer, and place five distinct tools consecutively into a toolbox (50 tool-transfer and 50 tool-placement operations per policy without manual resets). We track both aggregate transfer/placement rates across all 50 operations and per-tool completion rates from \texttt{Tool 1} through \texttt{Tool 5}. Policies are fine-tuned on 298 multi-tool demonstrations totaling 12.5\,h of valid execution (1.35M 30\,Hz frames; 150.9\,s mean valid duration per episode, 12.9\,h raw).
\end{itemize}

\begin{figure}[tbp]
    \centering
    \includegraphics[width=0.95\linewidth]{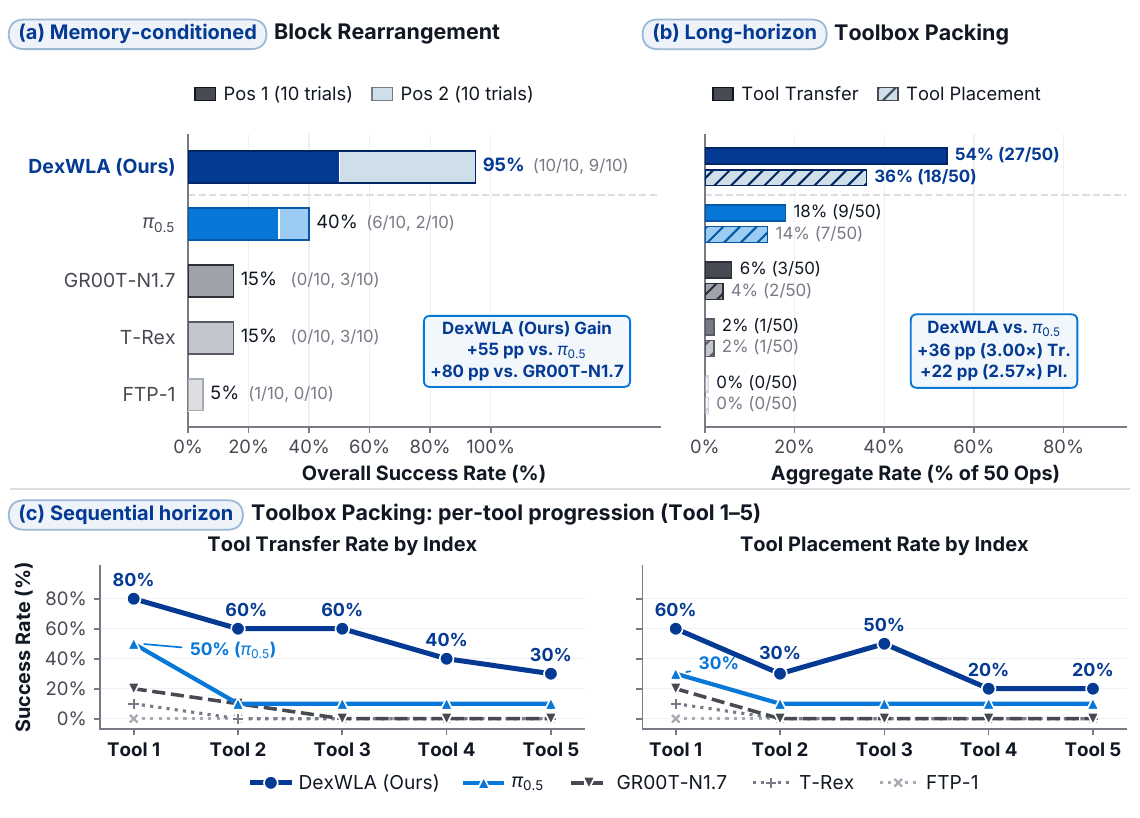}
    \caption{\textbf{Long-horizon and memory-conditioned real-world evaluation on Sharpa North.}
    (a)~{Block Rearrangement} across 20 trials (10 \texttt{Pos 1} + 10 \texttt{Pos 2}): memoryless baselines suffer severe asymmetric state aliasing, whereas DexWLA reaches \textbf{95\%} (10/10 on \texttt{Pos 1}, 9/10 on \texttt{Pos 2}), outperforming $\pi_{0.5}$ by \textbf{+55\%} and GR00T~N1.7 / T-Rex by \textbf{+80\%}.
    (b)~Aggregate tool transfer and placement rates on {Toolbox Packing} (50 total tool operations over 10 five-tool episodes): DexWLA achieves \textbf{54\%} transfer (27/50) and \textbf{36\%} placement (18/50), outperforming $\pi_{0.5}$ (18\% / 14\%) by \textbf{+36\%} (\textbf{3.00$\times$}) and \textbf{+22\%} (\textbf{2.57$\times$}).
    (c)~Per-tool sequential progression (\texttt{Tool 1} $\to$ \texttt{Tool 5}): DexWLA sustains reliable execution across all five consecutive tools (80\% $\to$ 30\% transfer; 60\% $\to$ 20\% placement), while baselines collapse to $\le$10\% after \texttt{Tool 1}.}
    \label{fig:realworld_long_horizon}
\end{figure}

\subparagraph{Results.}
Visualizations of memory-conditioned rearrangement
and sequential bimanual execution, together with per-tool
transfer success rates, are provided in
Appendix~\ref{app:long-horizon}. Figure~\ref{fig:realworld_long_horizon} presents the memory-conditioned and long-horizon real-world results:
\begin{itemize}[leftmargin=1.4em, itemsep=2pt, topsep=2pt]
    \item \textbf{Streaming memory eliminates perceptual state aliasing.} On {Block Rearrangement}, every memoryless baseline exhibits pronounced mode collapse toward a single initial layout: GR00T~N1.7 and T-Rex succeed only on \texttt{Pos 2} (0/10 vs.\ 3/10, 15.0\%), FTP-1 scores 1/10 vs.\ 0/10 (5.0\%), and $\pi_{0.5}$ skews toward \texttt{Pos 1} (6/10 vs.\ 2/10, 40.0\%). Equipped with decoupled streaming memory, DexWLA achieves near-perfect disambiguation-\textbf{10/10} on \texttt{Pos 1} and \textbf{9/10} on \texttt{Pos 2} (\textbf{95.0\%} overall)-outperforming $\pi_{0.5}$ by \textbf{+55.0\%}, GR00T~N1.7 and T-Rex by \textbf{+80.0\%}, and FTP-1 by \textbf{+90.0\%}.
    \item \textbf{Sustained multi-object execution over five consecutive tools.} On five-tool {Toolbox Packing} (Figure~\ref{fig:realworld_long_horizon}b,c), DexWLA achieves \textbf{54.0\%} aggregate transfer (27 / 50) and \textbf{36.0\%} aggregate placement (18 / 50), outperforming the strongest external baseline $\pi_{0.5}$ (18.0\% transfer / 14.0\% placement) by \textbf{+36.0\%} (\textbf{3.00$\times$}) and \textbf{+22.0\%} (\textbf{2.57$\times$}), and exceeding GR00T~N1.7 (6.0\% / 4.0\%) by \textbf{9.00$\times$} on both metrics, while T-Rex (2.0\% / 2.0\%) and FTP-1 (0.0\% / 0.0\%) stall almost completely. Across the five-tool sequence, DexWLA completes \textbf{8/10} transfers and \textbf{6/10} placements on \texttt{Tool 1} and maintains steady progress all the way through \texttt{Tool 5} (6/10, 6/10, 4/10, 3/10 transfers; 3/10, 5/10, 2/10, 2/10 placements), whereas every baseline drops to $\le$10\% beyond \texttt{Tool 1}. The decline later in these sequences motivates evaluating how the harness coordinates with DexWLA through a complete task under external disturbances (Section~\ref{sec:exp-puzzle-game}).
\end{itemize}

\begin{figure}[!t]
  \centering
  \includegraphics[width=0.94\linewidth]{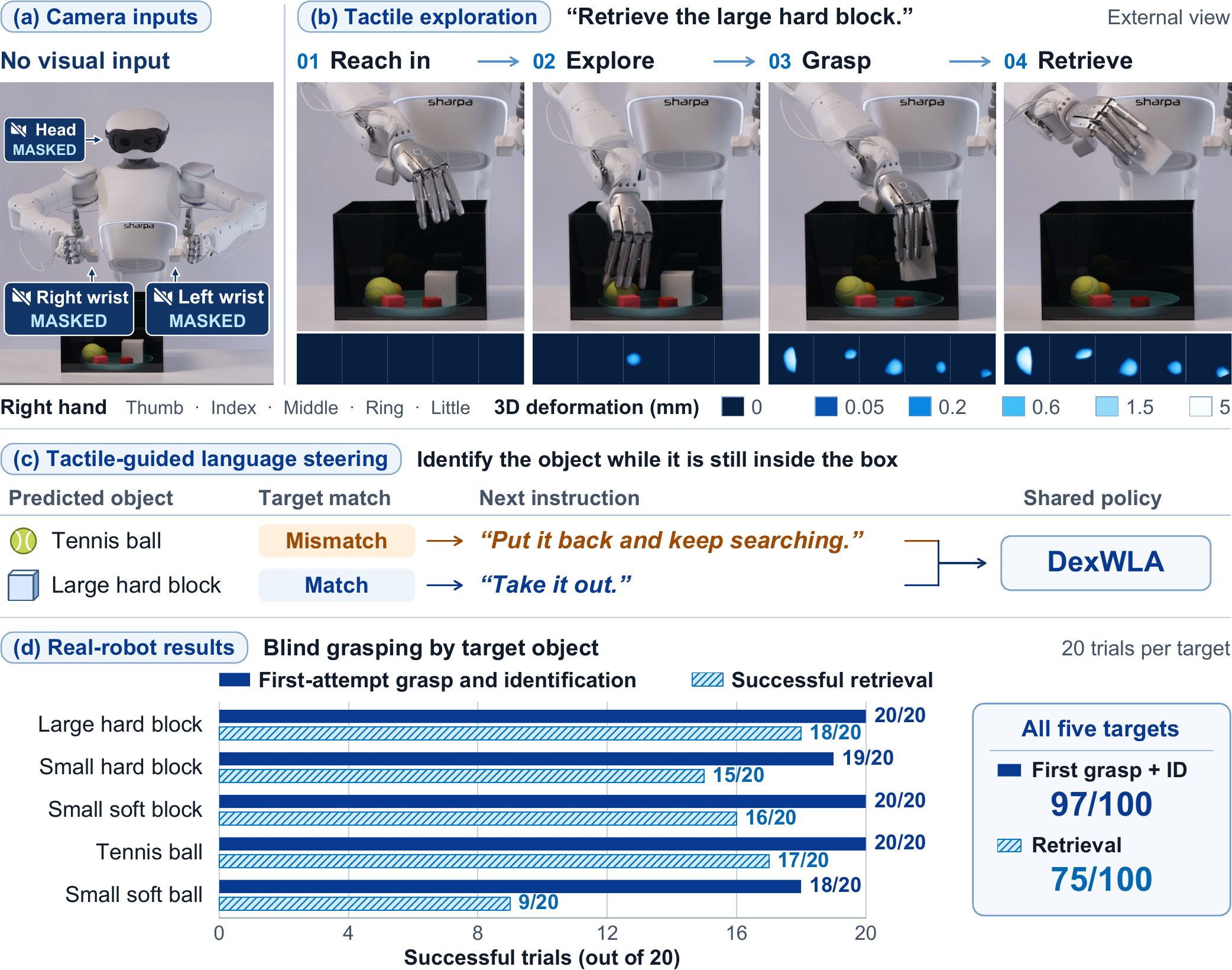}
  \caption{\textbf{Tactile-guided blind grasping.}
  (a) The head and both wrist cameras are masked.
  (b) External views are paired with right-hand deformation maps by action phase. The external camera is used only for visualization.
  (c) The predicted identity of the grasped object determines the next instruction while the target stays fixed.
  (d) Both outcomes are measured on the same 20 trials per target.}
  \label{fig:blind-results}
\end{figure}

\subsubsection{Tactile-Guided Blind Grasping}
\label{sec:tactile-blind-grasp}

In this task, we instruct Sharpa North to retrieve a specified object from a black box. Given a request such as \emph{``Retrieve the large hard block,''} the robot must identify and retrieve the target purely by touch from among five objects inside the box. These objects differ in size, shape, and stiffness, and their positions are varied across trials. With the head and both wrist cameras masked (Figure~\ref{fig:blind-results}a), fingertip sensors provide the only external feedback, while proprioception tracks arm and hand motion.

\subparagraph{Tactile-guided language steering.}
As the hand explores the box, fingertip contact signals when to retract and probe a new location (Figure~\ref{fig:blind-results}b).
After grasping an object, the robot lifts it off the box floor. While the object is still below the rim, a lightweight MLP predicts its identity from DexWLA encoder features.
This classifier achieves \textbf{91.5\%} accuracy on the validation set.
The controller uses this prediction to steer a single DexWLA policy (Figure~\ref{fig:blind-results}c).
For the request above, identifying a tennis ball prompts \emph{``Put it back and keep searching.''}
If the classifier instead identifies the large hard block, the controller issues \emph{``Take it out.''}

\subparagraph{Real-robot results.}
Sharpa North grasped and correctly identified the requested object on its first attempt in \textbf{97\%} of trials (97/100, Figure~\ref{fig:blind-results}d).
This rate reached \textbf{100\%} for the large hard block, the small soft block, and the tennis ball (20/20 each).
The robot lifted the target clear of the box in \textbf{75\%} of trials (75/100).
Retrieval rates were highest for the large hard block (\textbf{90\%}, 18/20) and the tennis ball (\textbf{85\%}, 17/20).
Appendix~\ref{app:blind-grasp} details the evaluation protocol and contact analysis.

\subsubsection{Post-Training Scaling}
\label{sec:exp-ego-scaling}

We investigate egocentric human video as a scalable source of supervision for dexterous manipulation. Specifically, we study how DexWLA’s task performance and generalization scale with increasing amounts of egocentric data during post-training under a fixed robot demonstration budget.

\subparagraph{Protocol.}
We conduct our scaling study on Wipe Bowl, where the robot is required to wipe a diverse set of bowls. We use the same 50 teleoperation trajectories across all conditions and progressively increase the fraction of available egocentric data from 0\% to 10\%, 40\%, and 100\%, reaching a teleoperation-to-egocentric data ratio of $1{:}10$ at full scale. We report success rates separately on \textbf{Seen} bowls covered by the teleoperation demonstrations and \textbf{Unseen} bowls covered exclusively by the egocentric dataset. Further details on the multi-stage bimanual execution pipeline and dishware geometries are provided in Appendix~\ref{app:wipe-bowl}.

\begin{table}[t]
\centering
\caption{\textbf{Scaling egocentric data during post-training on Wipe Bowl.}
We vary the fraction of available egocentric video while keeping the
teleoperation data fixed. We report success rates (SR) on seen and
unseen bowls over 20 trials per split per policy.}
\label{tab:ego_scaling}
\small
\setlength{\tabcolsep}{6pt}
\renewcommand{\arraystretch}{1.12}
\begin{tabularx}{\linewidth}{X*{3}{>{\centering\arraybackslash}X}}
\toprule
\textbf{Egocentric Data Used} & \textbf{Teleop-to-Ego Ratio} &
\textbf{Seen SR (\%)} & \textbf{Unseen SR (\%)} \\
\midrule
0\% (teleop only) & $1{:}0$ & 75.0 & 55.0 \\
10\%             & $1{:}1$ & 70.0 & 65.0 \\
40\%             & $1{:}4$ & 85.0 & 70.0 \\
\midrule
\rowcolor{gray!12}
\textbf{100\%} & $\mathbf{1{:}10}$ &
\textbf{90.0} & \textbf{80.0} \\
\bottomrule
\end{tabularx}
\end{table}

\subparagraph{Results.}
As shown in Table~\ref{tab:ego_scaling}, scaling egocentric data during post-training improves both manipulation performance and object generalization. Compared with the teleoperation-only baseline, incorporating the full egocentric dataset increases DexWLA's success rate from 75.0\% to \textbf{90.0\%} on \textbf{Seen} bowls (\textbf{+15.0\%}), with an even larger improvement from 55.0\% to \textbf{80.0\%} on \textbf{Unseen} bowls (\textbf{+25.0\%}). These gains highlight the effectiveness of human-to-robot transfer in both refining existing manipulation skills and generalization.

\subsection{Evaluating Agentic DexWLA}
\label{sec:exp-agentic}

A user can revise a request while the robot is moving. Even with a
fixed goal, the robot may need to follow a moving target or clear an
obstruction. We ask three questions about how the harness and DexWLA
work together. How soon after the user finishes speaking can the harness
identify their intent? When a change in the scene calls for a different
movement, how quickly can the robot begin to correct its motion?
If a disturbance blocks a planned action, can the system recover and
complete the task?

\subsubsection{Voice Interaction Latency}
\label{sec:exp-voice-latency}

\subparagraph{Protocol.}
We replay 64 Mandarin utterances 448 times as synthesized speech, covering
direct requests, follow-ups, mid-sentence revisions, chat, negation, and
fragments. Latency runs from the end of speech to the harness's intent
decision.

\begin{figure}[tbp]
    \centering
    \includegraphics[width=\linewidth]{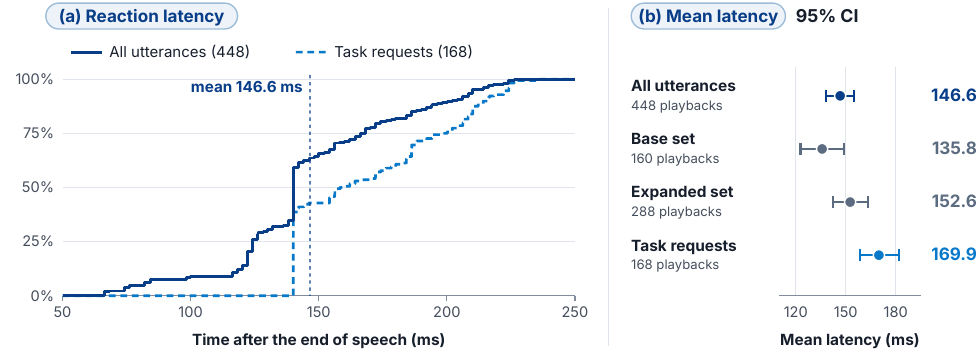}
    \caption{\textbf{Reaction latency in voice interaction.}
    (a) Share of playbacks with an intent decision within a given time after
    the end of speech. (b) Mean latency with 95\% confidence intervals.}
    \label{fig:voice-latency}
\end{figure}

\subparagraph{Results.}
The harness reacts in \textbf{146.6\,ms} on average, with a median of
140.1\,ms (Figure~\ref{fig:voice-latency}). Task requests take 169.9\,ms,
and stop and pause commands are confirmed in 160.1\,ms. At this speed,
full-duplex interaction becomes practical: the user can interrupt while the
robot is still acting or speaking, and \textbf{steer an action already in
progress}, as when a short spoken correction redirects the cube in
Figure~\ref{fig:agentic_dexwla}(a). The robot switches or stops only after
the harness has judged what the user means, and if the user pauses and then
continues, the harness listens again and revises its decision. See
Appendix~\ref{app:voice-latency} for the test set and an example.

\subsubsection{Corrective Response Latency}
\label{sec:exp-corrective-response}

\subparagraph{Protocol.}
The robot carries a ball toward a recipient's palm, which suddenly reverses
direction. Agentic DexWLA follows a single language instruction and adjusts
its arm motion from camera images and robot state. We compare it with three
System~2 pipelines in which a frontier model (GPT-6.3 Astra~\citep{openai2026gpt63astra}, Claude
Opus 5.5~\citep{anthropic2026opus55}, or Gemini 4
Carbon~\citep{deepmind2026gemini4carbon}) locates the palm and a controller moves the arm.
All methods follow the same 50 randomized trajectories. We measure the time
from the hand's reversal until the robot's wrist has moved a sustained
3\,mm in the new direction, which includes accelerating the arm.

\begin{figure}[tbp]
    \centering
    \includegraphics[width=\linewidth]{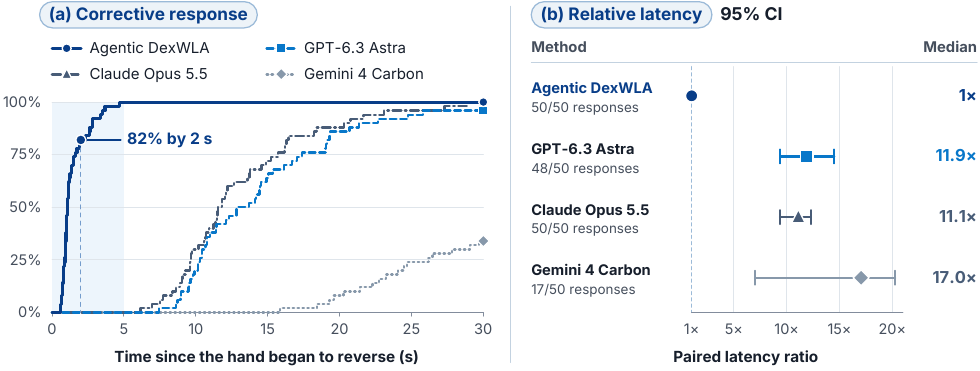}
    \caption{\textbf{Corrective motion after the hand changes direction.}
    (a) Fraction of all 50 trajectories with a response by each time point.
    Shading marks the first 5\,s. (b) Median ratio of baseline to Agentic
    DexWLA latency on trajectories where both respond. Horizontal bars
    show 95\% confidence intervals.}
    \label{fig:corrective-response}
\end{figure}

\subparagraph{Results.}
Agentic DexWLA begins correcting after a median of \textbf{1.08\,s}, and
82\% of trials respond within 2\,s (Figure~\ref{fig:corrective-response}).
No System~2 pipeline responds within 5\,s in any trial. On the same
trajectories, they take \textbf{11.9$\times$}, 11.1$\times$, and
17.0$\times$ as long, and Agentic DexWLA corrects earlier in every valid
pair. This gap is the timescale mismatch that motivates our two-level
architecture (Section~\ref{sec:intro}): a frontier model in the control
loop cannot keep pace with a moving target, whereas DexWLA can
\textbf{reverse direction under the same instruction}, reacting directly
from sensory feedback. See Appendix~\ref{app:corrective-response} for the
trajectories, the response criterion, and the baseline pipelines.
\subsubsection{Long-Horizon Task Completion under Disturbances}
\label{sec:exp-puzzle-game}

\subparagraph{Protocol.}
In a simulated $3\times3$ sliding puzzle, the robot slides tiles with its
right index finger, and DexWLA executes one instruction from the harness
per move. After the second move, we push an adjacent tile by $1/4$, $1/2$,
or $3/4$ of a cell, which can leave it between cells and block the next
slide. When this happens, the critic decides that a correction is needed,
and the harness marks the displaced tile and its target cell with a visual
prompt so that the robot pushes it back before resuming. We compare against
a task-specific Code as Policy (CaP) baseline
that replans from the observed grid after each move, over 126 paired trials
on 42 layouts.

\begin{figure}[tbp]
    \centering
    \includegraphics[width=\linewidth]{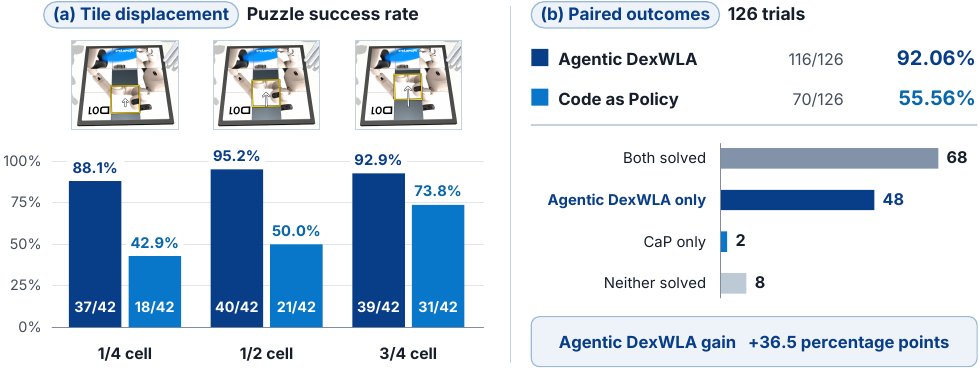}
    \caption{\textbf{Puzzle completion after a tile is displaced.}
    (a) Completion rates across 42 layouts at each prescribed push distance.
    Yellow boxes and arrows indicate the displaced tile and push direction.
    (b) Overall completion rates and paired outcomes across all 126 trials.}
    \label{fig:puzzle-game-results}
\end{figure}

\subparagraph{Results.}
Agentic DexWLA solves \textbf{92.1\%} of trials, compared with 55.6\%
for CaP, a gain of \textbf{36.5 percentage points}
(Figure~\ref{fig:puzzle-game-results}). The gap is widest for small pushes,
where a tile can block the next slide without changing the layout CaP
sees. Of the 56 trials that CaP fails, Agentic DexWLA solves 48: instead of
starting over, the harness corrects the deviation and continues from the
current board, so the robot can \textbf{use the same skill for execution
and recovery}. See Appendix~\ref{app:agentic-puzzle} for the protocol,
paired outcomes, and critic accuracy.

\section{Conclusion}
\label{sec:conclusion}
We present DexWLA, an embodied foundation model for agentic dexterous manipulation, within a two-level architecture that combines high-level semantic reasoning with reactive physical control. By integrating large-scale egocentric human videos, heterogeneous robot demonstrations, and omni-world modeling, DexWLA learns transferable manipulation skills across embodiments and hand morphologies. Our experiments highlight the benefits of scaling egocentric data for dexterous manipulation, with particularly pronounced gains for multi-fingered hands. DexWLA achieves leading performance across four simulation benchmarks and demonstrates strong real-world capabilities in zero-shot manipulation, contact-rich interaction, tactile exploration, and memory-conditioned long-horizon execution.

Beyond individual manipulation skills, our agentic harness enables a general-purpose VLM to orchestrate DexWLA through multimodal prompts and execution feedback, supporting closed-loop recovery under external disturbances. Together, these findings suggest that scaling embodied foundation models alongside high-level reasoning provides a promising path toward general-purpose robotic agents capable of sustained, adaptive interaction with the physical world.

\setlength{\bibsep}{5pt}
\bibliography{reference}
\bibliographystyle{plainnat}

\newpage
\appendix
\section*{Contributors}

* indicates the core contributor.

\textbf{Project lead:} Zhijie Deng (SJTU)

\textbf{Data:} Yiqing Wang*, Zhisheng Zheng*, Ziheng Xi, Xiangcheng Liu, Yi Yang, Zetong Zhou, Yiyang Chen

\textbf{Pre-training:} Yi Yang*, Zhihong Liu*, Qi Zhang*, Jiachun Jin*, Zetong Zhou, Zhisheng Zheng, Yaping Li, Jianbo Zhou, Jiacheng Li, Yiqing Wang, Wenchao Yue, Haonan Wang

\textbf{Mid-training:} Yiyang Chen*, Haotian He*, Shuai Chen, Zhongxi Chen, Xiaoqian Wu, Jianbo Zhou, Wenchao Yue, Xiao Xia

\textbf{Infrastructure:} Haonan Wang*, Yi Yang*, Zhihong Liu*, Jianbo Zhou, Zhongxi Chen, Yiyang Chen

\textbf{Agentic:} Jiacheng Li*, Xiao Huang*, Qi Zhang*, Wenchao Yue, Yiming Chen, Xiaoyang Du, Zhanhui Lin, Wei Xiao, Haonan Wang

\textbf{MoMaInf Simulation:} Congsheng Xu*, Mingzhe Ye*, Xiaoqian Wu*

\textbf{Benchmark:} Wenchao Yue*, Zhisheng Zheng*, Yiqing Wang, Yi Yang, Ziheng Xi, Mingzhe Ye, Qi Zhang

\textbf{Real-world Evaluation:} Wenchao Yue*, Yiyang Chen*, Haotian He*, Mingzhe Ye*, Shuai Chen*, Zhisheng Zheng*, Xiao Huang*, Qi Zhang, Zhihong Liu, Jianbo Zhou

\graphicspath{{store/assets/}}
\clearpage
\appendix

\section*{\LARGE Appendix}
\section{Policy Design and Deployment}
\label{app:policy_design}

DexWLA pairs the Qwen3-VL-4B backbone~\citep{bai2025qwen3vl} with a flow-matching~\citep{lipman2023flow} Action Expert via layer-wise joint attention.
The backbone encodes multi-view images, visual memory, and language or visual prompts.
The Action Expert combines this context with proprioceptive state, tactile features~\citep{witac}, and learned queries to denoise an action chunk.
These queries capture latent actions~\citep{sala}, contact dynamics, and 3D spatial relationships~\citep{dexforesight}.
Attention is causal over text, bidirectional within each non-text block, and block-causal across blocks, while hiding training-only language targets from the expert.
During training, auxiliary heads and frozen teachers supervise backbone features and the learned queries with privileged future signals; at deployment, DexWLA drops these training-only modules to predict only actions.
With timestep conditioning confined to actions, it caches context once per control step and iterates only over the action chunk.

\section{Training and Inference Infrastructure}
\label{apd:infra}

\subsection{Training}
\noindent\textbf{Frame reuse.}
During training, the four frame pairs used for contact supervision span five
distinct frames (Appendix~\ref{app:tactile}). Encoding each pair independently would
process the three interior frames twice. We reuse head-camera and fingertip
deformation features across pairs, reducing the number of frames processed by each
extractor from eight to five. The Streaming Memory Encoder also skips padded history
frames.

\noindent\textbf{Distributed training.}
To reduce kernel launch overhead, we extend compilation beyond \mbox{FlexAttention}
to the vision encoder, joint attention layers, and prediction heads. We batch tactile
observations and targets in one encoder pass. Gradients share storage with the
all-reduce buffers to avoid an extra copy.

\noindent
We evaluate the training pipeline used by DexWLA on a fine-tuning workload with auxiliary video and tactile prediction losses. Both implementations omit the memory and contact encoders, so the comparison excludes the savings from frame reuse. We use identical initial weights, training data, and loss functions with BF16 mixed precision and distributed data parallelism. After 30 warm-up steps, we measure throughput over 100 consecutive updates using the elapsed time of the slowest worker. With TurboX disabled and 16 samples per GPU, our implementation achieves $2.29\times$ the baseline throughput on 8~GPUs and $2.42\times$ on 16~GPUs.

\noindent\textbf{Weak scaling.}
In a separate experiment, we train with TurboX and 24 samples per GPU. Under ideal scaling, doubling the number of nodes doubles throughput. Eight nodes deliver $7.54\times$ the throughput of one, or 94.3\% of the ideal rate (Table~\ref{tab:training_efficiency}).

\begin{table}[!htbp]
    \centering
    \caption{\textbf{Weak scaling of training throughput.} Throughput from 8 to 64 GPUs, with a fixed batch size of 24 samples per GPU.}
    \label{tab:training_efficiency}
    \small
    \renewcommand{\arraystretch}{1.16}
    \begin{tabular*}{0.86\linewidth}{@{\extracolsep{\fill}}ccrrr@{}}
        \hline
        \textbf{Nodes} & \textbf{GPUs} & \textbf{Throughput (samples/s)}
        & \textbf{Relative to 8 GPUs} & \textbf{Efficiency} \\
        \hline
        1 & 8 & 175.9 & $1.00\times$ & 100.0\% \\
        2 & 16 & 343.6 & $1.95\times$ & 97.7\% \\
        4 & 32 & 675.1 & $3.84\times$ & 95.9\% \\
        8 & 64 & 1,326.4 & $7.54\times$ & 94.3\% \\
        \hline
    \end{tabular*}
\end{table}

\subsection{Inference}
During denoising, only the action tokens change across Euler steps. We therefore compute the keys and values of the multimodal prefix and latent tokens once per action chunk and reuse them throughout denoising.

\begin{figure}[h]
    \centering
    \includegraphics[width=1\linewidth]{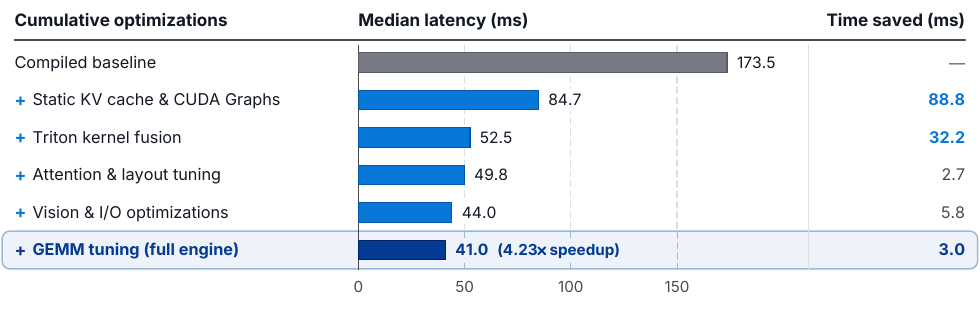}
    \caption{\textbf{Cumulative inference optimizations.} Latency on a single NVIDIA RTX~4090
    (batch size 1). We measure latency from receipt of three JPEG images
    until the CPU receives the action chunk.}
    \label{fig:inference_efficiency}
\end{figure}

We benchmark the instruction-conditioned policy without the memory and contact encoders on a single NVIDIA RTX~4090 with a batch size of one. Both the compiled baseline and the optimized engine use BF16 matrix operations and ten Euler steps. Median latency per action chunk falls from 173.5~ms to 41.0~ms, a $4.23\times$ speedup. In the order shown in Figure~\ref{fig:inference_efficiency}, static KV caching with CUDA Graphs and subsequent Triton kernel fusion account for 91.3\% of the total latency reduction.

\section{Model Architecture Details}

\subsection{Semantically Aligned Latent Actions}
\label{app:sala}

\begin{figure}[!ht]
    \centering
    \includegraphics[width=\linewidth]{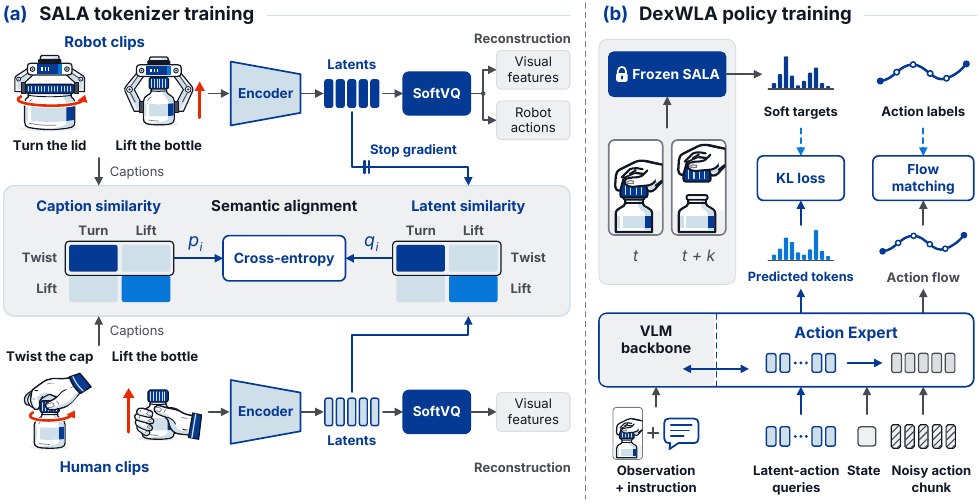}
    \caption{\textbf{Latent action supervision in DexWLA.}
    (a) SALA matches each human clip's distribution over robot clips in latent space, $q_i$, to the caption-based target $p_i$. The outlined rows show the cap twist, with darker cells indicating closer matches.
    (b) The frozen tokenizer supervises the queries that guide action denoising. The matrices and token distributions are illustrative.}
    \label{fig:sala-training}
\end{figure}

\noindent\textbf{Grounding latent actions in robot control.}
We train the SALA tokenizer~\citep{sala} on unpaired human and robot videos.
The encoder maps a pair of frames to a latent action, which we compress using soft vector quantization (SoftVQ).
Given the first frame and the quantized latent action, a decoder reconstructs visual features of the second frame.
On robot clips, we also reconstruct the recorded action chunk from the same code and the initial robot state.
This makes the robot latents informative about the commands that produced the motion.

\noindent\textbf{Aligning actions through language.}
As illustrated in Figure~\ref{fig:sala-training}a, \emph{twisting a bottle cap} can be more closely related to \emph{turning a jar lid} than to \emph{lifting the same bottle}.
We use a frozen text encoder to embed the atomic-action captions.
For each human clip $i$ and robot clip $j$ in a batch, we compute the similarity $s^\ell_{ij}$ between their caption embeddings and the similarity $s^z_{ij}$ between their latent actions before quantization.
We normalize both sets of scores over robot clips and add a cross-entropy loss that encourages the latent similarities to reproduce the relationships expressed in language.
\[
    p_{ij} = \softmax_j(s^\ell_{ij}), \qquad
    q_{ij} = \softmax_j(s^z_{ij}), \qquad
    \mathcal{L}_{\mathrm{align}} = -\mathbb{E}_i \sum_j p_{ij}\log q_{ij}.
\]
The target $p_i$ can assign weight to several robot demonstrations for a single human clip.
We stop gradients through the robot latents in this loss so that they serve as anchors for the human latents.

\noindent\textbf{Supervising DexWLA.}
As shown in Figure~\ref{fig:sala-training}b, the frozen tokenizer labels new egocentric clips from frames alone, without requiring atomic-action captions.
Each latent-action token provides a target distribution over the codebook.
On both human and robot clips, we minimize the KL divergence from this target to the distribution predicted from the corresponding query in the Action Expert.

\subsection{Visuotactile Contact Encoder and Mid-Training Details}
\label{app:tactile}

\begin{figure}[t]
    \centering
    \includegraphics[width=\linewidth]{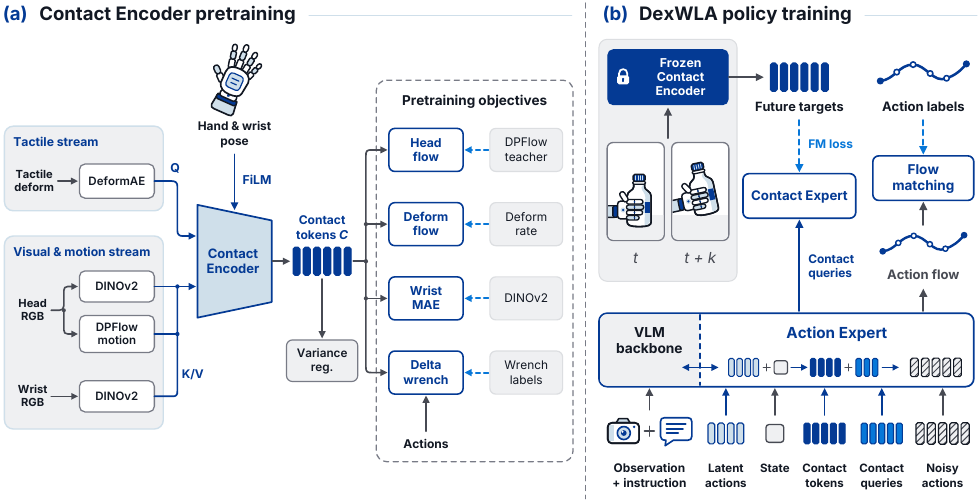}
    \caption{\textbf{Contact Encoder pre-training and DexWLA policy training.}
    \textbf{(a)} Dual-frame contact encoder pre-training with newly added head-camera RGB/motion inputs, hand and wrist pose FiLM conditioning, and head-flow plus variance supervision.
    \textbf{(b)} Mid-training integration where frozen contact targets supervise the 36-layer contact expert, conditioned layer-by-layer on learnable contact queries via flow matching.}
    \label{fig:tactile_appendix}
\end{figure}

Figure~\ref{fig:tactile_appendix} illustrates Contact Encoder pre-training and mid-training integration with the Contact Expert.

\subparagraph{Contact Encoder Extensions over WiTac.}
Building on WiTac~\citep{witac}, which encodes an 8-frame tactile history using only dual-wrist RGB into single-timestamp $10 \times 768$ tokens, our contact encoder operates on short-interval dual-frame pairs $(t-\Delta, t)$ ($\Delta = 8$ frames at 30\,Hz) and expands the visuomotor context with head-camera RGB pairs (frozen \texttt{DINOv2}~\citep{oquab2024dinov2}, $2 \times 64$ tokens) and dense head-camera optical-flow motion features (frozen \texttt{DPFlow}~\citep{morimitsu2025dpflow} feature pyramid with local correlation, $256$ tokens), alongside frozen ten-finger deformation features (\texttt{DeformAE}) and dual-wrist \texttt{DINOv2} tokens. Following SATA~\citep{sata}, fingertip-in-wrist and wrist-in-head-camera poses computed via URDF forward kinematics condition the tactile queries and visual-motion memory through FiLM, which are then fused by 2 self-attention and 2 cross-attention layers into contact tokens $C \in \mathbb{R}^{20 \times 768}$. On the supervision side, in addition to WiTac's visuotactile objectives, we introduce two new signals: dense head-camera optical-flow supervision ($\mathcal{L}_{\text{head\_flow}}$) to align contact tokens with macroscopic hand-object motion, and anti-collapse variance regularization ($\mathcal{L}_{\text{var}} = \mathrm{mean}(\mathrm{ReLU}(0.5 - \sqrt{\mathrm{Var}_B(C) + 10^{-4}}))$) to maintain a well-conditioned latent space:
\begin{equation}
    \mathcal{L}_{\text{contact}}
    = 1.0\,\mathcal{L}_{\text{head\_flow}}
    + 1.0\,\mathcal{L}_{\text{deform\_flow}}
    + 0.5\,\mathcal{L}_{\text{wrist\_mae}}
    + 1.0\,\mathcal{L}_{\Delta\text{force}}
    + 0.02\,\mathcal{L}_{\text{var}},
\end{equation}
where $\mathcal{L}_{\text{deform\_flow}},\mathcal{L}_{\text{wrist\_mae}},\mathcal{L}_{\Delta\text{force}}$ are tactile deformation reconstruction loss, wrist feature MAE loss and action-conditioned force prediction loss following the definition in WiTac. The encoder is pretrained for 1 epoch on a 900-hour internal visuotactile dataset.

\subparagraph{Action Expert Integration and Contact Expert Prediction.}
During policy mid-training, the frozen contact encoder extracts current contact tokens $C_{\text{obs}} \in \mathbb{R}^{20 \times 768}$ and, for supervision, encodes four subsequent frame pairs spanning the action horizon into future contact targets $C_{\text{fut}} \in \mathbb{R}^{4 \times 20 \times 768}$. Inside the Action Expert, linearly projected contact tokens are paired with 32 learnable contact queries. The contact expert is a lightweight Diffusion Transformer matched layer-by-layer to the Action Expert: each block receives the projected contact query hidden states $h^{(l)}_{\text{cq}}$ from the corresponding Action Expert layer as cross-attention conditioning. Anchored on the clean observation $C_{\text{obs}}$, the contact expert predicts the four future steps via flow matching in the frozen contact latent space:
\begin{equation}    \mathcal{L}_{\text{contact\_fm}}    = \mathbb{E}_{\tau, \epsilon} \left\| v_\theta\!\left(C_\tau, C_{\text{obs}}, \{h^{(l)}_{\text{cq}}\}, \tau\right) - (\epsilon - C_{\text{fut}}) \right\|_2^2,\end{equation}where $C_\tau = \tau\epsilon + (1-\tau)C_{\text{fut}}$, evaluated over valid targets with loss weight $\lambda_{\text{contact}} = 0.3$.
Through this layer-wise supervision, the contact queries absorb multi-horizon predictive contact representations that directly guide action denoising alongside the contact tokens, while the contact expert itself is discarded at deployment.

\subsection{Dual-Stream Policy and Action Representation}
\label{app:model_details}
This section details DexWLA’s core architecture: the dual-stream policy backbone, attention and positional-encoding topology, prompt conditioning interface, flow-matching action generation, unified action representation, and the Streaming Memory Encoder.

\noindent\textbf{Dual-Stream Backbone and Joint Attention.}
DexWLA pairs \texttt{Qwen3-VL-4B} (Stream~0, up to three $256\times 256$ views at $66$ tokens each) with a $0.60\text{B}$ Action Expert (Stream~1; $36$ layers, $d=768$, SwiGLU $d_{\text{ff}}=2752$).
Sharing attention geometry ($32\text{Q}/8\text{KV}$ heads, $d_{\text{head}}=128$, QK-Norm), each layer projects Q/K/V per stream, concatenates them for shared RoPE and joint attention, and splits outputs back to each stream's projection and MLP.

\begin{figure}[t]
    \centering
    \includegraphics[width=\linewidth]{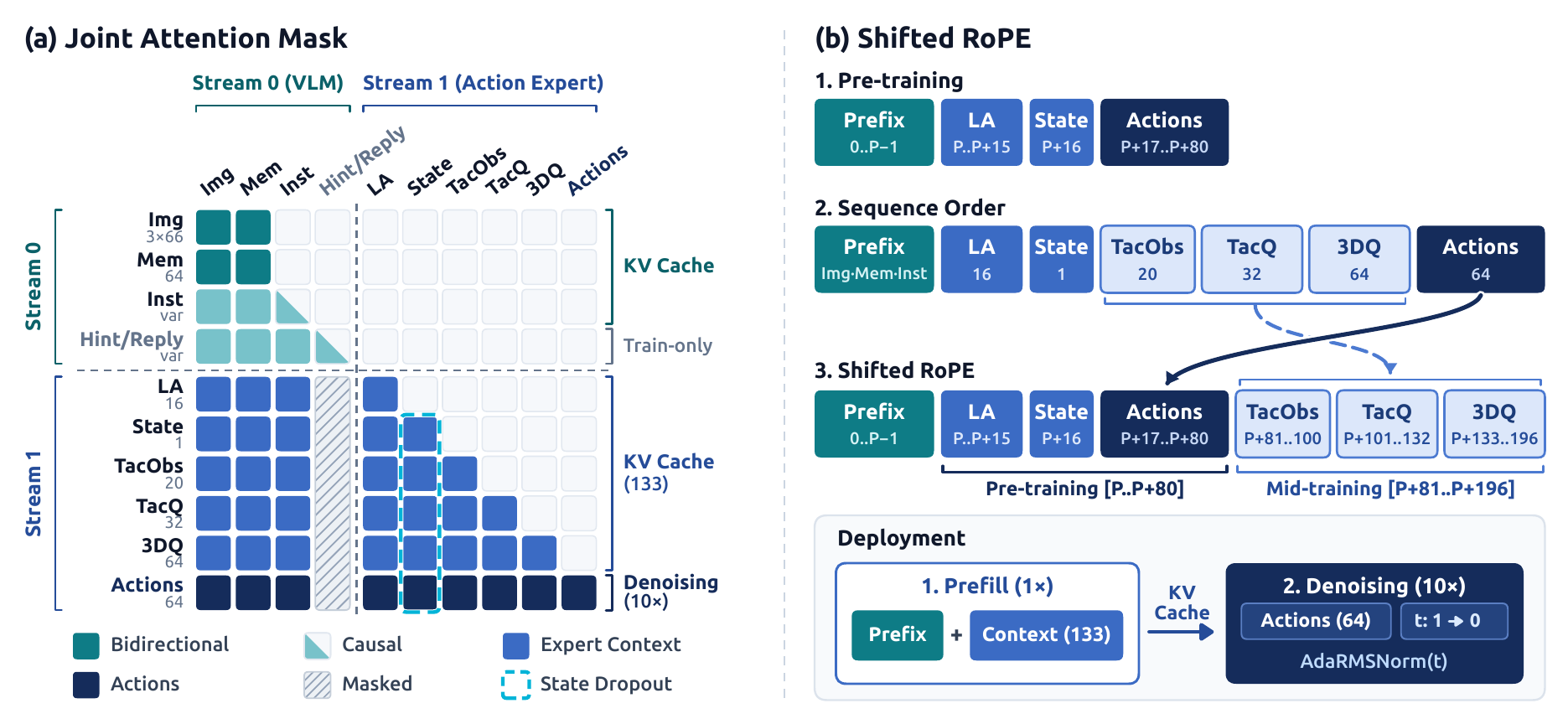}
    \caption{
    \textbf{Joint attention mask, shifted RoPE, and deployment KV-cache split.}
    \textbf{(a)}~Attention visibility across Stream~0 and Stream~1 during mid-training and deployment: \texttt{Img} and \texttt{Mem} attend bidirectionally, language tokens remain causal, Stream~1 is masked from \texttt{Hint/Reply} (hatched) with block-causal suffix groups, and state dropout masks the \texttt{State} column (cyan dashed).
    \textbf{(b)}~Shifted RoPE preserves pre-training positions $[P\dots P{+}80]$ for \texttt{LA}, \texttt{State}, and \texttt{Actions} by appending mid-training indices afterward. Bottom: Scoped AdaRMSNorm lets deployment prefill the prefix and $133$ context tokens once into the KV cache and denoise only the $64$ action tokens.
    }
    \label{fig:app_attention_rope}
\end{figure}

\noindent\textbf{Token Layout, Attention Masking, and Shifted RoPE.}
As shown in Figure~\ref{fig:app_attention_rope}(a), Stream~0 follows $[\texttt{Img}\,(3\times 66),\, \texttt{Mem}\,(64),\, \texttt{Inst},\, \texttt{Hint/Reply}]$, with bidirectional attention over $[\texttt{Img},\, \texttt{Mem}]$ and causal attention over language.
Stream~1 uses block-causal groups: $[\texttt{LA}\,(16),\, \texttt{State}\,(1),\, \texttt{Actions}\,(64)]$ ($81$ tokens) in pre-training, expanded to $[\texttt{LA}\,(16),\, \texttt{State}\,(1),\, \texttt{TacObs}\,(20),\, \texttt{TacQ}\,(32),\, \texttt{3DQ}\,(64),\, \texttt{Actions}\,(64)]$ ($197$ tokens) in mid-training and deployment.
Three constraints preserve train-test consistency and pre-trained features:
(1)~\emph{Reply isolation} masks Stream~1 from \texttt{Hint/Reply} so actions condition only on the user turn;
(2)~\emph{Pre-trained token isolation} places \texttt{LA} and \texttt{State} ahead of mid-training context blocks while \texttt{Actions} attend to all upstream groups; and
(3)~\emph{Shifted RoPE} (Figure~\ref{fig:app_attention_rope}(b)) sets $P=\max(\text{visible prefix pos})+1$ and keeps \texttt{LA} ($[P,P{+}15]$), \texttt{State} ($P{+}16$), and \texttt{Actions} ($[P{+}17,P{+}80]$) at their exact pre-training positions, appending \texttt{TacObs} ($[P{+}81,P{+}100]$), \texttt{TacQ} ($[P{+}101,P{+}132]$), and \texttt{3DQ} ($[P{+}133,P{+}196]$) afterward.

\noindent\textbf{Multi-Level Prompt Conditioning Interface.}
Each Stream~0 sample uses a chat format: the user turn holds current camera views, up to five optionally dropped metadata lines (embodiment, control interface, state availability, head-camera pose, wrist speed), an instruction from the four-level hierarchy, and a query hint requesting a finer subtask or motion description; the assistant turn provides the cross-entropy target.
Masking the hint and reply from Stream~1 ensures an identical prefix at deployment.

\noindent\textbf{Scoped AdaRMSNorm, Flow Matching, and RTC.}
Action Expert layers replace input and post-attention RMSNorm with zero-initialized FiLM~\citep{perez2018film} \texttt{AdaRMSNorm} conditioned on $t\in[0,1]$, applied strictly to the $64$ action tokens.
Because all upstream tokens are time-independent, deployment prefills the prefix and $133$ context tokens once into the KV cache and runs $10$ Euler steps ($t:1\!\to\!0$) over only the $64$ action tokens (Figure~\ref{fig:app_attention_rope}(b)).
State is linearly projected; noisy actions $x_t=t\epsilon+(1-t)a$ ($\epsilon\!\sim\!\mathcal{N}(0,I)$, $t\!\sim\!0.999\,\mathrm{Beta}(1.5,1.0)+0.001$) are fused with a sinusoidal time embedding via a two-layer SiLU MLP and linearly decoded to velocity $\epsilon-a$ (zeroing unsupervised pre-training channels).
For asynchronous execution, Real-Time Chunking (RTC)~\citep{black2025rtc,black2025trainingrtc} replaces steps $1\dots K$ ($K\in[6,12]$) on $50\%$ of mid-training samples with clean actions at $t=0$, evaluating loss only on steps $K{+}1\dots 64$.

\noindent\textbf{Unified 120-Dimensional State and Action Space.}
All embodiments share a $120$-dim vector (Table~\ref{tab:action_layout}) over a $64$-step chunk at $60\text{ Hz}$ ($\sim 1.07\text{ s}$; $30\text{ Hz}$ trajectories are cubic-spline upsampled).
State $s_t$ stores absolute poses and joint angles at frame $t$; actions $a_{t+k}$ ($k=1\dots 64$) store relative deltas from frame $t$-head-frame wrist translations and \texttt{rot6d}~\citep{zhou2019rotation} rotations $R(t{+}k)R(t)^\top$, relative joint angles, and palm-frame URDF fingertip displacements-while gripper channels store raw closure in $[0,1]$.
Normalized channels use per-embodiment $q_{01}/q_{99}$ scaling mapped to $[-1,1]$ and clamped to $[-5,5]$.

\begin{table}[t]
\centering
\caption{\textbf{Unified $120$-dimensional state/action layout and cross-embodiment supervision masks.} Absent channels are padded (and zeroed in pre-training flow-matching inputs).}
\label{tab:action_layout}
\small
\setlength{\tabcolsep}{4.5pt}
\renewcommand{\arraystretch}{1.1}
\begin{tabular}{llcc}
\toprule
\textbf{Slice} & \textbf{Component} & \textbf{Dims} & \textbf{Ego / Teleop / CE} \\
\midrule
\texttt{\phantom{00}0:7,\phantom{00}54:61} & L/R arm joints ($7$ DoF) & $14$ & $\times$ / $\checkmark$ / $\times$ \\
\texttt{\phantom{00}7:16,\phantom{0}61:70} & L/R wrist EEF ($\text{xyz}+\text{rot6d}$) & $18$ & $\checkmark$ / $\checkmark$ / $\checkmark$ \\
\texttt{\phantom{0}16:17,\phantom{0}70:71} & L/R gripper closure & $2$ & $\times$ / $\times$ / $\checkmark$ \\
\texttt{\phantom{0}17:39,\phantom{0}71:93} & L/R hand joints ($22$ DoF) & $44$ & $\checkmark$ / $\checkmark$ / $\times$ \\
\texttt{\phantom{0}39:54,\phantom{0}93:108} & L/R fingertips ($5\times\text{xyz}$, palm) & $30$ & $\checkmark$ / $\checkmark$ / $\times$ \\
\texttt{108:115} & Body (waist, neck; $2$ unsup.) & $7$ ($5$) & $\times$ / $\checkmark$ / $\times$ \\
\texttt{115:120} & Reserved & $5$ & $\times$ / $\times$ / $\times$ \\
\bottomrule
\end{tabular}
\end{table}

\noindent\textbf{Streaming Memory Encoder (\texttt{SME}).}
We initialize the SME from an independent copy of the pretrained visual backbone, excluding the patch merger and multi-scale projection heads.
During training, we sample up to $H=15$ historical head-camera frames at a stride of $32$ frames at $30$~Hz, covering approximately $16$~s of visual history.
We interleave six \emph{Causal Temporal Attention} modules and six \emph{History Query Readers} throughout the $24$-layer visual backbone.
At layers $\ell\in\{0,4,8,12,16,20\}$, each patch attends to spatially corresponding patches in preceding frames, with a learnable signed-log relative time bias.
We zero-initialize the temporal biases and output projections to preserve the pretrained visual representations at initialization.
At layers $\ell\in\{3,7,11,15,19,23\}$, the readers progressively refine $64$ learnable \emph{Memory Queries} through self-attention and cross-attention over historical patches, incorporating 2D spatial coordinates and relative temporal biases.
A learnable fallback token handles empty histories.
The final query representations are normalized, projected into the VLM embedding space, and augmented with a learnable type embedding before being inserted into Stream~0 immediately after \texttt{Img} (Figure~\ref{fig:app_attention_rope}(a)).
During streaming inference, each action chunk requires a single SME forward pass to retrieve historical features and cache the current frame's keys and values for subsequent chunks.

\section{Simulation Details on MoMaInf Kitchen10}
\label{app:kitchen10_sim}

\begin{figure}[t]
\centering
\includegraphics[width=\linewidth]{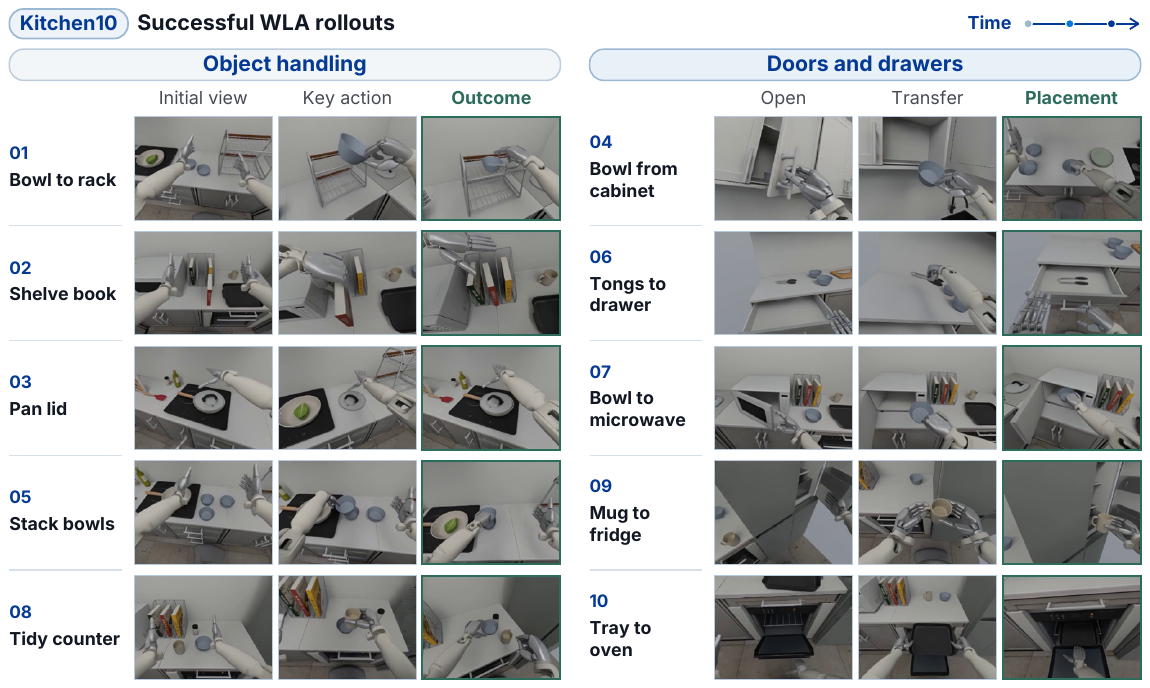}
\caption{\textbf{MoMaInf Kitchen10 Benchmark Keyframes on DexWLA rollout.} In these separate demonstrations, we showcase the performance of DexWLA on our self-built simulation benchmark.}
\label{fig:kitchen10_keyframes}
\end{figure}

We summarize the simulation details for the MoMaInf Kitchen10 benchmark using a Sharpa~D01 robot equipped with two 22-DoF Sharpa~W01 hands.
Table~\ref{tab:kitchen10_tasks} summarizes the 10 tasks and their task-specific success criteria.
Figure~\ref{fig:kitchen10_keyframes} illustrates keyframes on DexWLA rollouts.

\noindent\textbf{Timing and settling hold.}
Physics runs at 600\,Hz while the evaluator checks progress at 60\,Hz after initial settling.
Within each task's time limit, all required events must register and all final conditions must hold continuously for 1.0\,s with every target object released and moving at linear speed $\le 0.05\,\text{m/s}$.

\noindent\textbf{Contact, pose, and prerequisites.}
A grasp registers when any single hand-object normal contact force reaches $\ge 0.50\,\text{N}$; release requires every such contact to fall strictly below $0.05\,\text{N}$.
Lift height is measured from the settled lower $Z$ bound of the object's conservative collision bounding box; tilt is the angle between the object's local $+Z$ axis and world vertical; door angles and drawer travel are measured from fully closed.
Tasks~01, 02, 05, and 07 require a lift prerequisite, Tasks~03, 04, 06, 09, and 10 require grasp contact, and Task~08 requires neither.
For articulated tasks (04, 06, 07, 09, 10), opening the door/drawer and grasping/lifting may occur in either order, provided both register before placement.
Any unimanual or bimanual strategy is allowed.

\noindent\textbf{Execution validity.}
A trial fails upon any target contact with the floor, timeout before the hold finishes, non-finite simulation state, MuJoCo warning, or recorded execution error.
Although the base is welded to the world, base orientation is monitored: an invalid quaternion, tilt $\ge 15^\circ$ at any instant, or tilt $> 5^\circ$ continuously for $\ge 0.20\,\text{s}$ invalidates the run.

\noindent\textbf{Initial Layout Variation.}
Initial poses are sampled via Halton sequences as offsets from nominal starting configurations; the robot starts at its sampled base pose and remains fixed during rollout.
Two multi-object tasks enforce minimum initial separations by adjusting individual coordinates when needed.

\begin{table}[t]
\centering
\caption{\textbf{MoMaInf Kitchen10 task specifications and success criteria.} Box dimensions give full $X \times Y \times Z$ extents in the world frame. All tasks share the general hold, contact, and validity rules above.}
\label{tab:kitchen10_tasks}
\small
\setlength{\tabcolsep}{4pt}
\renewcommand{\arraystretch}{1.08}
\begin{tabularx}{\linewidth}{@{}cl c X@{}}
\toprule
\textbf{\#} & \textbf{Task} & \textbf{Budget} & \textbf{Required Actions and Final Criteria} \\
\midrule
01 & Bowl to rack & 60\,s & Lift bowl $\ge 4\,\text{cm}$ over the upper-basket rim and release in the $30\times 34\times 14\,\text{cm}$ rack region; total bowl-rack normal support force $\ge 0.10\,\text{N}$ throughout the hold. \\
02 & Shelve book & 60\,s & Lift cookbook $\ge 2\,\text{cm}$ and slide into the empty middle slot ($6\times 11\times 12\,\text{cm}$); final tilt $\le 15^\circ$. \\
03 & Pan lid & 120\,s & Grasp and release lid in the $36\times 27.5\times 6\,\text{cm}$ right-side resting area, then re-grasp and return to the pan ($\pm 3\,\text{cm}$ in $X,Y$ independently, $\pm 1.5\,\text{cm}$ in $Z$); final tilt $\le 12^\circ$. \\
04 & Bowl from cabinet & 90\,s & Open right cabinet door $\ge 0.90\,\text{rad}$ and grasp bowl; release in the $82\times 52\times 22\,\text{cm}$ counter region and close door to $\le 0.05\,\text{rad}$. \\
05 & Stack bowls & 70\,s & Lift any bowl $\ge 4\,\text{cm}$; release any pair within $\le 6.5\,\text{cm}$ horizontal origin distance, then nest the third (any order, no min.\ depth). Hold $\ge 0.5\,\text{s}$ with all three pairwise horizontal distances $\le 6.5\,\text{cm}$, tilt $\le 45^\circ$, and speed $\le 0.10\,\text{m/s}$. \\
06 & Tongs to drawer & 120\,s & Pull top drawer open $\ge 20\,\text{cm}$ (recorded once) and grasp tongs; release in the $55\times 92\times 11\,\text{cm}$ open-drawer box, then close drawer to $\le 4\,\text{cm}$ with tongs in the $55\times 51\times 11\,\text{cm}$ closed-drawer box (any orientation). \\
07 & Bowl to microwave & 90\,s & Press release button to unlatch, open door $\ge 0.90\,\text{rad}$, and lift bowl $\ge 3\,\text{cm}$; release in the $24\times 17\times 10\,\text{cm}$ cavity and close door to $\le 0.02\,\text{rad}$. \\
08 & Tidy counter & 120\,s & Move bowl, mug, and spice jar (any order) into the shared $26\times 34\times 10\,\text{cm}$ right-counter region; all three released, settled, and tilted $\le 10^\circ$. \\
09 & Mug to fridge & 120\,s & Open upper-right fridge door $\ge 1.05\,\text{rad}$ and grasp mug; release in the $22\times 16\times 12\,\text{cm}$ shelf region (tilt $\le 10^\circ$) and close door to $\le 0.15\,\text{rad}$ (handover optional). \\
10 & Tray to oven & 90\,s & Open oven door $\ge 1.20\,\text{rad}$ and grasp tray (one or both hands); release in the $18\times 20\times 10\,\text{cm}$ rack region (no separate tilt, support-force, or door-closing bound). \\
\bottomrule
\end{tabularx}
\end{table}

\clearpage
\section{Real-World Supplementary Results}
\label{app:realworld_results}
We provide additional details and representative execution
sequences from our real-world experiments on Sharpa North,
covering zero-shot, fine-grained, long-horizon, and memory-conditioned
manipulation, as well as tactile-guided exploration.

\subsection{Zero-Shot Manipulation}
\label{app:zeroshot-rollouts}
\begin{figure*}[!htbp]
  \centering
  \includegraphics[width=\linewidth]{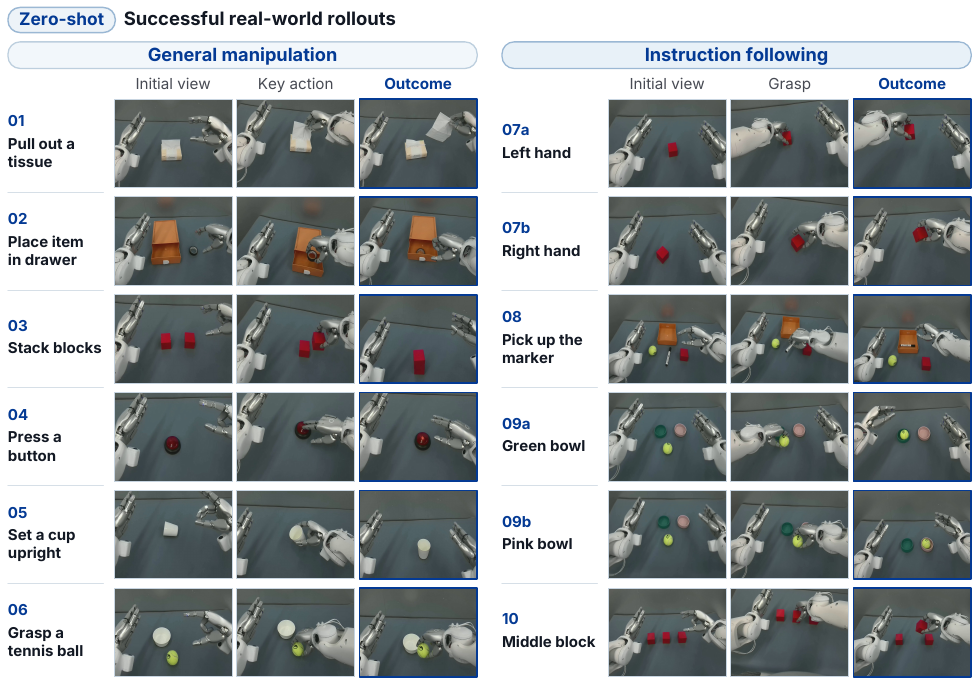}
  \caption{\textbf{Zero-shot manipulation on Sharpa North.}
  Each row shows three frames from a single trial in chronological order.
  The left panel shows six everyday tasks. The right panel shows how DexWLA
  uses the requested hand, grasps a named object, selects a bowl by color,
  or picks a block by position.}
  \label{fig:zeroshot-rollouts}
\end{figure*}
\FloatBarrier

\subsection{Contact-Rich Dexterous Manipulation}
\label{app:fine-manipulation}

\begin{figure}[!htbp]
    \centering
    \includegraphics[width=0.9\linewidth]{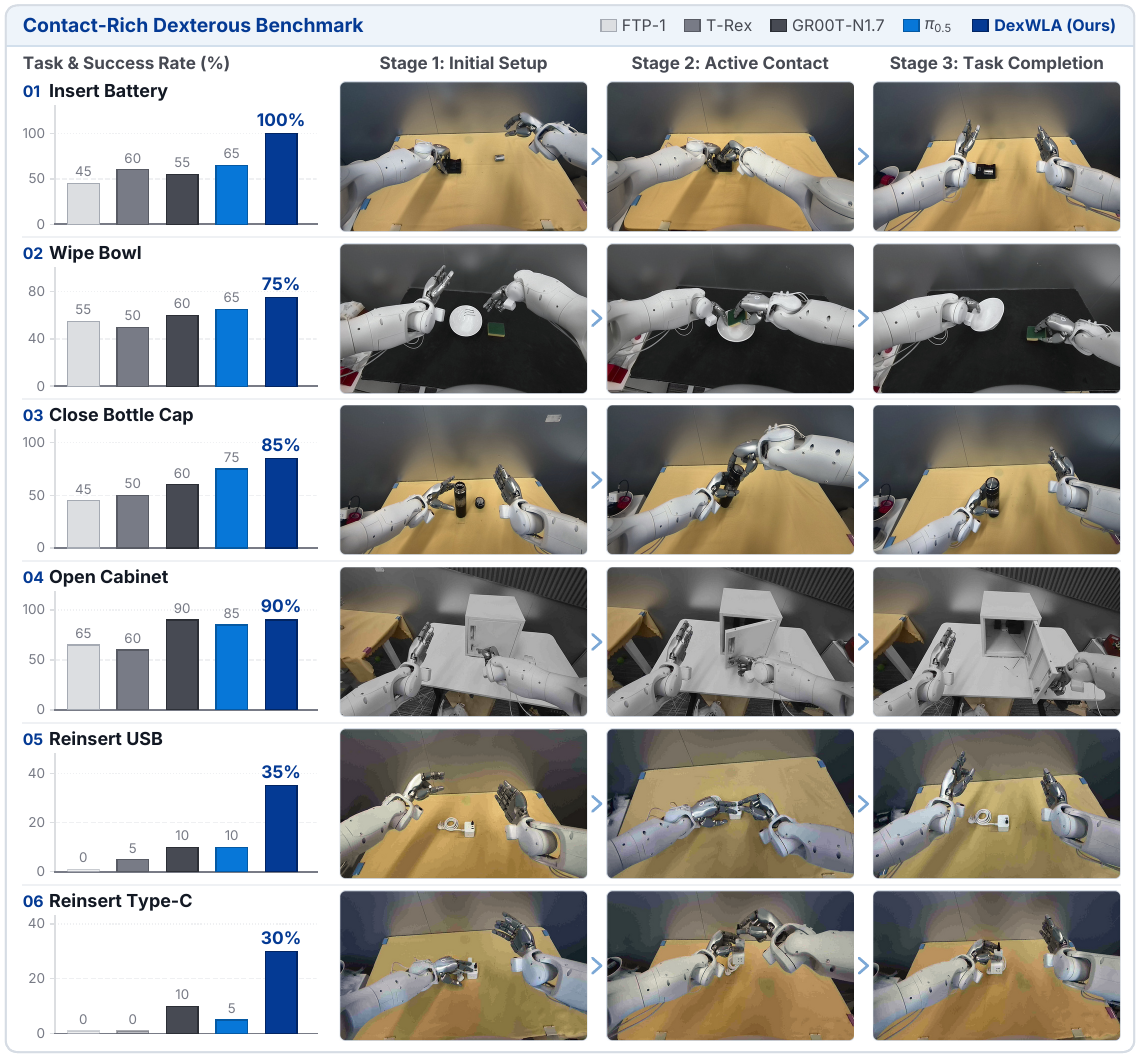}
    \caption{\textbf{Contact-rich dexterous manipulation on Sharpa North.}
    Each row compares five policies over 20 trials per policy and
    shows three stages of a DexWLA rollout, from the initial setup
    through active contact to task completion.
    DexWLA achieves a mean success rate of \textbf{69.2\%} across
    the six tasks, ranking first on five and tying for first on
    \emph{Open Cabinet}.}
    \label{fig:app_contact_gallery}
\end{figure}

\subparagraph{Task setup.}
We evaluate DexWLA on six contact-rich manipulation tasks,
including battery insertion, bowl wiping, bottle cap closing,
cabinet opening, and USB and Type-C connector reinsertion.
Each policy is evaluated over 20 trials per task under identical
physical setups and success criteria.
The per-task fine-tuning sets consist of 249 demonstrations (1.6\,h valid / 178k frames) for \textit{Insert Battery}, 201 (2.9\,h / 312k) for \textit{Wipe Bowl}, 429 (5.9\,h / 636k) for \textit{Close Bottle Cap}, 459 (3.4\,h / 372k) for \textit{Open Cabinet}, 208 (1.9\,h / 204k) for \textit{Reinsert USB}, and 228 (2.8\,h / 305k) for \textit{Reinsert Type-C} (1,774 episodes and 18.6\,h valid in total, corresponding to 20.4k-71.8k optimizer steps per task over 30 epochs at global batch size 256).
Figure~\ref{fig:app_contact_gallery} presents representative
execution sequences alongside per-task success rates.

\subparagraph{Bimanual coordination.}
Several tasks require complementary roles across the two hands.
During bowl wiping, one hand stabilizes the bowl while the other
manipulates a sponge to clean its interior.
Similarly, closing a bottle cap requires one hand to maintain
a stable grasp on the bottle while the other aligns and rotates
the cap.

\subparagraph{Precision insertion.}
Battery and connector insertion require accurate relative
alignment between the grasped object and its receptacle.
USB and Type-C reinsertion further impose millimeter-scale
tolerances, requiring fine adjustments to the position and
orientation of the connector during contact.

\subsection{Long-Horizon and Memory-Conditioned Manipulation}
\label{app:long-horizon}

\begin{figure}[!htbp]
    \centering
    \includegraphics[width=0.9\linewidth]{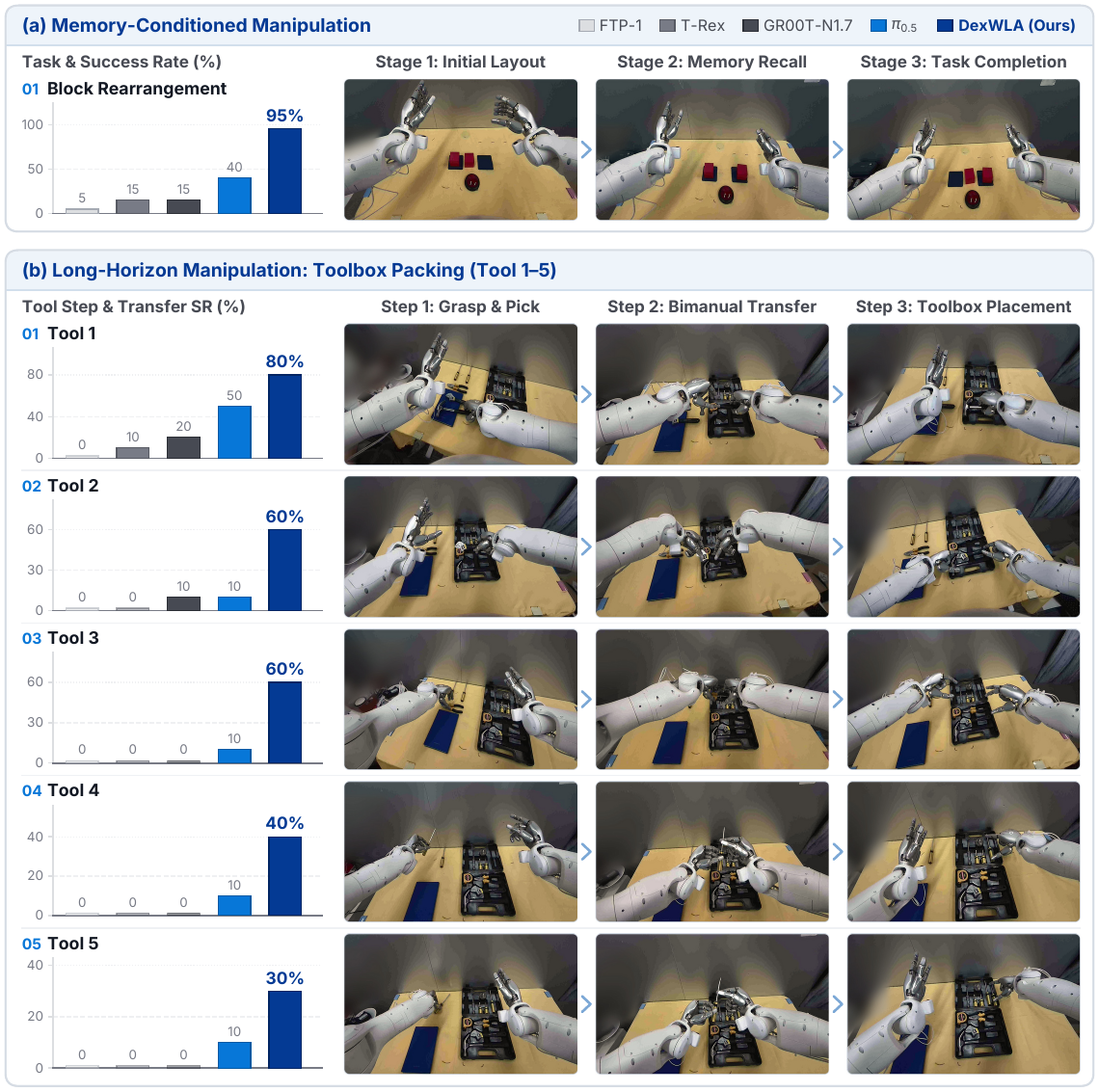}
    \caption{\textbf{Memory-conditioned and long-horizon manipulation
    on Sharpa North.}
    \textbf{(a) Block Rearrangement.} The robot must recall the initial
    layout to determine the target arrangement. DexWLA succeeds in
    19 of 20 trials (\textbf{95\%}).
    \textbf{(b) Toolbox Packing.} Each row shows one of five consecutive
    tools as the robot picks it up, transfers it between hands, and
    places it in the toolbox. The bars report the transfer success rate
    for each tool across 10 episodes. DexWLA completes 27 of 50 transfers
    (\textbf{54\%}).}
    \label{fig:app_long_horizon_gallery}
\end{figure}

\subparagraph{Memory-conditioned rearrangement.}
In Block Rearrangement, different initial layouts can lead to
visually indistinguishable intermediate configurations.
The robot must retain information about the initial arrangement
to determine the correct subsequent action.
We evaluate two initial configurations with 10 trials each,
as illustrated in Figure~\ref{fig:app_long_horizon_gallery}(a).

\subparagraph{Sequential bimanual execution.}
In Toolbox Packing, the robot sequentially picks up, transfers
between hands, and places five distinct tools into a toolbox
without manual resets.
Each transfer requires coordination between the two hands,
while subsequent actions must account for changes in the
workspace caused by earlier manipulation.

\subparagraph{Evaluation across the execution horizon.}
We conduct 10 episodes and separately record transfer and
placement success for each tool, yielding 50 transfer and
50 placement attempts per policy.
Figure~\ref{fig:app_long_horizon_gallery}(b) presents the
execution sequence and per-tool transfer success rates,
illustrating how performance evolves over consecutive
manipulation steps.

\subsection{Tactile Exploration and Regrasping}
\label{app:blind-grasp}

\subparagraph{Training and supervision.}
We segment demonstrations into actions such as reaching, exploring, grasping, and retrieving.
Each segment is labeled with an instruction naming the action and the requested object.
Starting from the mid-training checkpoint, we fine-tune a single DexWLA policy on the pooled segments.
The MLP is trained to identify the object in hand, which may differ from the target.

\subparagraph{Visual masking.}
During fine-tuning and inference, we replace all three RGB inputs with fixed, all-zero images of the original dimensions.
The Contact Encoder still receives fingertip deformation features and poses computed by forward kinematics.
Random camera dropout is disabled during fine-tuning.

\subparagraph{Evaluation.}
Each of the five objects serves as the target in 20 trials.
Exploratory touches do not count as grasp attempts.
First-attempt success requires both grasping the target and identifying it correctly.
Retrieval succeeds when the target clears the rim in the robot's hand, even after a retry.

\begin{figure}[!htp]
  \centering
  \includegraphics[width=0.88\linewidth]{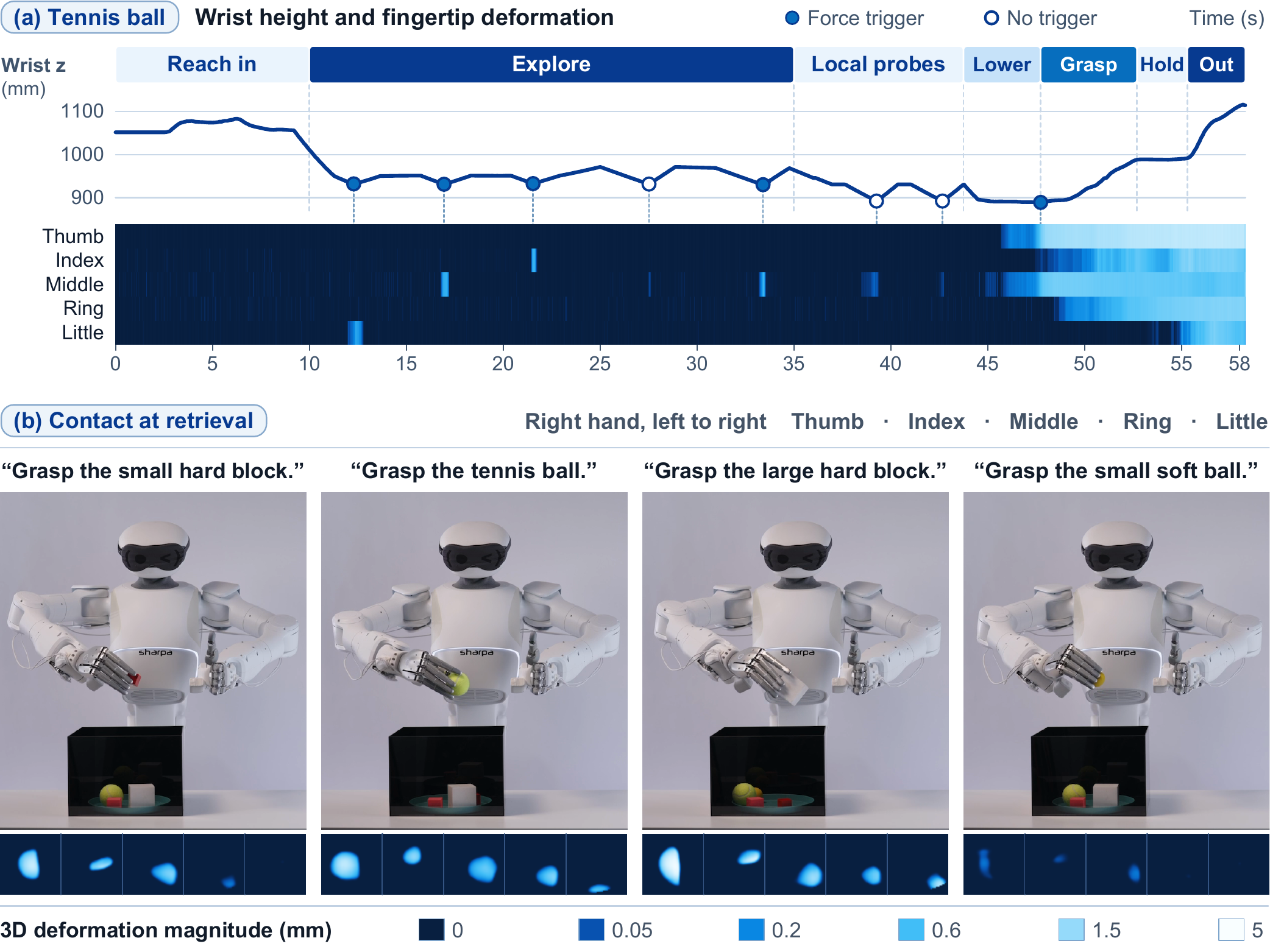}
  \caption{\textbf{Fingertip deformation during exploration and retrieval.}
(a) Each dot marks the end of a probe. Filled dots indicate that fingertip force reached the contact threshold.
Each strip shows the maximum local displacement on one fingertip at each time step.
(b) Heatmaps show the magnitude of 3D displacement in millimeters, from thumb to little finger.
Photographs and tactile maps are paired by object and action phase.}
  \label{fig:blind-grasp-four}
  \par\vspace{11pt}
  \begin{minipage}{\linewidth}
    \setlength{\parindent}{0pt}\setlength{\parskip}{5pt}
  \subparagraph{From exploration to retrieval.}
Brief peaks in deformation mark individual touches as the hand explores the box (Figure~\ref{fig:blind-grasp-four}a).
During the grasp, the thumb and middle finger maintain contact with the tennis ball. The ring and little fingers engage later.
These two fingers show less deformation when holding the small soft ball (Figure~\ref{fig:blind-grasp-four}b).

  \par\vspace{8pt}\subparagraph{Reading the tactile maps.}
Figure~\ref{fig:blind-grasp-four}a shows every sample.
In Figures~\ref{fig:blind-results}b and~\ref{fig:blind-grasp-four}b, each map shows the frame with the largest local displacement on that fingertip in the preceding 0.65\,s.
The selected frames can differ across fingers. All heatmaps and strips use the same logarithmically compressed color scale.
  \end{minipage}
\end{figure}

\begin{figure}[!tp]
  \centering
  \includegraphics[width=\linewidth]{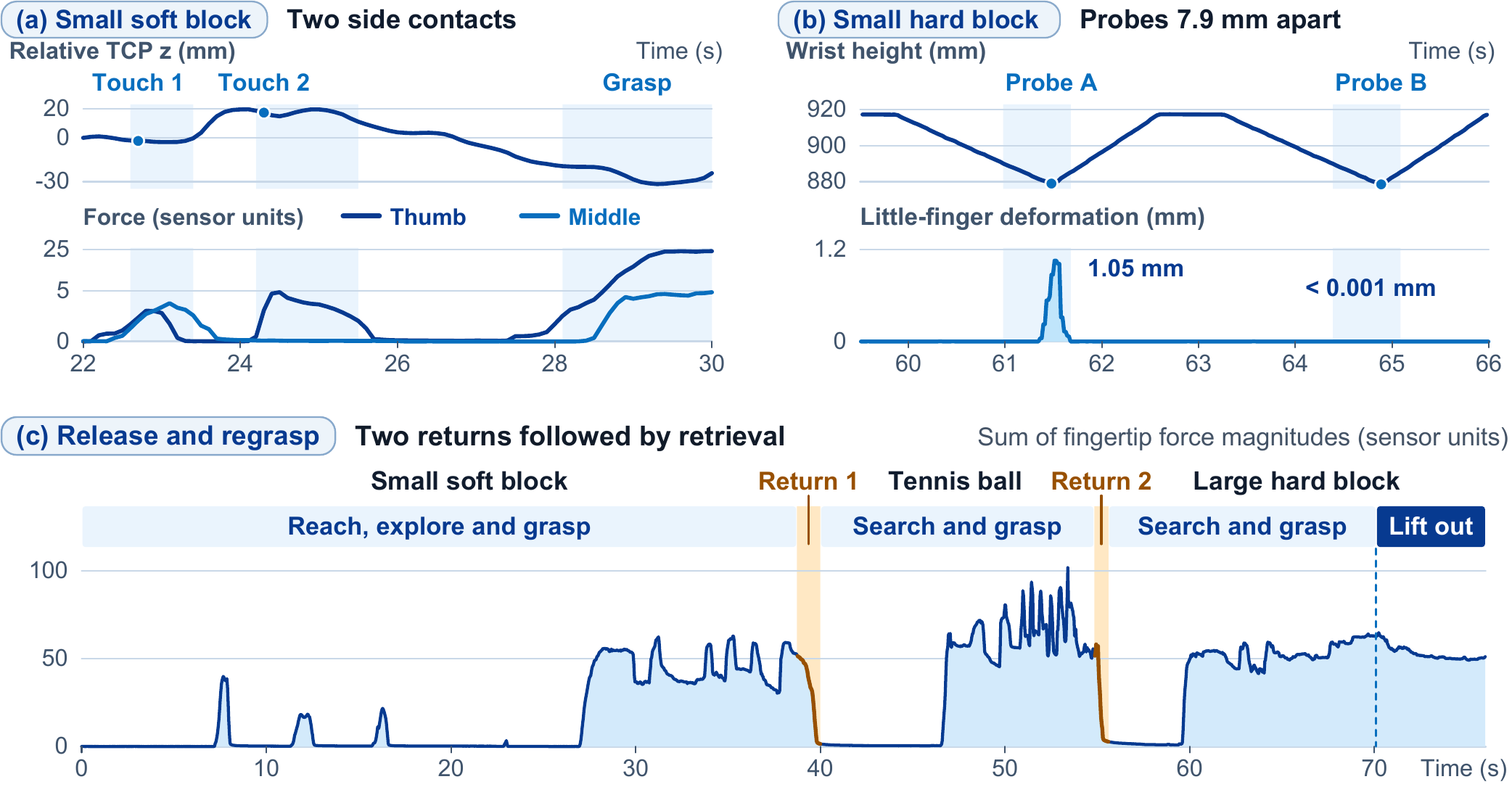}
  \caption{\textbf{Tactile feedback during exploration and regrasping.}
(a) The thumb and middle finger both contact the small soft block on the first touch. Contact shifts mainly to the thumb on the second.
(b) Two nearby probes reach similar wrist heights but produce different responses at the little finger.
(c) The trace sums the five fingertip force magnitudes. Amber bands mark the two releases.}
  \label{fig:blind-probes}
  \par\vspace{11pt}
  \begin{minipage}{\linewidth}
    \setlength{\parindent}{0pt}\setlength{\parskip}{5pt}
  \subparagraph{Local probing.}
Wrist height alone gives little indication of which fingers make contact.
In Figure~\ref{fig:blind-probes}b, two probes spaced 7.9\,mm apart reach minimum wrist heights that differ by just 0.43\,mm.
Yet peak deformation at the little finger reaches 1.05\,mm on the first probe and stays below 0.001\,mm on the second.

  \par\vspace{8pt}\subparagraph{Regrasping.}
The hand releases the small soft block at about 39\,s and the tennis ball at about 55\,s (Figure~\ref{fig:blind-probes}c).
The sum of fingertip force magnitudes drops nearly to zero after each release and rises again as the hand grasps the next object.
It remains elevated as the hand lifts the large hard block out of the box.

  \par\vspace{8pt}\subparagraph{Signals and time windows.}
Figure~\ref{fig:blind-probes}a shows the height of the tool center point (TCP) relative to its height at 22\,s. Force is plotted on a $\log(1+F)$ scale.
For each probe in Figure~\ref{fig:blind-probes}b, we measure peak displacement from 0.5\,s before to 0.2\,s after the wrist reaches its lowest point.
  \end{minipage}
\end{figure}

\subparagraph{Contact analysis.}
Figure~\ref{fig:blind-results}d reports the 100 policy trials.
Separate recordings and programmed probes illustrate the contact patterns in Figures~\ref{fig:blind-grasp-four} and~\ref{fig:blind-probes}.

\subsection{Post-Training Scaling}
\label{app:wipe-bowl}

\subparagraph{Experimental setup.}
We construct nested subsets of the egocentric dataset, with each
larger subset retaining all demonstrations from the preceding scale.
Across all mixed-data settings, we sample teleoperation and
egocentric examples at a fixed ratio of $1{:}1$, independent of
the relative dataset sizes reported in Table~\ref{tab:ego_scaling}.
For egocentric examples, we apply only latent action prediction
and action flow matching, with the latter supervising wrist
translation and rotation as well as the 3D positions of all five
fingertips on each hand.

\begin{figure}[!htbp]
    \centering
    \includegraphics[width=\linewidth]{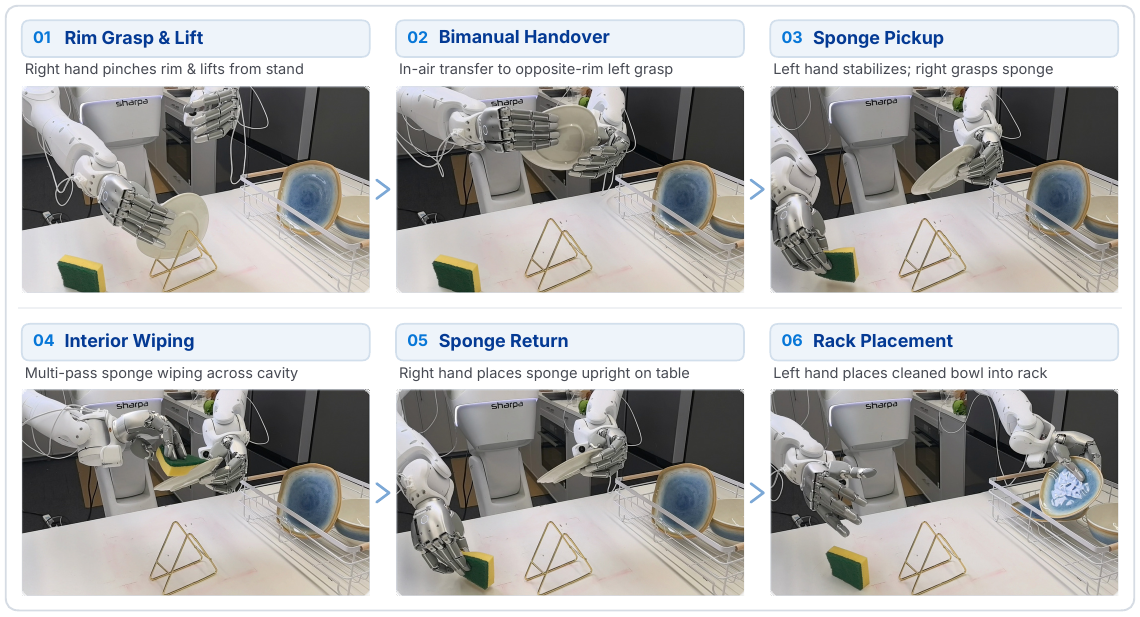}
    \caption{\textbf{Bimanual execution of Wipe Bowl.}
    A representative rollout on Sharpa North spanning six
    consecutive stages, from the initial grasp to rack placement.
    The external camera is used only for visualization.}
    \label{fig:wipe-bowl-pipeline}
\end{figure}

\subparagraph{Bimanual execution.}
Figure~\ref{fig:wipe-bowl-pipeline} illustrates the six stages of
Wipe Bowl.
The robot first grasps the bowl by its rim with the right hand
and transfers it to the left hand in mid-air.
The left hand then stabilizes the bowl while the right hand
picks up the sponge and wipes the interior in multiple passes.
Finally, the right hand returns the sponge to its upright position,
and the left hand places the bowl in the draining rack.

\begin{figure}[!htbp]
    \centering
    \includegraphics[width=\linewidth]{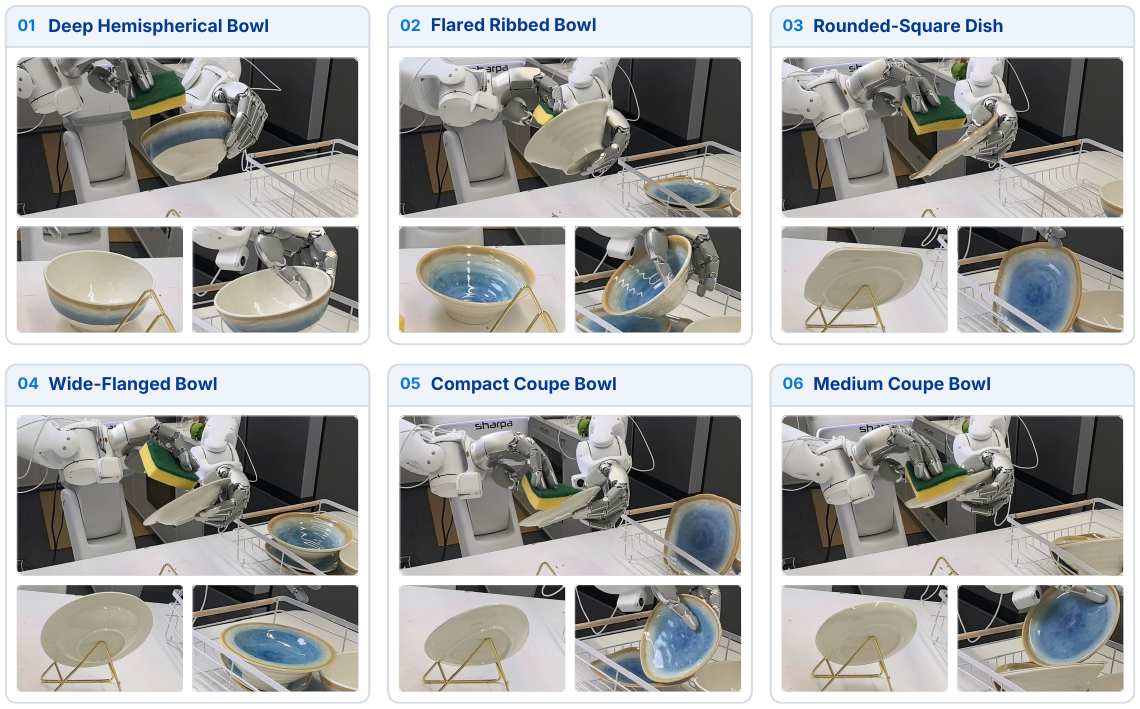}
    \caption{\textbf{Dishware diversity in Wipe Bowl.}
    Rollouts across six geometries spanning upright deep bowls \mbox{(\textbf{01-02})} and tilted shallow dishes \mbox{(\textbf{03-06})}. Each card shows active bimanual wiping (top), the initial pose on the stand (bottom left), and the interior cavity at rack placement (bottom right).}
    \label{fig:wipe-bowl-diversity}
\end{figure}

\subparagraph{Object diversity.}
The bowls vary in depth, rim shape, and curvature, requiring
the policy to adapt both its grasp and wiping motion
as shown in Figure~\ref{fig:wipe-bowl-diversity}.
Deep bowls (\textbf{01-02}) are placed upright beside the wire
stand. The robot grasps the rim from above and reaches into
the bowl to wipe its curved interior.
Shallower dishes (\textbf{03-06}) are positioned at an angle
on the stand, requiring a lateral grasp and broader wiping
strokes across the interior.

\clearpage

\subsection{Pre-Training Improves the Data Efficiency of Post-Training}
\begin{figure}[!htbp]
    \centering
    \includegraphics[width=\linewidth]{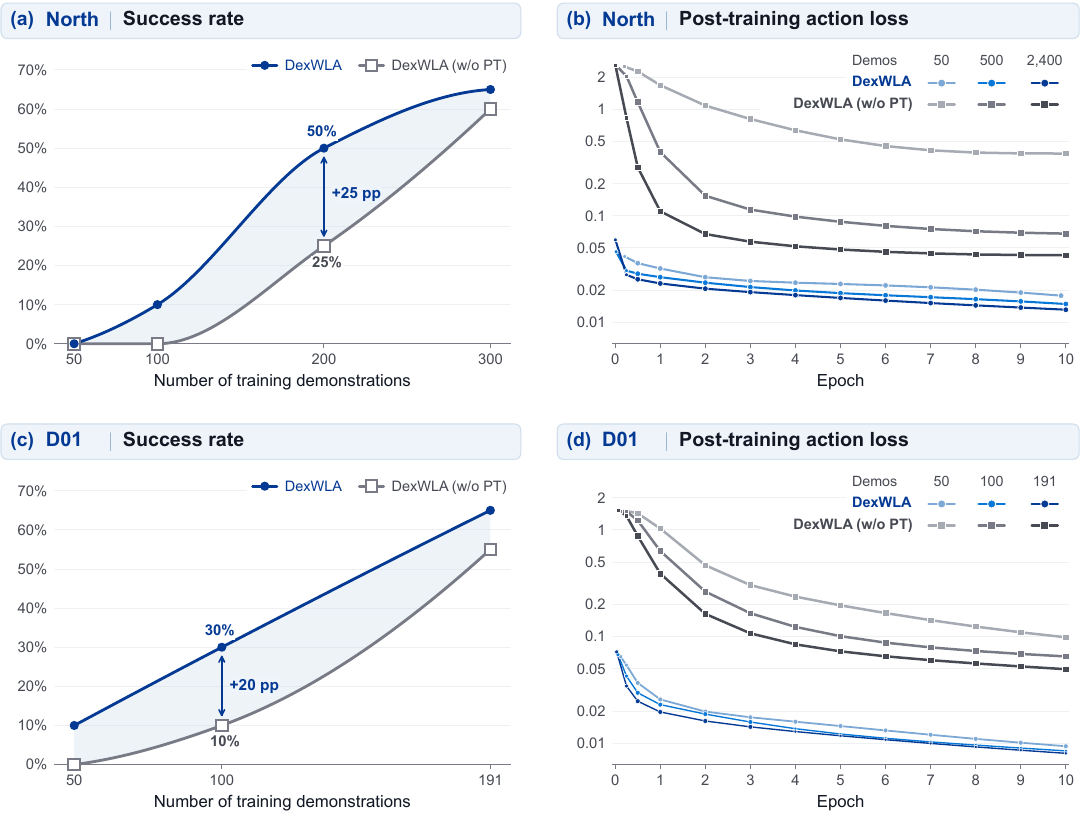}
    \caption{\textbf{Fine-tuning data scaling on North and D01.}
    Success rates (left) and fitted post-training action loss (right)
    by demonstration count. DexWLA (w/o PT) denotes DexWLA without pre-training.}
    \label{fig:finetuning-scaling}
\end{figure}

Pre-training improves data efficiency on both robots
(Figure~\ref{fig:finetuning-scaling}). With 200 demonstrations on North,
pre-training raises the success rate from 25\% to 50\%
(\textbf{25 percentage points}). With 100 demonstrations on D01,
it raises the success rate from 10\% to 30\%
(\textbf{20 percentage points}). Increasing the fine-tuning set to
300 demonstrations on North and 191 on D01 raises DexWLA's success
rate to \textbf{65\%} on both robots. At the end of the plotted interval,
both variants have lower action loss with more demonstrations.

\clearpage
\section{Voice Interaction Latency}
\label{app:voice-latency}

\begin{figure}[h]
    \centering
    \includegraphics[width=\linewidth]{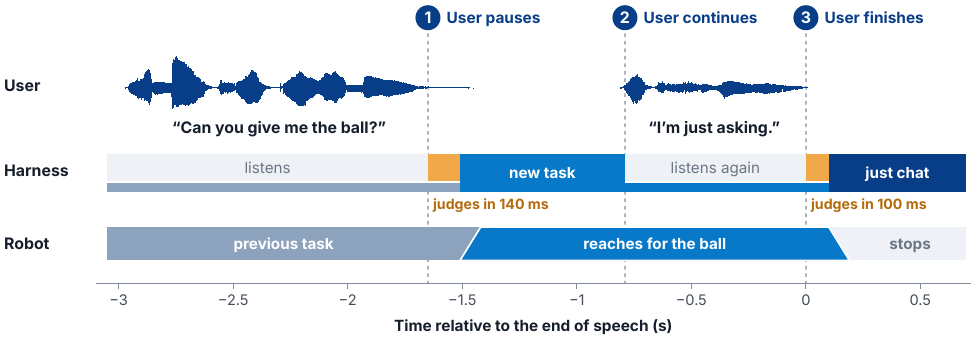}
    \caption{\textbf{Interrupting the robot mid-task.} The robot leaves its
    previous task once the harness judges the first clause as a new request,
    and stops once the completed utterance turns out to be chat.}
    \label{fig:voice-interruption}
\end{figure}

The 64 utterances comprise a base set of 16 and an expanded set of 48, the
latter synthesized in two voices. Table~\ref{tab:voice-latency} reports
latency by set; intent classification is correct on 382 of 392 labeled
playbacks (97.4\%). Figure~\ref{fig:voice-interruption} shows how an
utterance interrupts the robot. When a request is routed to a larger model,
the harness still stops the robot immediately and resumes motion once the
larger model replies.

\begin{table}[h]
    \centering
    \caption{\textbf{Reaction latency by utterance set} (ms). Task requests
    are part of the expanded set.}
    \label{tab:voice-latency}
    \small
    \begin{tabular}{lrrrrr}
    \toprule
    Set & Utterances & Playbacks & Mean & Median & P95 \\
    \midrule
    All utterances & 64 & 448 & 146.6 & 140.1 & 210.1 \\
    Base set & 16 & 160 & 135.8 & 134.2 & 190.1 \\
    Expanded set & 48 & 288 & 152.6 & 140.1 & 216.3 \\
    Task requests & 28 & 168 & 169.9 & 159.2 & 224.2 \\
    \bottomrule
    \end{tabular}
\end{table}

\section{Measuring Corrective Response Latency}
\label{app:corrective-response}

This section details the timing and paired comparisons for the experiment
in Section~\ref{sec:exp-corrective-response}, then illustrates how the
robot follows a moving hand during a handover.

\noindent\textbf{Motion and timing.}
Each trial begins with the ball in hand and the arm moving in
the same direction as the palm. Across trajectories, we vary the time
of the reversal, the speeds before and after it, and the final palm
position. Agentic DexWLA updates its arm motion from recent images
and robot states. Each VLM baseline projects the predicted palm
location into the workspace using the camera calibration and known
palm height, then uses inverse kinematics to move the arm.

We sample motion at 60\,Hz. Timing starts when the palm begins to slow
down to reverse direction. We identify the first command based on an
image captured after that instant and use the wrist position one frame
before the command takes effect as the reference. The response time
ends at the first frame when net wrist displacement in the new direction
reaches 3\,mm and stays at or above that threshold for 0.1\,s. We measure
elapsed time from the trajectory timestamps, including the wait for
a new observation, communication, inference, scheduling, and motion.

\begin{table}[H]
    \centering
    \caption{\textbf{Corrective responses during hand following.}
    Counts use all 50 trajectories per method. Median times use observed
    responses within 30\,s. Ratios compare each method with Agentic
    DexWLA on trajectories where both respond.}
    \label{tab:hand-correction}
    \small
    \begin{tabular}{lrrrrrr}
    \toprule
    Method & By 2\,s & By 5\,s & By 30\,s & Median (s) & Time ratio & 95\% CI \\
    \midrule
    \textbf{Agentic DexWLA} & \textbf{41/50} & \textbf{50/50} & \textbf{50/50} & 1.08 & $1.0\times$ & --- \\
    GPT-6.3 Astra & 0/50 & 0/50 & 48/50 & 12.83 & $11.9\times$ & $[9.4,14.5]$ \\
    Claude Opus 5.5 & 0/50 & 0/50 & 50/50 & 11.67 & $11.1\times$ & $[9.4,12.3]$ \\
    Gemini 4 Carbon & 0/50 & 0/50 & 17/50 & 23.22 & $17.0\times$ & $[7.0,20.3]$ \\
    \bottomrule
    \end{tabular}
\end{table}

\noindent\textbf{Paired responses.}
We divide each comparison system's response time by that of Agentic
DexWLA on the same trajectory, then take the median over valid pairs
(Table~\ref{tab:hand-correction}). We estimate 95\% confidence intervals
from 50{,}000 paired bootstrap samples stratified by reversal direction.

\begin{figure}[!htbp]
    \centering
    \includegraphics[width=\linewidth]{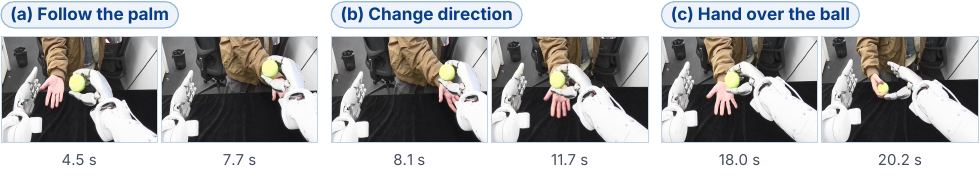}
    \caption{\textbf{Hand following and handover.}
    The recipient moves their palm to the right (a) and then to the left (b).
    The robot redirects the ball and completes the handover (c). Timestamps
    refer to this demonstration only.}
    \label{fig:agentic-handover}
\end{figure}

To complete the handover, the robot must align the ball with the palm
and release it. Figure~\ref{fig:agentic-handover} shows these
later stages in a separate demonstration.
\FloatBarrier

\section{Puzzle Completion under Disturbances}
\label{app:agentic-puzzle}

We expand on the puzzle game in Section~\ref{sec:exp-puzzle-game} by
examining when a displaced tile blocks the next move and how the harness
uses visual prompts to guide DexWLA after a push.

\noindent\textbf{Paired trials.}
We evaluate 42 layouts comprising 14 with reference solutions of 4 to 10 moves, 14 requiring 10 moves, and 14 requiring 12 moves. Across the three
push distances, Agentic DexWLA and CaP solve 37 and 21 of the original
42 trials, respectively, and 79 and 49 of the 84 additional trials.
We estimate the confidence interval for the overall difference by
resampling layouts 20{,}000 times within the original and additional sets,
keeping all three push distances together for each sampled layout.

Agentic DexWLA solves 36 of the 42 layouts at all three push distances,
compared with eight for CaP. Tightening the final position tolerance
from 3 to 2\,mm yields 114 versus 68 completions, leaving the gap at
36.5 percentage points. Contact can affect how far the tile actually
moves. In a post hoc check of the 108 pairs where both displacements
are within 5\,mm of the prescribed distance, Agentic DexWLA solves 98
and CaP solves 58, a difference of 37.0 percentage points.

\noindent\textbf{From a critic decision to a corrective move.}
The critic model and DexWLA run in parallel processes. The critic
compares head-camera views from before and after the push, together
with image-based estimates of displacement and visibility. It can
recommend continuing, correcting the tile position, replanning, or
waiting for a clearer view. On a separate balanced test of 3{,}072
image pairs from 768 held-out layouts, the critic classifies 3{,}024 correctly (98.4\%). During execution, its
first assessment matches the reference on 123 of 126 trials (97.6\%),
including 56 of the 58 cases requiring correction.

\begin{figure}[!htbp]
    \centering
    \includegraphics[width=\linewidth]{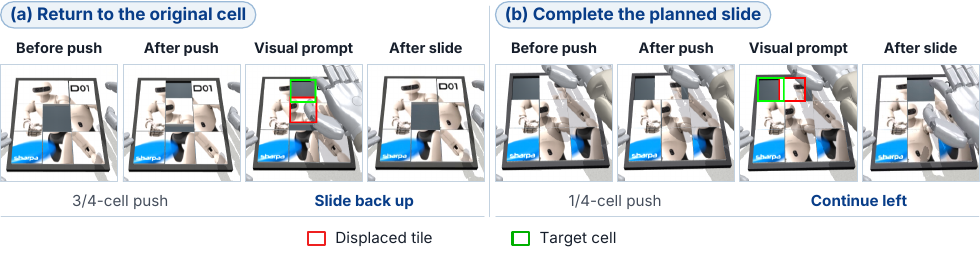}
    \caption{\textbf{Visual prompts for two corrective moves.}
    The first two views show the critic's inputs. The third shows the
    marked observation supplied to DexWLA, and the last shows the
    resulting board in a replay of the recorded motion. DexWLA moves the
    tile back to its original cell (a) or completes the planned slide (b).}
    \label{fig:puzzle-game-correction}
\end{figure}

The harness adds a visual prompt when the critic recommends a correction
and the estimated tile position supports the intended move. Of 121 prompted
moves, 78 return a tile to its original cell and 43 continue a planned
slide (Figure~\ref{fig:puzzle-game-correction}). Agentic DexWLA solves
the full puzzle in 112 of the 121 prompted trials.

\FloatBarrier

When a tile stops between cells, Agentic DexWLA is far more likely
than CaP to recover and solve the puzzle.
\FloatBarrier

\end{document}